\documentclass[11pt]{article}
\usepackage[margin=1in]{geometry}
\usepackage[utf8]{inputenc}
\usepackage{amsmath,amsthm,amssymb}
\usepackage[linesnumbered,ruled,vlined]{algorithm2e}
\usepackage{enumitem}
\usepackage{booktabs}
\usepackage{array}
\usepackage{xcolor}
\usepackage{comment}
\excludecomment{validation}
\usepackage{tikz}
\usetikzlibrary{arrows.meta}
\usepackage[round]{natbib}
\usepackage[hidelinks]{hyperref}

\tikzset{
  arc/.style={->, >={Stealth}, semithick},
  uarc/.style={->, >={Stealth}, semithick, dashed},
  und/.style={semithick},
  gv/.style={inner sep=1pt, minimum size=15pt},
  sepv/.style={circle, draw=orange!80!black, very thick, fill=orange!15, inner sep=0pt, minimum size=16pt}
}

\newtheorem{theorem}{Theorem}
\newtheorem{lemma}[theorem]{Lemma}
\newtheorem{proposition}[theorem]{Proposition}
\newtheorem{corollary}[theorem]{Corollary}
\theoremstyle{definition}
\newtheorem{definition}{Definition}
\newtheorem{example}{Example}
\theoremstyle{remark}
\newtheorem{remark}{Remark}

\newcommand{\bA}{{\bf A}}
\newcommand{\bB}{{\bf B}}
\newcommand{\bC}{{\bf C}}
\newcommand{\bD}{{\bf D}}
\newcommand{\bE}{{\bf E}}
\newcommand{\bF}{{\bf F}}

\newcommand{\bK}{{\bf K}}
\newcommand{\bW}{{\bf W}}
\newcommand{\bI}{{\bf I}}
\newcommand{\bR}{{\bf R}}
\newcommand{\bS}{{\bf S}}
\newcommand{\bT}{{\bf T}}

\newcommand{\bV}{{\bf V}}
\newcommand{\bX}{{\bf X}}
\newcommand{\bY}{{\bf Y}}
\newcommand{\bZ}{{\bf Z}}
\newcommand{\bx}{{\bf x}}
\newcommand{\by}{{\bf y}}
\newcommand{\bz}{{\bf z}}
\newcommand{\Pa}{\textit{\textbf{Pa}}}
\newcommand{\Ch}{\textit{\textbf{Ch}}}
\newcommand{\Sib}{\textit{\textbf{Sib}}}

\makeatletter
\newcommand{\oset}[3][0ex]{%
  \mathrel{\mathop{#3}\limits^{
    \vbox to#1{\kern-2\ex@
    \hbox{$\scriptstyle#2$}\vss}}}}
\newcommand{\threeset}[5][0ex]{%
  \mathrel{\mathop{\vbox to0pt{\kern-5\ex@\hbox{$#4$}\vss}}\limits
  _{\vbox to#2{\kern-8\ex@\hbox{$#5$}\vss}}
  ^{\vbox to#1{\kern-6\ex@\hbox{$\scriptstyle#3$}\vss}}}}
\makeatother

\newcommand{\undirected}{\relbar\mkern-9mu\relbar}
\newcommand{\bidirected}{\leftrightarrow}
\newcommand{\edge}{\kern0.25ex\sim\kern0.25ex}

\newcommand{\getsplus}{\oset[0ex]{^+}{\gets}}
\newcommand{\getsstar}{\oset[-0.1ex]{*}{\gets}}
\newcommand{\tostar}{\oset[-0.1ex]{*}{\to}}
\newcommand{\toplus}{\oset[0ex]{^+}{\to}}

\newcommand{\undirectedplus}{\oset[.8ex]{^+}{\undirected}}
\newcommand{\undirectedstar}{\oset[.7ex]{*}{\undirected}}

\newcommand{\bidirectedstar}{\oset[-0.1ex]{*}{\bidirected}}

\newcommand{\edgeplus}{\oset[0.14ex]{^+}{\edge}}
\newcommand{\edgestar}{\oset[-0.04ex]{*}{\edge}}

\newcommand{\toOrUndirectedstar}{\threeset{-0.8ex}{*}{\to}{\undirected}}
\newcommand{\toOrUndirectedplus}{\threeset{-0.8ex}{^+}{\to}{\undirected}}

\newcommand{\toOrBidirected}{\threeset{0pt}{}{\to}{\bidirected}}

\def\subpath#1|#2-#3{#1[#2 \edgestar #3]}
\newcommand{\bP}{{\bf P}}
\newcommand{\bO}{{\bf O}}
\newcommand{\bL}{{\bf L}}
\newcommand{\bM}{{\bf M}}
\newcommand{\canonicaldag}{\operatorname{can}}
\newcommand{\An}{\textit{\textbf{An}}}

\newcommand{\Zi}{\bZ_{(\mathrm{i})}}
\newcommand{\Zii}{\bZ_{(\mathrm{ii})}}

\newcommand{\Mlin}{\gM^{\mathrm{lin}}_{\bI}}
\newcommand{\gG}{{\mathcal{G}}}
\newcommand{\gD}{{\mathcal{D}}}
\newcommand{\gC}{{\mathcal{C}}}
\newcommand{\gM}{{\mathcal{M}}}
\newcommand{\gH}{{\mathcal{H}}}
\newcommand{\gK}{{\mathcal{K}}}
\newcommand{\gN}{{\mathcal{N}}}
\newcommand{\gP}{{\mathcal{P}}}
\newcommand{\gfam}{{\mathfrak{G}}}
\makeatletter
\newcommand*{\markedge@}[4]{\ooalign{$\m@th#1#2$\cr$\m@th#1#3$\hfil\cr\hfil$\m@th#1#4$\cr}}
\newcommand*{\markstyle@}[1]{\ifx#1\displaystyle\scriptstyle\else
  \ifx#1\textstyle\scriptstyle\else\scriptscriptstyle\fi\fi}
\newcommand*{\whitecirc@}[1]{\vcenter{\hbox{\ooalign{%
  $\m@th\markstyle@{#1}\color{white}\bullet$\cr$\m@th\markstyle@{#1}\circ$\cr}}}}
\newcommand*{\whitestar@}[1]{\sbox\z@{$\m@th\markstyle@{#1}\ast$}%
  \vcenter{\hbox{\ooalign{\color{white}\rule{\wd\z@}{0.5ex}\cr\copy\z@\cr}}}}
\newcommand*{\circto@}[2]{\markedge@{#1}{\rightarrow}{\whitecirc@{#1}}{}}
\newcommand*{\anyto@}[2]{\markedge@{#1}{\rightarrow}{\whitestar@{#1}}{}}
\newcommand*{\circcirc@}[2]{\markedge@{#1}{\undirected}{\whitecirc@{#1}}{\whitecirc@{#1}}}
\DeclareRobustCommand{\circto}{\mathrel{\mathpalette\circto@\relax}}     
\DeclareRobustCommand{\anyto}{\mathrel{\mathpalette\anyto@\relax}}       
\DeclareRobustCommand{\circcirc}{\mathrel{\mathpalette\circcirc@\relax}} 
\makeatother
\newcommand{\circcircplus}{\oset[1.2ex]{^+}{\circcirc}}
\newcommand{\circcircstar}{\oset[1.1ex]{*}{\circcirc}}
\newcommand{\toOrCirctostar}{\threeset{-0.3ex}{*}{\to}{\circto}}
\makeatletter
\newcommand*{\indep}{\mathbin{\mathpalette{\@indep}{}}}
\newcommand*{\@indep}[2]{\sbox0{$#1\perp\m@th$}\sbox2{$#1=$}\sbox4{$#1\vcenter{}$}%
  \rlap{\copy0}\dimen@=\dimexpr\ht2-\ht4-.2pt\relax\kern\dimen@{#2}\copy0}
\makeatother

\title{Minimal Front-Door Adjustment Sets: Fast Algorithms for a Generalized Complete Criterion}
\author{%
  Benito van der Zander$^{\dag\ddag}$ \quad Esfandiar Mohammadi$^{\dag}$ \quad Maciej  Li\'{s}kiewicz$^{\ddag}$ \\
  $^{\ddag}$ Institute for Theoretical Computer Science, University of Lübeck \\  
  $^{\dag}$ Institute of IT Security, University of Lübeck \\
  \texttt{\{b.vanderzander,esfandiar.mohammadi,maciej.liskiewicz\}@uni-luebeck.de}
}

\date{}

\begin{document}
\maketitle

\begin{abstract}
  Front-door adjustment identifies causal effects from observational data even
  when the treatment and the outcome share unobserved confounders. Pearl's
  front-door criterion gives sufficient, but not necessary, graphical
  conditions for the validity of the front-door formula. Recently, Wu and
  Robeva proposed a generalized front-door criterion that admits strictly more
  front-door adjustment sets. We study its algorithmic aspects and reduce it to d-separation statements. 
  This yields
  linear-time algorithms for testing a given set, for finding an adjustment
  set, and for finding a minimal adjustment set, all under
  constraints $\bI \subseteq \bZ \subseteq \bR$, an $O(n(n+m))$ algorithm for
  finding an adjustment set of minimum size, and algorithms enumerating all
  adjustment sets and all minimal adjustment sets with delay
  $O(n(n+m))$. In contrast to Pearl's criterion,
  the generalized criterion is therefore not only more widely applicable, but
  also algorithmically simpler. We extend the criterion and all algorithms to
  CPDAGs, with the same running times, and to MAGs and PAGs, after a
  preprocessing step that takes time $O(k(n+m))$ for $k$ children of the
  treatments. Combined with a recent complete criterion of Freni,
  Henckel and Weichwald, our results show that the minimal generalized
  front-door sets are exactly the minimal sets for which the front-door
  formula identifies the causal effect, in all these graph classes. Hence,
  our algorithms also find minimal and minimum identifying sets and list all
  minimal ones.

  Our techniques also improve the algorithms for finding a minimum
  d-separator or covariate adjustment set and for enumerating all minimal
  ones: our running time and delay time of $O(n(n+m))$ are never worse than
  the previously known bounds and better for sparse graphs.
\end{abstract}

\section{Introduction}

A fundamental task in causal inference is to decide whether the causal effect
$P(\by \mid \mathrm{do}(\bx))$ of treatment variables $\bX$ on outcome
variables $\bY$ can be computed from the observational distribution, given a
causal graph $G$, and, if so, by which formula. Covariate adjustment via the
back-door criterion fails whenever the treatment and the outcome are
confounded by unobserved variables. Front-door adjustment \citep{pearl1995causal}
uses observed mediators $\bZ$ instead:
\begin{equation}\label{eq:fd}
  P(\by \mid \mathrm{do}(\bx)) = \sum_{\bz} P(\bz \mid \bx) \sum_{\bx'} P(\by \mid \bx', \bz) P(\bx').
\end{equation}
Pearl's front-door criterion (Section~\ref{sec:prelim}) is sufficient, but not
necessary, for~\eqref{eq:fd} to hold. \citet{wu2026generalization} recently
proposed a \emph{generalized front-door (GFD) criterion} that consists of only two
conditions and admits strictly more sets $\bZ$. Its second condition is
necessary for~\eqref{eq:fd} \citep{wu2026generalization,freni2026necessary},
but its first condition is not, and \citet{freni2026necessary} very recently
gave a criterion that is both necessary and sufficient.

Algorithmic questions about front-door adjustment have been studied only
recently. \citet{jeong2022finding} gave the first polynomial-time algorithm
for finding a set satisfying Pearl's criterion, in time $O(n^3(n+m))$ for a
graph with $n$ vertices and $m$ edges, and an enumeration algorithm with delay
$O(n^4(n+m))$. \citet{wienobst2024linear} improved this to $O(n+m)$ for
finding a set (also a minimal one) and to $O(n(n+m))$ delay for
enumeration. These algorithms are fairly involved, because Pearl's
criterion is not monotone: adding a vertex to a valid set may create
violations, and removing one may as well.

In this paper, we study the generalized criterion. Our contributions are:
\begin{itemize}[leftmargin=*]
\item \textbf{Formalization.} We formulate the two conditions of the GFD criterion of \citet{wu2026generalization} as the d-separation statements
  $(\bZ \indep \bX)_{\gG_{\underline{\bX}}}$ and $(\bX \indep \bY \mid
  \bZ)_{\gG_{\overline{\bX}}}$ (Definition~\ref{def:gfd}), as do, independently, \citet{freni2026necessary}. 
  This formulation enables efficient algorithms that compute a set $\Zi$ satisfying the first condition and then a set $\Zii\subseteq\Zi$ that also satisfies the second condition if any GFD set exists, by applying standard d-separation algorithms.
  
\item \textbf{Linear-time algorithms.} We give $O(n+m)$ algorithms 
  for testing whether a given set $\bZ$ is a
  generalized front-door adjustment set or a minimal one
  (Corollaries~\ref{cor:test} and~\ref{cor:testminimal}), and for finding one or a
  minimal one under constraints $\bI \subseteq \bZ \subseteq \bR$ for given
  sets~$\bI$ and~$\bR$ (Theorems~\ref{thm:find} and~\ref{thm:minimal}).

\item \textbf{Minimum sets and enumeration.} We find an adjustment set of
  minimum size by a single maximum-flow computation, 
  in time $O(n(n+m))$ (Theorem~\ref{thm:minimum}). We enumerate all
  adjustment sets (Corollary~\ref{cor:enum}) and all minimal
  ones (Theorem~\ref{thm:listminimal}) with delay $O(n(n+m))$. 
  
  For finding a minimum set and for listing all minimal sets, we construct in
  time $O(n+m)$ a moral graph of linear size in which d-separation
  corresponds to vertex separation.
  For listing all minimal sets, we extend the algorithm of
  \citet{takata2010space}, which lists minimal vertex separators $\bZ$ without
  any constraints in undirected graphs, to handle the constraint $\bI \subseteq
  \bZ \subseteq \bR$ (Algorithm~\ref{alg:listminsep}). 

\item \textbf{Equivalence classes.} We extend the criterion and all
  algorithms to CPDAGs, MAGs and PAGs, where the causal DAG, and for MAGs and
  PAGs also its latent structure, is only known up to equivalence. In each
  case, the GFD sets are characterized by the two conditions of
  Definition~\ref{def:gfd} in one or two graphs of linear size that are
  constructed from a single member of the class
  (Theorems~\ref{thm:cpdag} and~\ref{thm:pag}, Corollary~\ref{cor:mag:H}).

\item \textbf{Minimal identifying sets.} Building on the complete criterion
  of \citet{freni2026necessary}, we show that the minimal (respectively,
  minimum) sets for which the front-door formula is identifying are exactly
  the minimal (minimum) GFD sets, in DAGs, CPDAGs, MAGs and PAGs
  (Theorem~\ref{thm:complete}). Hence, our algorithms also find minimal and
  minimum identifying sets and list all minimal ones
  (Corollary~\ref{cor:complete}), and whether a given set is identifying in a
  CPDAG, MAG or PAG can be tested in polynomial time
  (Algorithm~\ref{alg:testis}).
  
\end{itemize}
Table~\ref{tab:overview} gives an overview of all algorithms. Altogether,
the generalized criterion is a separator problem in disguise. Our
algorithms instantiate the algorithmic framework of
\citet{van2019separators} for d-separators, which we make self-contained
here.
\begin{validation}
We validated all algorithms against brute force and checked the
front-door formula numerically (Section~\ref{sec:validation}).
\end{validation}

\section{Preliminaries}\label{sec:prelim}

\paragraph{Graphs.} A DAG $\gG = (\bV, \bE)$ consists of \emph{vertices} $\bV$ and
directed \emph{edges} $\bE$ without directed cycles. 
Throughout, $n = |\bV|$ and $m = |\bE|$.
For an edge $A \rightarrow B$,
$A$ is a \emph{parent} of $B$ and $B$ a \emph{child} of $A$. Two vertices that are connected by an edge are \emph{adjacent}.
For a set $\bS$,
$\gG_{\overline{\bS}}$ is obtained from $\gG$ by removing all edges into
vertices of $\bS$, and $\gG_{\underline{\bS}}$ by removing all edges out of
vertices of $\bS$.  
The nodes of $\gG$ represent the random variables of the causal model, so we use the words node, vertex, and variable as synonyms. Sets of variables are written in boldface, and graphs in calligraphic
letters.

\paragraph{Paths and d-separation.} A \emph{path} is a sequence of pairwise distinct
vertices in which consecutive vertices are adjacent; in a \emph{walk},
vertices may repeat. We specify paths and walks by their vertices and the
edges between them: $A \to B$ and $A \gets B$ are directed edges, $A
\undirected B$ is an undirected edge (Section~\ref{sec:cpdag}), and $A \edge
B$ is an edge of any kind. A star denotes any number of such edges,
including none, and a plus at least one; e.g., $A \tostar B$ is a directed
path from $A$ to $B$, possibly with $A = B$, and $A \edgestar B$ is an
arbitrary path. A set in such an expression stands for a single vertex of
that set; e.g., $\bX \to \bP \edgestar \bY$ is a path whose first vertex is
in $\bX$, whose second vertex is in $\bP$, whose first edge points away from
its first vertex, and whose last vertex is in $\bY$. Vertices need not be
named; e.g., $\bX \to \edgestar \bY$ is a path from $\bX$ to $\bY$ whose
first edge points away from $\bX$. For vertices $A$ and $B$
on a path $\pi$, $\subpath\pi|A-B$ denotes the subpath of $\pi$ from $A$ to
$B$.

If there is a directed path $A \tostar B$, then $A$ is an \emph{ancestor} of
$B$; in particular, every vertex is an ancestor of itself. We write
$\Pa(\cdot)$, $\Ch(\cdot)$ and $\An(\cdot)$, and add the graph as a
subscript when it is not $\gG$, e.g., $\An_\gD(\bS)$.
A path $\bX \to \edgestar W$ is a \emph{front-door path}, and a path $\bX
\gets \edgestar W$ is a \emph{back-door path}. A path $\bX \edgestar W$ is
\emph{proper} if its first vertex is its only vertex in $\bX$.
An inner vertex $V$ of a
path is a \emph{collider} if both path edges at $V$ point into $V$, and a
\emph{non-collider} otherwise; the endpoints are neither. Given a set $\bC$, a path
is \emph{open} if no non-collider is in $\bC$ and every collider is in
$\An(\bC)$. For pairwise disjoint sets $\bA$, $\bB$, $\bC$, we say $\bA$ and $\bB$ are \emph{d-separated} given $\bC$ (also written as $(\bA \indep \bB \mid \bC)_\gG$)
if no path $\bA \edgestar \bB$ is open
given $\bC$. For $\bC = \emptyset$, we write $(\bA \indep \bB)_\gG$. Sets that are not d-separated given $\bC$ are \emph{d-connected} given $\bC$.
The
Bayes-Ball algorithm \citep{shachter1998bayes} computes all vertices that are
d-connected to a given set in time $O(n+m)$.

\paragraph{Moral graphs.} For $\bA \subseteq \bV$, the \emph{moral graph}
$(\gG_\bA)^m$ is the undirected graph on $\bA$ in which two vertices are
adjacent if they are adjacent in $\gG$ or have a common child in $\bA$. A set
$\bC$ \emph{separates} $\bA_1$ and $\bA_2$ in an undirected graph if every
path $\bA_1 \edgestar \bA_2$ contains a vertex of $\bC$. Supersets of separators are separators.

\begin{lemma}[\citet{lauritzen1990independence}]\label{lem:moral}
  For pairwise disjoint $\bA, \bB, \bC \subseteq \bV$ and $\bA^* :=
  \An(\bA \cup \bB \cup \bC)$, we have $(\bA \indep \bB \mid \bC)_\gG$ if, and
  only if, $\bC$ separates $\bA$ and $\bB$ in $(\gG_{\bA^*})^m$.
\end{lemma}

\paragraph{Pearl's front-door criterion.} 
Let $\bX$, $\bY$ and $\bZ$ be pairwise disjoint sets of variables.
Following
\citet{wienobst2024linear}, a set $\bZ$ 
satisfies Pearl's front-door
criterion relative to $(\bX, \bY)$ if (FD1) $\bZ$ intercepts all directed
paths $\bX \tostar \bY$, (FD2) $(\bZ \indep \bX)_{\gG_{\underline{\bX}}}$, and
(FD3) $(\bZ \indep \bY \mid \bX)_{\gG_{\underline{\bZ}}}$.

\subsection{The generalized front-door criterion}

\citet{wu2026generalization} state their criterion as follows: (i) there are
no open back-door paths $\bX \gets \edgestar \bZ$, and (ii) there are no
open, proper front-door paths $\bX \to \edgestar \bY$ given $\bZ$. As constraints, we
consider sets $\bI \subseteq \bR \subseteq \bV$ of variables that must be,
respectively may be, used for adjustment. We use the following
formalization, and discuss it below.

\begin{definition}\label{def:gfd}
  Let $\bX$, $\bY$, $\bZ$ be pairwise disjoint and $\bI \subseteq \bZ
  \subseteq \bR$. The set $\bZ$ satisfies the \emph{generalized front-door
    (GFD) criterion} relative to $(\bX, \bY)$ if
  \begin{enumerate}[label=GFD(\arabic*), leftmargin=4.5em]
  \item $(\bZ \indep \bX)_{\gG_{\underline{\bX}}}$, and
  \item $(\bX \indep \bY \mid \bZ)_{\gG_{\overline{\bX}}}$.
  \end{enumerate}
  We call such a set a GFD set.
\end{definition}

\begin{theorem}[{\citet{wu2026generalization}; \citet[Theorem~3.5]{freni2026necessary}}]
  If $\bZ$ is a GFD set relative to $(\bX, \bY)$ and the observed
  distribution is strictly positive, then the causal effect of $\bX$ on
  $\bY$ is given by the front-door formula~\eqref{eq:fd}.
\end{theorem}

\begin{remark}
Definition~\ref{def:gfd} is unambiguous and more precise than the definition of \citet{wu2026generalization}. 
It matches the conditions they use in their proof. In step (I) of their proof, they literally write $(\bZ \indep \bX)_{\gG_{\underline{\bX}}}$, so their criterion requires GFD(1) to hold. 
However, GFD(1) forbids open \emph{proper} back-door paths $\bX \gets \edgestar \bZ$, while (i) does not mention proper. As a consequence, GFD(1) allows paths (such as $X_1 \leftarrow X_2 \rightarrow Z$) that are forbidden by (i). Thus, our definition accepts sets as generalized front-door sets that are not accepted by a literal reading of the definition of \citet{wu2026generalization}, even though their own proof shows that these sets are valid for the front-door adjustment formula: their proof only uses (i) for proper back-door paths.

GFD(2) corresponds to (ii) with openness decided in the graph $\gG_{\overline{\bX}}$, as the following lemma shows.
This is not clear from (ii), as ``open'' could be decided either in the graph $\gG$ or in $\gG_{\overline{\bX}}$; we explain our choice after Example~\ref{ex:literal}.
Proper
front-door paths do not use edges into $\bX$, so they are the same paths in
$\gG$ and in $\gG_{\overline{\bX}}$. The only difference is the ancestor relation
that decides whether a collider is open: in $\gG_{\overline{\bX}}$, a collider
$V$ needs a directed path $V \tostar \bZ$ that does not pass through $\bX$.

\citet{freni2026necessary} independently state the criterion in the same
form (their Definition~3.2), prove its soundness in this form (their
Theorem~3.5), and compare it with the path conditions of
\citet{wu2026generalization} (their Appendix~B).
\end{remark}
%
%

\begin{lemma}\label{lem:gfd2}
  $(\bX \indep \bY \mid \bZ)_{\gG_{\overline{\bX}}}$ holds if, and only if, no
  proper front-door path $\bX \to \edgestar \bY$ is open given $\bZ$ in
  $\gG_{\overline{\bX}}$.
\end{lemma}
\begin{proof}
  Such a path is a path $\bX \to \edgestar \bY$ in $\gG_{\overline{\bX}}$, which
  shows one direction. Conversely, let $\pi: \bX \edgestar \bY$ be a path
  that is open given $\bZ$ in $\gG_{\overline{\bX}}$, and let $X'$ be its last
  vertex in $\bX$. As $X'$ has no incoming edges in $\gG_{\overline{\bX}}$, the
  subpath $\subpath\pi|X'-\bY$ has the form $X' \to \edgestar \bY$. It is
  open given $\bZ$, since its inner vertices have the same status as on
  $\pi$. Thus, it is an open, proper front-door path.
\end{proof}

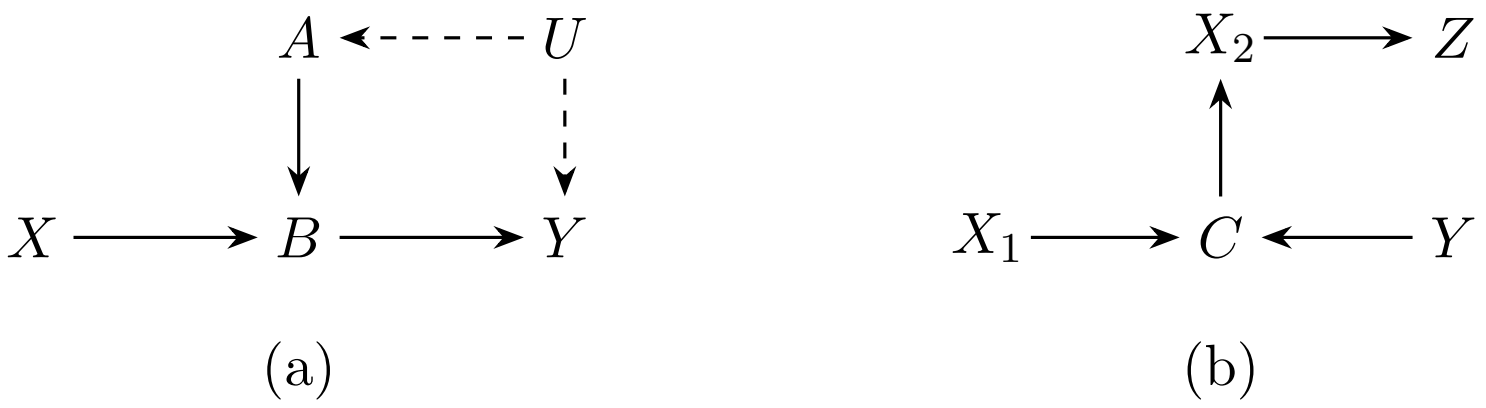
\begin{figure}[t]
  \centering
  \begin{tikzpicture}[scale=1.1]
    \node[gv] (x) at (0,0) {$X$};
    \node[gv] (b) at (1.6,0) {$B$};
    \node[gv] (y) at (3.2,0) {$Y$};
    \node[gv] (a) at (1.6,1.2) {$A$};
    \node[gv] (u) at (3.2,1.2) {$U$};
    \draw[arc] (x) -- (b); \draw[arc] (b) -- (y); \draw[arc] (a) -- (b);
    \draw[uarc] (u) -- (a); \draw[uarc] (u) -- (y);
    \node at (1.6,-0.8) {(a)};
  \end{tikzpicture}
  \hspace{2cm}
  \begin{tikzpicture}[scale=1.1]
    \node[gv] (x1) at (0,0) {$X_1$};
    \node[gv] (c) at (1.4,0) {$C$};
    \node[gv] (y) at (2.8,0) {$Y$};
    \node[gv] (x2) at (1.4,1.2) {$X_2$};
    \node[gv] (z) at (2.8,1.2) {$Z$};
    \draw[arc] (x1) -- (c); \draw[arc] (y) -- (c); \draw[arc] (c) -- (x2);
    \draw[arc] (x2) -- (z);
    \node at (1.4,-0.8) {(b)};
  \end{tikzpicture}
  \caption{(a) The running example: $U$ is unobserved and $\bR = \{A,B\}$.
    No set satisfies Pearl's criterion, but $\{A,B\}$ is a GFD set.
    (b) $\bX = \{X_1, X_2\}$: the set $\{Z\}$
    satisfies Pearl's criterion and the GFD criterion; it satisfies
    condition (ii) only if openness is decided in $\gG_{\overline{\bX}}$.
    }
  \label{fig:examples}
\end{figure}

\begin{example}\label{ex:literal}
  Consider Fig.~\ref{fig:examples}(b) with $\bX = \{X_1, X_2\}$, $\bY = \{Y\}$
  and $\bZ = \{Z\}$. The set $\{Z\}$ satisfies Pearl's criterion: there is no
  directed path $\bX \tostar Y$; $Z$ is not connected to $\bX$ in
  $\gG_{\underline{\bX}}$; and every path $Z \edgestar Y$ passes through $X_2$
  as a non-collider. Hence, the front-door formula is valid. Indeed, $P(y
  \mid \mathrm{do}(\bx)) = P(y)$, and since $(Y \indep Z \mid \bX)_\gG$, the
  formula evaluates to $\sum_{\bx'} P(y \mid \bx')P(\bx') = P(y)$. The path
  $X_1 \rightarrow C \leftarrow Y$ is a proper front-door path. If openness
  were evaluated in $\gG$, it would be open given $\{Z\}$, since $C \in \An(Z)$
  via $C \rightarrow X_2 \rightarrow Z$. Then condition (ii) would reject
  $\{Z\}$. In $\gG_{\overline{\bX}}$, the edge $C \rightarrow X_2$ is removed,
  $C \not\in \An_{\gG_{\overline{\bX}}}(Z)$, and the path is blocked, so
  GFD(2) holds.
\end{example}

The example shows that reading (ii) as ``open in $\gG$'' would neither
generalize Pearl's criterion nor be necessary for the front-door formula. The proof of sufficiency by
\citet{wu2026generalization} uses (ii) through $(\bX \indep \bY \mid
\bZ)_{\gG_{\overline{\bX}}}$ (step (III) in their proof), and their arguments work in the latent
projection on $\bX \cup \bY \cup \bZ$, in which the latent collider $C$ of
Example~\ref{ex:literal} disappears. Both observations are consistent with
Definition~\ref{def:gfd}.
\begin{validation}
So are our numerical experiments (Section~\ref{sec:validation}).
\end{validation}
Moreover, GFD(2) is necessary for the
front-door formula to be identifying \citep[Section~4]{freni2026necessary}. With Definition~\ref{def:gfd}, the
generalized criterion indeed generalizes Pearl's:

\begin{proposition}\label{prop:pearl}
  Every set satisfying Pearl's front-door criterion relative to $(\bX,\bY)$
  is a GFD set relative to $(\bX,\bY)$.
\end{proposition}
\begin{proof}
  GFD(1) is (FD2). Let $\gD := \gG_{\overline{\bX}}$ and suppose GFD(2) fails. By
  Lemma~\ref{lem:gfd2}, there is a proper front-door path $\pi: \bX \to
  \edgestar Y$ that is open given $\bZ$ in $\gD$. If $\pi$ has no collider, it
  is a directed path $\bX \tostar \bY$ avoiding $\bZ$, contradicting (FD1).
  Otherwise, let $C$ be the collider of $\pi$ closest to $Y$, and let
  $\delta: C \tostar Z$ be a directed path in $\gD$ whose only vertex in $\bZ$
  is $Z \in \bZ$ (it exists as $C \in \An_\gD(\bZ)$; $\delta$ has length $0$ if
  $C \in \bZ$). As $\gD$ has no edges into $\bX$ and $C \not\in \bX$, $\delta$
  contains no vertex of $\bX$. The subpath $\subpath\pi|C-Y$ has no collider
  and starts with an edge into $C$, so it has the form $C \getsplus W \tostar
  Y$. Its vertices other than $C$ are non-colliders of $\pi$ or $Y$, so they
  are not in $\bX \cup \bZ$. Let $\sigma_1: W \tostar C \tostar Z$ consist of
  $\subpath\pi|W-C$ followed by $\delta$, and let $\sigma_2 :=
  \subpath\pi|W-Y$. Then $\sigma_1$ is a directed path whose only vertex in
  $\bZ$ is $Z$, $\sigma_2$ avoids $\bZ$, and both avoid $\bX$. Let $W'$ be
  the last vertex of $\sigma_2$ on $\sigma_1$. The parts of $\sigma_1$ and
  $\sigma_2$ after $W'$ form a path $Z \getsstar W' \tostar Y$ without
  colliders and without vertices of $\bX$. Every vertex with an outgoing edge on it is not
  in $\bZ$. Hence, it is open given $\bX$ in $\gG_{\underline{\bZ}}$,
  contradicting (FD3).
\end{proof}

The proof uses that $\delta$ avoids $\bX$, which only works if openness in (ii) is decided in $\gG_{\overline{\bX}}$. 
The converse of Proposition~\ref{prop:pearl} does not hold:

\begin{example}[running example]\label{ex:running}
  In Fig.~\ref{fig:examples}(a), let $\bX = \{X\}$, $\bY = \{Y\}$, $\bR =
  \{A,B\}$ and $\bI = \emptyset$. No subset of $\bR$ satisfies Pearl's
  criterion. (FD1) requires $B$, and $\{B\}$ violates (FD3) via $B \leftarrow
  A \leftarrow U \rightarrow Y$. Adding $A$ does not help, because $A
  \leftarrow U \rightarrow Y$ violates (FD3) for $A$. The set $\{A,B\}$ is a
  GFD set: $A$ and $B$ are d-separated from $X$ in $\gG_{\underline{\bX}}$; the
  proper front-door paths $X \to \edgestar Y$ are $X \rightarrow B \rightarrow Y$, which
  is blocked by $B$, and $X \rightarrow B \leftarrow A \leftarrow U
  \rightarrow Y$, which is blocked by $A$.
\end{example}

Finally, GFD(2) implies that $\bZ$ intercepts all directed paths $\bX
\tostar \bY$, i.e., Pearl's (FD1).

\section{Computing a GFD set through d-separation}\label{sec:idea}

To compute a set $\bZ$ satisfying the GFD criterion, we first compute a set $\Zi$ that satisfies GFD(1) and then a set $\Zii\subseteq\Zi$ that also satisfies GFD(2) if any GFD set exists. The idea is similar to the computation of a set satisfying Pearl's criterion by \citet{jeong2022finding} and \citet{wienobst2024linear}, but considerably simpler, as the second condition is a single d-separation statement.


Throughout, let $\gD := \gG_{\overline{\bX}}$.

We have a three-step algorithm:
\begin{enumerate}[label=(\roman*), leftmargin=2.5em]
\item Let $\Zi := \{ Z \in \bR \setminus (\bX \cup \bY) \mid (Z \indep \bX)_{\gG_{\underline{\bX}}}\}$.
\item Let $\Zii := \Zi \cap \An_\gD(\bY \cup \bI)$.
\item If $\bI \subseteq \Zii$ and $(\bX \indep \bY \mid \Zii)_\gD$, output
  $\Zii$; otherwise output $\bot$.
\end{enumerate}

After the second step, $\Zii$ is a GFD set with $\bI \subseteq \Zii \subseteq \bR$ if any such set exists. Since none might exist, this is verified in the third step.

\begin{example}
In the running example (Fig.~\ref{fig:examples}(a)), $\Zi = \{A,B\}$, since
$A$ and $B$ are not connected to $X$ in $\gG_{\underline{\bX}}$, and $\Zii =
\{A,B\}$, as both are ancestors of $Y$. 
\end{example}

In the rest of this section, we prove the correctness of this approach:

\begin{lemma}\label{lem:restrict}
  Let $\bI \subseteq \bZ$ and let $\bZ$ satisfy GFD(2). Then $\bZ' := \bZ
  \cap \An_\gD(\bX \cup \bY \cup \bI)$ satisfies GFD(2).
\end{lemma}
\begin{proof}
  Let $\pi: \bX \edgestar \bY$ be a path in $\gD$ that is open given
  $\bZ'$. Every vertex $V$ of $\pi$ is an ancestor in $\gD$ of an endpoint of
  $\pi$ or of a collider of $\pi$: follow the edges of $\pi$ starting at $V$
  in the direction of an outgoing edge of $V$ (if $V$ is not a collider)
  until a collider or an endpoint is reached. The colliders are in
  $\An_\gD(\bZ') \subseteq \An_\gD(\bX \cup \bY \cup \bI)$, hence all vertices of
  $\pi$ are in $\An_\gD(\bX \cup \bY \cup \bI)$. The non-colliders are not in
  $\bZ'$, so they are not in $\bZ$. The colliders are in $\An_\gD(\bZ')
  \subseteq \An_\gD(\bZ)$. Thus, $\pi$ is open given $\bZ$, a contradiction.
\end{proof}

\begin{lemma}\label{lem:mono}
  Let $\bA := \An_\gD(\bX \cup \bY \cup \bI)$ and $\gM_\bI := (\gD_{\bA})^m$. For
  every $\bZ$ with $\bI \subseteq \bZ \subseteq \bA \setminus (\bX \cup
  \bY)$, $\bZ$ satisfies GFD(2) if, and only if, $\bZ$ separates $\bX$ and
  $\bY$ in $\gM_\bI$. In particular, if $\bZ$ satisfies GFD(2) and $\bZ
  \subseteq \bZ' \subseteq \bA \setminus (\bX \cup \bY)$, then $\bZ'$
  satisfies GFD(2).
\end{lemma}
\begin{proof}
  Since $\bI \subseteq \bZ \subseteq \bA$, we have $\An_\gD(\bX \cup \bY \cup
  \bZ) = \bA$, and Lemma~\ref{lem:moral} applies. The second statement
  holds as supersets of separators are separators.
\end{proof}

Within the ancestral set $\bA$, GFD sets are thus upward closed. This is in
sharp contrast to Pearl's criterion, where neither supersets nor subsets of
valid sets need to be valid.

\begin{theorem}\label{thm:idea}
  A GFD set $\bZ$ with $\bI \subseteq \bZ \subseteq \bR$ exists if, and only
  if, $\bI \subseteq \Zii$ and $(\bX \indep \bY \mid \Zii)_\gD$. In this case,
  $\Zii$ is such a set.
\end{theorem}
\begin{proof}
  If the condition holds, $\Zii$ satisfies GFD(2). It also satisfies GFD(1),
  since d-separation given $\emptyset$ holds for a set if, and only if, it
  holds for each of its elements. Moreover, $\Zii \subseteq \Zi$ is disjoint
  from $\bX$ and $\bY$ by the definition of $\Zi$, and $\bI \subseteq \Zii
  \subseteq \bR$.

  Conversely, let $\bZ$ be a GFD set with $\bI \subseteq \bZ \subseteq \bR$.
  By GFD(1) and disjointness, $\bZ \subseteq \Zi$, so $\bI \subseteq \Zi
  \cap \An_\gD(\bI) \subseteq \Zii$. By Lemma~\ref{lem:restrict}, $\bZ' := \bZ
  \cap \An_\gD(\bX \cup \bY \cup \bI)$ satisfies GFD(2). Since $\An_\gD(\bX) =
  \bX$ (vertices of $\bX$ have no parents in $\gD$) and $\bZ \subseteq \Zi$, we have $\bI \subseteq \bZ' \subseteq \Zii
  \subseteq \bA \setminus (\bX \cup \bY)$ with $\bA$ as in
  Lemma~\ref{lem:mono}. By Lemma~\ref{lem:mono}, $\Zii$ satisfies GFD(2).
\end{proof}

\section{Algorithms}\label{sec:algorithms}

Table~\ref{tab:overview} summarizes the algorithms of this section.

\begin{table}[t]
  \centering
  \caption{Overview of the algorithms in this paper. For the runtime, $n$ and
    $m$ are the numbers of vertices and edges of the input graph,
    respectively. The runtimes are stated for DAGs and also hold for CPDAGs
    (Corollary~\ref{cor:cpdag}). For MAGs and PAGs, they hold after
    constructing the graph $\gH$, or the graphs $\gH^-$ and $\gH^+$, which takes
    time $O(|\Ch(\bX)| \cdot (n+m))$ (Corollaries~\ref{cor:mag:alg}
    and~\ref{cor:pag:alg}).}
  \label{tab:overview}
  \small
  \begin{tabular}{@{}l >{\raggedright\arraybackslash}p{5.8cm} l l@{}}
    \toprule
    Name & Task & Result & Runtime \\
    \midrule
    \multicolumn{4}{@{}l}{\emph{Verification}: for given $\bX$, $\bY$, $\bZ$, and $\bI$, decide whether} \\
    \textsc{TestGFD} & $\bZ$ is a GFD set relative to $(\bX, \bY)$
      & Cor.~\ref{cor:test} & $O(n+m)$ \\
    \textsc{TestMinimalGFD} & $\bZ$ is a minimal GFD set
      & Cor.~\ref{cor:testminimal} & $O(n+m)$ \\
    \midrule
    \multicolumn{4}{@{}l}{\emph{Construction}: for given $\bX$, $\bY$, $\bI$, and $\bR$, output} \\
    \textsc{FindGFD} & a GFD set $\bZ$ with $\bI \subseteq \bZ \subseteq \bR$, or $\bot$
      & Alg.~\ref{alg:find}, Thm.~\ref{thm:find} & $O(n+m)$ \\
    \textsc{MinimalGFD} & a minimal GFD set $\bZ$ with $\bI \subseteq \bZ \subseteq \bR$, or $\bot$
      & Alg.~\ref{alg:minimal}, Thm.~\ref{thm:minimal} & $O(n+m)$ \\
    \textsc{MinimumGFD} & a GFD set $\bZ$ with $\bI \subseteq \bZ \subseteq \bR$ of minimum size, or $\bot$
      & Alg.~\ref{alg:minimum}, Thm.~\ref{thm:minimum} & $O(n(n+m))$ \\
    \midrule
    \multicolumn{4}{@{}l}{\emph{Enumeration}: for given $\bX$, $\bY$, $\bI$, and $\bR$, list all} \\
    \textsc{ListGFD} & GFD sets $\bZ$ with $\bI \subseteq \bZ \subseteq \bR$
      & Alg.~\ref{alg:list}, Cor.~\ref{cor:enum} & $O(n(n+m))$ delay \\
    \textsc{ListMinimalGFD} & minimal GFD sets $\bZ$ with $\bI \subseteq \bZ \subseteq \bR$
      & Alg.~\ref{alg:listminimal}, Thm.~\ref{thm:listminimal} & $O(n(n+m))$ delay \\
    \midrule
    \multicolumn{4}{@{}l}{\emph{Undirected graphs}: for a given undirected graph and sets $\bS$, $\bT$, $\bI$, and $\bR$, list all} \\
    \textsc{ListMinimalSeparator} & minimal $\bS$-$\bT$-separators $\bZ$ with $\bI \subseteq \bZ \subseteq \bR$
      & Alg.~\ref{alg:listminsep}, Thm.~\ref{thm:listminsep} & $O(n(n+m))$ delay \\
    \bottomrule
  \end{tabular}
\end{table}

\subsection{Computing $\Zi$ and $\Zii$, finding and testing GFD sets}

\begin{lemma}\label{lem:sets}
  The sets $\Zi$ and $\Zii$ can be computed in time $O(n+m)$.
\end{lemma}
\begin{proof}
  As shown by \citet{wienobst2024linear}, $\Zi$ consists of the vertices of
  $\bR \setminus (\bX \cup \bY)$ that are not reached by Bayes-Ball started at $\bX$ in
  $\gG_{\underline{\bX}}$ with empty conditioning set. $\An_\gD(\bY \cup \bI)$ is
  computed by a graph search from $\bY \cup \bI$ that follows edges backwards
  and never moves from a vertex of $\bX$ to its parents. Both searches run in
  time $O(n+m)$.
\end{proof}

\begin{algorithm}[t]
  \DontPrintSemicolon
  \SetKwInOut{Input}{input}\SetKwInOut{Output}{output}
  \Input{A DAG $\gG = (\bV, \bE)$ and sets $\bX$, $\bY$, $\bI \subseteq \bR \subseteq \bV$.}
  \Output{A GFD set $\bZ$ relative to $(\bX,\bY)$ with $\bI \subseteq \bZ \subseteq \bR$, or $\bot$.}
  Compute $\Zi$ and $\Zii$ (Lemma~\ref{lem:sets}).\;
  \lIf{$\bI \not\subseteq \Zii$}{\Return $\bot$}
  Run Bayes-Ball started at $\bX$ in $\gD = \gG_{\overline{\bX}}$ given $\Zii$.\;
  \lIf{it reaches a vertex of $\bY$}{\Return $\bot$}
  \Return $\Zii$
  \caption{\textsc{FindGFD}: finding a GFD set in time $O(n+m)$.}
  \label{alg:find}
\end{algorithm}

\begin{theorem}\label{thm:find}
  Algorithm~\ref{alg:find} returns a GFD set $\bZ$ relative to $(\bX, \bY)$
  with $\bI \subseteq \bZ \subseteq \bR$ if one exists, and $\bot$ otherwise,
  in time $O(n+m)$.
\end{theorem}
\begin{proof}
  Correctness follows from Theorem~\ref{thm:idea}, since Bayes-Ball decides
  $(\bX \indep \bY \mid \Zii)_\gD$. The runtime follows from
  Lemma~\ref{lem:sets} and the linear runtime of Bayes-Ball.
\end{proof}

\begin{corollary}\label{cor:test}
  Given $\bZ$, it can be tested in time $O(n+m)$ whether $\bZ$ is a GFD set
  relative to $(\bX, \bY)$.
\end{corollary}
\begin{proof}
  Check disjointness, and run Bayes-Ball twice, for GFD(1) in
  $\gG_{\underline{\bX}}$ and for GFD(2) in $\gG_{\overline{\bX}}$.
  Alternatively, call Algorithm~\ref{alg:find} with $\bI = \bR = \bZ$. Then
  $\Zii = \bZ$ if $\bZ$ satisfies GFD(1), since $\bZ \subseteq \An_\gD(\bZ)$.
\end{proof}

With $\bI = \emptyset$ and $\bR$ the set of observed variables,
Algorithm~\ref{alg:find} decides whether the causal effect can be identified
by the front-door formula with a GFD set.

\subsection{A moral graph of linear size}\label{sec:moral:lin}

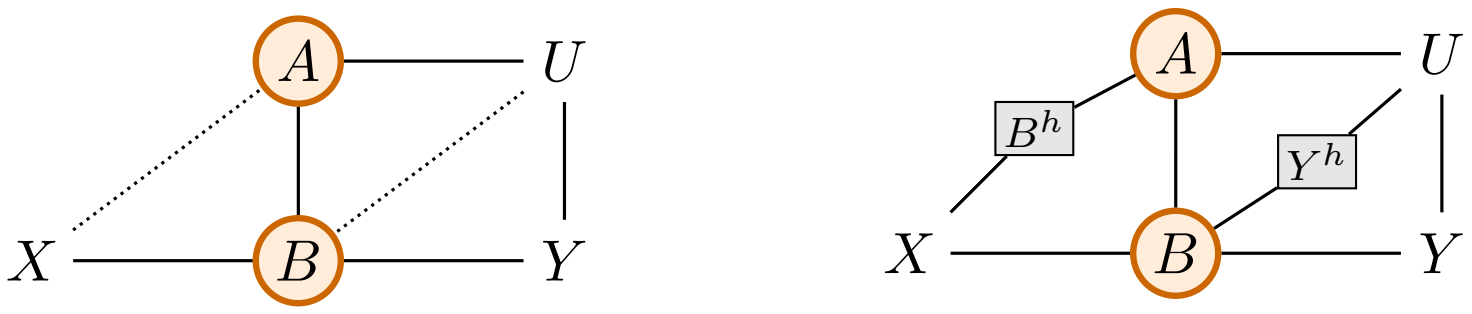
\begin{figure}[t]
  \centering
  \tikzset{hub/.style={rectangle, draw, fill=black!10, inner sep=1.5pt, minimum size=0pt, font=\scriptsize}}
  \begin{tikzpicture}[scale=1.1]
    \node[gv] (x) at (0,0) {$X$};
    \node[sepv] (b) at (1.6,0) {$B$};
    \node[gv] (y) at (3.2,0) {$Y$};
    \node[sepv] (a) at (1.6,1.2) {$A$};
    \node[gv] (u) at (3.2,1.2) {$U$};
    \draw[und] (x) -- (b); \draw[und] (b) -- (y); \draw[und] (a) -- (b);
    \draw[und] (u) -- (a); \draw[und] (u) -- (y);
    \draw[und, densely dotted] (x) -- (a); \draw[und, densely dotted] (u) -- (b);
    \node at (1.6,-0.75) {(a) $\gM_\emptyset$};
  \end{tikzpicture}
  \hspace{1.5cm}
  \begin{tikzpicture}[scale=1.1]
    \node[gv] (x) at (0,0) {$X$};
    \node[sepv] (b) at (1.6,0) {$B$};
    \node[gv] (y) at (3.2,0) {$Y$};
    \node[sepv] (a) at (1.6,1.2) {$A$};
    \node[gv] (u) at (3.2,1.2) {$U$};
    \node[hub] (bh) at (0.75,0.75) {$B^h$};
    \node[hub] (yh) at (2.45,0.55) {$Y^h$};
    \draw[und] (x) -- (b); \draw[und] (b) -- (y); \draw[und] (a) -- (b);
    \draw[und] (u) -- (a); \draw[und] (u) -- (y);
    \draw[und] (x) -- (bh); \draw[und] (a) -- (bh);
    \draw[und] (b) -- (yh); \draw[und] (u) -- (yh);
    \node at (1.6,-0.75) {(b) $\gM^{\mathrm{lin}}_\emptyset$};
  \end{tikzpicture}
  \caption{(a) The moral graph $\gM_\emptyset$ for the running example
    (Fig.~\ref{fig:examples}(a)). The dotted edges connect co-parents ($X$ and
    $A$ of $B$; $U$ and $B$ of $Y$). (b) The linear-size moral graph
    $\gM^{\mathrm{lin}}_\emptyset$ (Section~\ref{sec:moral:lin}). Instead of
    connecting co-parents directly, the parents of $B$ are connected to the
    hub $B^h$, and the parents of $Y$ to the hub $Y^h$. 
    The hubs $A^h$, $X^h$, and $U^h$ are not shown in the figure, as they do not affect separation.
    The hubs $X^h$ and $U^h$ would have no neighbors, as $X$ and $U$ have no parents, and $A^h$ would have
    the single neighbor $U$. 
    In both graphs, the GFD set $\{A,B\}$ (circled) separates $X$ and $Y$.}
  \label{fig:moral}
\end{figure}

The moral graph $\gM_\bI$ of Lemma~\ref{lem:mono} may have $\Theta(n^2)$ edges,
because the parents of each vertex form a clique. We replace each such clique
by a star around a new hub vertex.

\begin{definition}
  Let $\bA := \An_\gD(\bX \cup \bY \cup \bI)$. The graph $\Mlin$ is the
  undirected graph with vertices $\bA \cup \{C^h \mid C \in \bA\}$ and the
  following edges, for every edge $P \rightarrow C$ of $\gD$ with $C \in \bA$
  (then also $P \in \bA$): $P \undirected C$ and $P \undirected C^h$.
\end{definition}

\begin{lemma}\label{lem:lin}
  $\Mlin$ has at most $2n$ vertices and at most $2m$ edges and can be constructed in time
  $O(n+m)$. For every $\bZ \subseteq \bA$, $\bZ$ separates $\bX$ and $\bY$
  in $\Mlin$ if, and only if, it does so in $\gM_\bI$.
\end{lemma}
\begin{proof}
  There is at most one hub per vertex of $\bA$, and every edge $P \rightarrow C$
  of $\gD$ yields at most two edges of $\Mlin$; this shows the size bound, and
  the construction time is clear. Every edge of $\gM_\bI$
  is either an edge of $\Mlin$, or connects two parents $P, P'$ of some $C
  \in \bA$; in the latter case, $P \undirected C^h \undirected P'$ is a path in $\Mlin$.
  Conversely, the neighbors of a hub $C^h$ are parents of $C \in \bA$ and,
  hence, pairwise adjacent in $\gM_\bI$. Hubs are never in $\bZ$. Replacing
  every subpath $P \undirected C^h \undirected P'$ of a path in $\Mlin$ by the
  edge $P \undirected P'$ of $\gM_\bI$, and vice versa, transforms paths $\bX
  \edgestar \bY$ that avoid $\bZ$ into such paths of the other graph.
\end{proof}

\begin{example}
For the running example (Fig.~\ref{fig:examples}(a)), 
the moral graphs $\gM_\emptyset$ and $\gM^{\mathrm{lin}}_\emptyset$ are
shown in Fig.~\ref{fig:moral}. In $\gM_\emptyset$, the neighbors of $X$ are $A$
and $B$; in $\gM^{\mathrm{lin}}_\emptyset$, they are $B$ and the hub $B^h$, whose
only other neighbor is $A$. Hence, in both graphs, $\{A,B\}$ separates $X$
and $Y$, and it is the only subset of $\bR$ that does.
\end{example}

\subsection{Minimal GFD sets}

A GFD set $\bZ$ with $\bI \subseteq \bZ \subseteq \bR$ is \emph{$\bI$-inclusion minimal} if no
set $\bZ'$ with $\bI \subseteq \bZ' \subsetneq \bZ$ is a GFD set. Throughout
this paper, ``minimal'' always means this $\bI$-inclusion minimality, i.e.,
minimality among the sets that contain $\bI$.

\begin{algorithm}[t]
  \DontPrintSemicolon
  \SetKwInOut{Input}{input}\SetKwInOut{Output}{output}
  \Input{A DAG $\gG = (\bV, \bE)$ and sets $\bX$, $\bY$, $\bI \subseteq \bR \subseteq \bV$.}
  \Output{A minimal GFD set $\bZ$ with $\bI \subseteq \bZ \subseteq \bR$, or $\bot$.}
  $\bZ_0 := \textsc{FindGFD}(\gG, \bX, \bY, \bI, \bR)$;
  \lIf{$\bZ_0 = \bot$}{\Return $\bot$}
  Construct $\Mlin$.\;
  $\bC_\bX :=$ vertices reachable from $\bX$ in $\Mlin$ without visiting $\bZ_0$.\;
  $\bZ_\bX := \bI \cup \{ Z \in \bZ_0 \mid Z \text{ has a neighbor in } \bC_\bX\}$.\;
  $\bC_\bY :=$ vertices reachable from $\bY$ in $\Mlin$ without visiting $\bZ_\bX$.\;
  \Return $\bI \cup \{ Z \in \bZ_\bX \mid Z \text{ has a neighbor in } \bC_\bY\}$
  \caption{\textsc{MinimalGFD}: finding a minimal GFD set in time $O(n+m)$.}
  \label{alg:minimal}
\end{algorithm}

\begin{theorem}\label{thm:minimal}
  Algorithm~\ref{alg:minimal} returns a minimal GFD set
  $\bZ$ relative to $(\bX, \bY)$ with $\bI \subseteq \bZ \subseteq \bR$ if a
  GFD set with these constraints exists, and $\bot$ otherwise, in time
  $O(n+m)$.
\end{theorem}
\begin{proof}
  If no GFD set exists, the algorithm returns $\bot$ by
  Theorem~\ref{thm:find}. Otherwise, $\bZ_0 = \Zii$ is a GFD set. Let
  $\bA$ be as in Lemma~\ref{lem:mono}. All sets considered below lie between
  $\bI$ and $\bZ_0 \subseteq \bA \setminus (\bX \cup \bY)$. By
  Lemmas~\ref{lem:mono} and~\ref{lem:lin}, such a set satisfies GFD(2) if, and
  only if, it separates $\bX$ and $\bY$ in $\Mlin$. Each such set satisfies
  GFD(1), since $\bZ_0 \subseteq \Zi$.

  \emph{$\bZ_\bX$ and the output $\bZ$ are separators.} No vertex of $\bC_\bX$
  is in $\bZ_0$, every vertex outside $\bC_\bX$ with a neighbor in $\bC_\bX$
  is in $\bZ_0$ and thus in $\bZ_\bX$, and $\bC_\bX \cap \bY = \emptyset$
  since $\bZ_0$ separates. Hence, $\bC_\bX$ is the set of vertices reachable
  from $\bX$ without visiting $\bZ_\bX$, and $\bZ_\bX$ separates. With the
  same argument, $\bC_\bY$ is the set of vertices reachable from $\bY$
  without visiting $\bZ$, and $\bC_\bY \cap \bX = \emptyset$ since
  $\bZ_\bX$ separates. Hence, $\bZ$ separates.

  \emph{Minimality.} Let $Z \in \bZ \setminus \bI$. Then $Z$ has a neighbor in
  $\bC_\bX$ and a neighbor in $\bC_\bY$. Every vertex of $\bC_\bX$ is
  connected to $\bX$ within $\bC_\bX$, and every vertex of $\bC_\bY$ to $\bY$
  within $\bC_\bY$. Both sets avoid $\bZ$, so $\bZ \setminus \{Z\}$ does not
  separate $\bX$ and $\bY$. Now let $\bI \subseteq \bZ' \subsetneq \bZ$ and
  pick $Z \in \bZ \setminus \bZ'$, so $Z \not\in \bI$. If $\bZ'$ were a GFD
  set, then $\bZ \setminus \{Z\} \supseteq \bZ'$ would satisfy GFD(2) by
  Lemma~\ref{lem:mono}, a contradiction.

  The runtime follows from Theorem~\ref{thm:find}, Lemma~\ref{lem:lin}, and
  the linear runtime of the two graph searches.
\end{proof}

\begin{corollary}\label{cor:testminimal}
  Given sets $\bI \subseteq \bZ$, it can be tested in time $O(n+m)$ whether
  $\bZ$ is a minimal GFD set relative to $(\bX, \bY)$.
\end{corollary}
\begin{proof}
  We call Algorithm~\ref{alg:minimal} with $\bR = \bZ$ and check whether it
  returns $\bZ$. If $\bZ$ is a minimal GFD set, the algorithm
  returns a minimal GFD set $\bZ'$ with $\bI \subseteq \bZ'
  \subseteq \bZ$ (Theorem~\ref{thm:minimal}), and the minimality of $\bZ$
  gives $\bZ' = \bZ$. Conversely, if the algorithm returns $\bZ$, then $\bZ$
  is a minimal GFD set by Theorem~\ref{thm:minimal}.
\end{proof}

In general, there is no monotonicity outside of $\bA$: adding a non-ancestor
of $\bY \cup \bI$ to a GFD set may open a path through a collider. This is
why all sets above are restricted to $\bA$.

\subsection{GFD sets of minimum size}

\begin{algorithm}[t]
  \DontPrintSemicolon
  \SetKwInOut{Input}{input}\SetKwInOut{Output}{output}
  \Input{A DAG $\gG = (\bV, \bE)$ and sets $\bX$, $\bY$, $\bI \subseteq \bR \subseteq \bV$.}
  \Output{A GFD set $\bZ$ of minimum size with $\bI \subseteq \bZ \subseteq \bR$, or $\bot$.}
  \lIf{$\textsc{FindGFD}(\gG, \bX, \bY, \bI, \bR) = \bot$}{\Return $\bot$}
  Construct $\Mlin$ and the network $\gN_\bI$ (see text)\;
  Compute a maximum $s$-$t$-flow in $\gN_\bI$, 
  and let
  $\mathcal{S}$ be the set of nodes reachable from $s$ in the final residual network.\;
  \Return $\bI \cup \{ V \mid V^- \in \mathcal{S},\ V^+ \not\in \mathcal{S}\}$
  \caption{\textsc{MinimumGFD}: finding a GFD set of minimum size in time $O(n(n+m))$.}
  \label{alg:minimum}
\end{algorithm}

The network $\gN_\bI$ is the standard network for minimum vertex separators in
$\Mlin$. It has a source $s$, a sink $t$, and two nodes $V^-$, $V^+$ for each
vertex $V$ of $\Mlin$. Its arcs are:
\begin{itemize}[leftmargin=*]
\item $V^- \to V^+$ with capacity $w(V) := 0$ if $V \in \bI$, $w(V) := 1$ if
  $V \in \Zii \setminus \bI$, and $w(V) := \infty$ otherwise (in particular,
  for hubs and for the vertices of $\bX \cup \bY$);
\item $U^+ \to V^-$ and $V^+ \to U^-$ with capacity $\infty$ for each edge $U
  \undirected V$ of $\Mlin$;
\item $s \to X^-$ for each $X \in \bX$ and $Y^+ \to t$ for each $Y \in \bY$,
  with capacity $\infty$.
\end{itemize}

\begin{theorem}\label{thm:minimum}
  Algorithm~\ref{alg:minimum} returns a GFD set relative to $(\bX, \bY)$ of
  minimum size among all GFD sets $\bZ$ with $\bI \subseteq \bZ \subseteq
  \bR$ if one exists, and $\bot$ otherwise, in time $O(n(n+m))$.
\end{theorem}
\begin{proof}
  Let $\bZ^*$ be a GFD set of minimum size with $\bI \subseteq \bZ^*
  \subseteq \bR$. It is minimal. By Lemma~\ref{lem:restrict},
  $\bZ^* \cap \bA$ is a GFD set, so $\bZ^* \subseteq \bA$. Also $\bZ^*
  \subseteq \Zi$, so $\bZ^* \subseteq \Zii$. Hence, it suffices to minimize
  $|\bZ|$ over the sets $\bI \subseteq \bZ \subseteq \Zii$ that separate
  $\bX$ and $\bY$ in $\Mlin$ (Lemmas~\ref{lem:mono} and~\ref{lem:lin}).

  Let $(\mathcal{S}, \mathcal{T})$ be an $s$-$t$-cut of finite capacity and
  $\bC := \{V \mid V^- \in \mathcal{S}, V^+ \in \mathcal{T}\}$. Then $\bC
  \subseteq \Zii$, and the capacity is at least $|\bC \setminus \bI|$. The
  set $\bC$ separates $\bX$ and $\bY$ in $\Mlin$. Indeed, let $X = V_0
  \undirected V_1 \undirected \dots \undirected V_k = Y$ be a path with no
  vertex in $\bC$. Then $V_0^- \in
  \mathcal{S}$, and $V_i^- \in \mathcal{S}$ implies $V_i^+ \in \mathcal{S}$
  (as $V_i \not\in \bC$) and then $V_{i+1}^- \in \mathcal{S}$ (as the arc
  $V_i^+ \to V_{i+1}^-$ has infinite capacity). Thus, $V_k^+ \in
  \mathcal{S}$, and the arc $V_k^+ \to t$ crosses the cut, contradicting its
  finite capacity.

  Conversely, let $\bI \subseteq \bZ \subseteq \Zii$ separate $\bX$ and
  $\bY$, and let $\bC'$ be the set of vertices reachable from $\bX$ in
  $\Mlin$ without visiting $\bZ$. Put $s$, $V^-$ and $V^+$ for $V \in \bC'$,
  and $Z^-$ for $Z \in \bZ$, into $\mathcal{S}$. The only arcs leaving
  $\mathcal{S}$ are arcs $Z^- \to Z^+$ with $Z \in \bZ$, so this cut has
  capacity at most $|\bZ \setminus \bI|$.

  Hence, the minimum cut computed by the algorithm yields a separator $\bC$
  with $|\bC \setminus \bI|$ minimum, and $\bI \cup \bC$ is a separator (and
  thus a GFD set) of minimum size. By Lemma~\ref{lem:lin}, the network has
  $O(n)$ nodes and $O(n+m)$ arcs.
  As $\Zii$ itself is a separator, the maximum flow is at most $|\Zii| \leq
  |\bR| \le n$. Hence, replacing the capacity $\infty$ by $n+1$ does not
  change the minimum cuts, and the maximum flow can be found by the augmenting
  path method with at most $|\bR|$ augmenting paths in time
  $O((|\bR|+1)(n+m)) \subseteq O(n(n+m))$.
\end{proof}

This is simpler than for Pearl's criterion, where minimum sets require a
reduction to a minimum-cut formulation of a closure problem. Since every set
satisfying Pearl's criterion is a GFD set (Proposition~\ref{prop:pearl}), a
minimum GFD set is never larger than a minimum set satisfying Pearl's
criterion.

\subsection{Enumerating all GFD sets}

The number of GFD sets can be exponential in $n$. Hence, the runtime of an
enumeration algorithm is measured by its \emph{delay}. An algorithm has delay
$f$ if each of the following is bounded by $f$
\citep{johnson1988generating}: the time until the first output, the time
between two consecutive outputs, and the time between the last output and
termination. A delay bound is thus a runtime bound per output that does not
depend on the number of outputs.

\begin{algorithm}[t]
  \DontPrintSemicolon
  \SetKwInOut{Input}{input}\SetKwInOut{Output}{output}
  \SetKwFunction{RecList}{Rec}\SetKwProg{Fn}{function}{}{}
  \Input{A DAG $\gG = (\bV, \bE)$ and sets $\bX$, $\bY$, $\bI \subseteq \bR \subseteq \bV$.}
  \Output{All GFD sets $\bZ$ relative to $(\bX,\bY)$ with $\bI \subseteq \bZ \subseteq \bR$.}
  Compute $\Zi$ (Lemma~\ref{lem:sets}).\;
  \Fn{\RecList{$\bI'$, $\bR'$}}{
    \lIf{$\textsc{FindGFD}(\gG, \bX, \bY, \bI', \bR') = \bot$}{\Return}
    \lIf{$\bI' = \bR'$}{output $\bI'$ and \Return}
    Choose $V \in \bR' \setminus \bI'$.\;
    \RecList{$\bI' \cup \{V\}$, $\bR'$}\;
    \RecList{$\bI'$, $\bR' \setminus \{V\}$}\;
  }
  \RecList{$\bI$, $\Zi \cup \bI$}\;
  \caption{\textsc{ListGFD}: listing all GFD sets with delay $O(n(n+m))$.}
  \label{alg:list}
\end{algorithm}

\begin{corollary}\label{cor:enum}
  Algorithm~\ref{alg:list} lists all GFD sets $\bZ$ relative to $(\bX, \bY)$
  with $\bI \subseteq \bZ \subseteq \bR$, each exactly once, with delay
  $O(n(n+m))$.
\end{corollary}
\begin{proof}
  Algorithm~\ref{alg:list} uses the standard backtracking scheme for
  separators \citep{van2014constructing}. Since GFD(1) is a condition on each
  single vertex, every GFD set $\bZ$ with $\bI \subseteq \bZ \subseteq \bR$
  satisfies $\bZ \subseteq \Zi$, so $\bR$ may be replaced by $\Zi \cup \bI$.
  By induction, a call $\textsc{Rec}(\bI', \bR')$ outputs exactly the GFD sets
  $\bZ$ with $\bI' \subseteq \bZ \subseteq \bR'$, each once. If
  \textsc{FindGFD} returns $\bot$, there are none (Theorem~\ref{thm:find}).
  If $\bI' = \bR'$, the only candidate is $\bI'$, and it is a GFD set, since
  \textsc{FindGFD} did not return $\bot$. Otherwise, these sets are
  partitioned into those that contain $V$ and those that do not.

  A call for which \textsc{FindGFD} does not return $\bot$ has at least one
  child with the same property. Each recursive call decreases $|\bR' \setminus
  \bI'|$, which is initially at most $|\bR|$. Hence, every such call leads to
  an output after at most $|\bR|$ further levels of recursion. Before the
  first output, between two consecutive outputs, and after the last output,
  at most $O(|\bR|)$ calls are made, each costing $O(n+m)$
  (Theorem~\ref{thm:find}). Thus, the delay is $O((|\bR|+1)(n+m)) \subseteq
  O(n(n+m))$.
\end{proof}

\subsection{Listing minimal vertex separators in undirected graphs}

\citet{van2014constructing} enumerate minimal separators in DAGs by applying
the algorithm of \citet{takata2010space} for listing minimal vertex
separators to the moral graph. We follow this approach for GFD sets and apply
it to $\Mlin$. As $\Mlin$ contains hubs, which must never be part of a
separator, and as we need the constraints $\bI \subseteq \bZ \subseteq \bR$,
we first state a version of Takata's algorithm with such constraints for
arbitrary undirected graphs.\footnote{Alternatively, one could delete the
  vertices of $\bI$, contract $\bS$ and $\bT$ (defined below) into single
  vertices, eliminate the vertices outside of $\bR$, i.e., delete them and
  make their neighborhoods cliques, and call Takata's algorithm unmodified.
  However, the additional edges can increase the delay from $O(n(n+m))$ to
  $O(n^3)$; for $\Mlin$, eliminating the hubs recreates the moral graph.
  Readers who are content with this bound may skip the rest of this
  subsection.} We use the formulation of Takata's recurrence
given by \citet{korhonen2020listing}.

Let $\gH$ be an undirected graph with $n$ vertices $V(\gH)$ and $m$ edges, 
let $\bS$ and
$\bT$ be disjoint nonempty sets of vertices, and let $\bI \subseteq \bR
\subseteq V(\gH) \setminus (\bS \cup \bT)$. A set $\bZ \subseteq V(\gH) \setminus
(\bS \cup \bT)$ is an \emph{$\bS$-$\bT$-separator} if every path $\bS
\edgestar \bT$ contains a vertex of $\bZ$. An $\bS$-$\bT$-separator $\bZ$ with $\bI \subseteq \bZ$ is \emph{minimal} if
no $\bS$-$\bT$-separator $\bZ'$ satisfies
$\bI \subseteq \bZ' \subsetneq \bZ$.
For a set $\bC$ of vertices, $N(\bC)$ denotes the set of vertices outside of
$\bC$ with a neighbor in $\bC$, and $N[\bC] := \bC \cup N(\bC)$.

Let $\gH'$ be the graph obtained from $\gH$ by deleting the vertices of $\bI$,
contracting $\bS$ into a single vertex $s$, and contracting $\bT$ into a
single vertex $t$ (without loops or parallel edges). The vertices of $\gH'$
other than $s$ and $t$ that are not in $\bR$ are called \emph{forbidden}; we
denote their set by $\bF$. An \emph{$s$-$t$-separator} of $\gH'$ is a set of
vertices other than $s$ and $t$ that intersects every path $s \edgestar t$; it is \emph{minimal} if no proper subset is an $s$-$t$-separator. Here,
the set $\bI$ can be ignored, because its vertices have been deleted. As is
customary, we write the single vertices $s$ and $t$ in lowercase.

\begin{lemma}\label{lem:sep:reduction}
  A set $\bZ$ is a minimal $\bS$-$\bT$-separator with $\bI
  \subseteq \bZ \subseteq \bR$ if, and only if, $\bZ = \bI \cup \bZ'$ for a
  minimal $s$-$t$-separator $\bZ'$ of $\gH'$ with $\bZ' \cap \bF = \emptyset$.
\end{lemma}
\begin{proof}
  For every $\bZ''$ with $\bI \subseteq \bZ'' \subseteq V(\gH) \setminus (\bS
  \cup \bT)$, the paths $\bS \edgestar \bT$ in $\gH$ that avoid $\bZ''$
  correspond to the paths $s \edgestar t$ in $\gH'$ that avoid $\bZ''
  \setminus \bI$. Hence, $\bZ''$ is an $\bS$-$\bT$-separator if, and only if,
  $\bZ'' \setminus \bI$ is an $s$-$t$-separator of $\gH'$.

  Let $\bZ$ be a minimal $\bS$-$\bT$-separator with $\bI
  \subseteq \bZ \subseteq \bR$. Then $\bZ' := \bZ \setminus \bI$ is an
  $s$-$t$-separator with $\bZ' \cap \bF = \emptyset$. For $\bZ''' \subsetneq
  \bZ'$, the set $\bI \cup \bZ''' \subsetneq \bZ$ is not an
  $\bS$-$\bT$-separator, so $\bZ'''$ is not an $s$-$t$-separator. Conversely,
  let $\bZ'$ be a minimal $s$-$t$-separator with $\bZ' \cap \bF = \emptyset$,
  i.e., $\bZ' \subseteq \bR \setminus \bI$. Then $\bZ := \bI \cup \bZ'
  \subseteq \bR$ is an $\bS$-$\bT$-separator. Every $\bZ''$ with $\bI
  \subseteq \bZ'' \subsetneq \bZ$ satisfies $\bZ'' \setminus \bI \subsetneq
  \bZ'$, so it is not an $\bS$-$\bT$-separator.
\end{proof}

For a set $\bC$ of vertices of $\gH'$, let $\mathrm{cl}_\bF(\bC)$, the \emph{closure} of $\bC$ under $\bF$, denote $\bC$
together with the last vertices of all paths $\bC \edgeplus \bF$
whose vertices, except the first, are in $\bF$. If $\bC$ is connected, then so
is $\mathrm{cl}_\bF(\bC)$, and $N(\mathrm{cl}_\bF(\bC)) \cap \bF = \emptyset$. For a
connected set $\bC$ with $s \in \bC$ and $N(\bC) \cap \bF = \emptyset$, and a
set $\bK \subseteq N(\bC)$, let $\Delta(\bC, \bK)$ be the set of minimal
$s$-$t$-separators $\bZ$ of $\gH'$ with $\bZ \cap (\bC \cup \bF) = \emptyset$
and $\bK \subseteq \bZ$.

\begin{lemma}\label{lem:takata}
  Let $\bC$ and $\bK$ be as above.
  \begin{enumerate}[label=(\alph*)]
  \item $\Delta(\bC, \bK) \neq \emptyset$ if, and only if, $t \not\in N[\bC]$
    and $\bK \subseteq N(\bC^t)$, where $\bC^t$ is the connected component of
    $\gH' \setminus N[\bC]$ that contains $t$.
  \item If $\bK = N(\bC)$ and $\Delta(\bC, \bK) \neq \emptyset$, then
    $\Delta(\bC, \bK) = \{N(\bC)\}$.
  \item For every $V \in N(\bC) \setminus \bK$, $\Delta(\bC, \bK)$ is the
    disjoint union of $\Delta(\mathrm{cl}_\bF(\bC \cup \{V\}), \bK)$ and
    $\Delta(\bC, \bK \cup \{V\})$.
  \end{enumerate}
\end{lemma}
\begin{proof}
  Without forbidden vertices, these statements are due to
  \citet{takata2010space}; see Propositions~1 and~2 of
  \citet{korhonen2020listing}. We include the proofs, as $\bF$ requires small
  changes. We use the well-known fact that an $s$-$t$-separator $\bZ$ is
  minimal if, and only if, every vertex of $\bZ$ has a neighbor in the
  component of $\gH' \setminus \bZ$ containing $s$ and in the one containing $t$.

  (a) Assume $t \not\in N[\bC]$ and $\bK \subseteq N(\bC^t)$, and let $\bZ :=
  N(\bC^t)$. A neighbor of $\bC^t$ lies in $N[\bC]$. It is not in $\bC$, since
  otherwise a vertex of $\bC^t$ would be in $N(\bC)$. Hence, $\bZ \subseteq
  N(\bC)$, so $\bZ \cap (\bC \cup \bF) = \emptyset$ and $s \not\in \bZ$. In
  $\gH' \setminus \bZ$, $\bC^t$ is the component containing $t$, and the component
  containing $s$ includes $\bC$. Every vertex of $\bZ$ has a neighbor in
  $\bC^t$ and, as $\bZ \subseteq N(\bC)$, one in $\bC$. Thus, $\bZ$ is a
  minimal $s$-$t$-separator in $\Delta(\bC, \bK)$. Conversely, let $\bZ \in
  \Delta(\bC, \bK)$, and let $\bD_s$ and $\bD_t$ be the components of $\gH' \setminus
  \bZ$ containing $s$ and $t$. As $\bC$ is connected and disjoint from $\bZ$,
  $\bC \subseteq \bD_s$, so $N(\bC) \subseteq \bD_s \cup \bZ$. Hence, $t
  \not\in N[\bC]$ and $\bD_t \cap N[\bC] = \emptyset$, which implies $\bD_t
  \subseteq \bC^t$. Every vertex of $\bK \subseteq \bZ$ has a neighbor in
  $\bD_t \subseteq \bC^t$ and is not in $\bC^t$ (as $\bK \subseteq N(\bC)$),
  so $\bK \subseteq N(\bC^t)$.

  (b) Every $\bZ \in \Delta(\bC, \bK)$ contains $N(\bC)$. By (a), $t \not\in
  N[\bC]$, so $N(\bC)$ is an $s$-$t$-separator, and minimality gives $\bZ =
  N(\bC)$.

  (c) $V \not\in \bF$, as $N(\bC) \cap \bF = \emptyset$. If $\bZ \in
  \Delta(\bC, \bK)$ contains $V$, then $\bZ \in \Delta(\bC, \bK \cup \{V\})$.
  Otherwise, $\bZ$ is disjoint from $\bC \cup \{V\} \cup \bF \supseteq
  \mathrm{cl}_\bF(\bC \cup \{V\})$, so $\bZ \in \Delta(\mathrm{cl}_\bF(\bC \cup
  \{V\}), \bK)$. Here, $\bK \subseteq N(\mathrm{cl}_\bF(\bC \cup \{V\}))$, since
  $\bK \subseteq N(\bC)$ contains neither $V$ nor forbidden vertices. The
  reverse inclusions hold by definition, and the two sets are disjoint.
\end{proof}

\begin{algorithm}[t]
  \DontPrintSemicolon
  \SetKwInOut{Input}{input}\SetKwInOut{Output}{output}
  \SetKwFunction{Rec}{Rec}\SetKwProg{Fn}{function}{}{}
  \Input{An undirected graph $\gH$, disjoint nonempty sets $\bS$, $\bT$, and $\bI \subseteq \bR \subseteq V(\gH) \setminus (\bS \cup \bT)$.}
  \Output{All minimal $\bS$-$\bT$-separators $\bZ$ with $\bI \subseteq \bZ \subseteq \bR$.}
  Construct $\gH'$ by deleting $\bI$ and contracting $\bS$ into $s$ and $\bT$ into $t$.\;
  Let $\bF$ be the set of vertices of $\gH'$ that are not in $\bR \cup \{s, t\}$.\;
  \Fn{\Rec{$\bC$, $\bK$}}{
    \lIf{$\bK = N(\bC)$}{output $\bI \cup \bK$ and \Return}
    Choose $V \in N(\bC) \setminus \bK$ and let $\bC' := \mathrm{cl}_\bF(\bC \cup \{V\})$.\;
    \lIf{$\Delta(\bC', \bK) \neq \emptyset$}{\Rec{$\bC'$, $\bK$}}
    \lIf{$\Delta(\bC, \bK \cup \{V\}) \neq \emptyset$}{\Rec{$\bC$, $\bK \cup \{V\}$}}
  }
  $\bC_0 := \mathrm{cl}_\bF(\{s\})$;
  \lIf{$\Delta(\bC_0, \emptyset) \neq \emptyset$}{\Rec{$\bC_0$, $\emptyset$}}
  \caption{\textsc{ListMinimalSeparator}: listing minimal vertex separators
    with constraints in undirected graphs. The emptiness tests use
    Lemma~\ref{lem:takata}(a).}
  \label{alg:listminsep}
\end{algorithm}

\begin{theorem}\label{thm:listminsep}
  Algorithm~\ref{alg:listminsep} lists all minimal
  $\bS$-$\bT$-separators $\bZ$ with $\bI \subseteq \bZ \subseteq \bR$, each
  exactly once, with delay $O(n(n+m))$.
\end{theorem}
\begin{proof}
  By Lemma~\ref{lem:sep:reduction}, we have to list the sets $\bI \cup \bZ$
  for $\bZ \in \Delta(\bC_0, \emptyset)$. Note that every minimal
  $s$-$t$-separator disjoint from $\bF$ is disjoint from $\bC_0 \subseteq
  \{s\} \cup \bF$. By induction on $|V(\gH')| - |\bC| - |\bK|$,
  Lemma~\ref{lem:takata}(b) and~(c) show that a call $\Rec(\bC, \bK)$ with
  $\Delta(\bC, \bK) \neq \emptyset$ outputs $\bI \cup \bZ$ for every $\bZ \in
  \Delta(\bC, \bK)$, each exactly once. The tests of
  Lemma~\ref{lem:takata}(a) only skip calls with empty $\Delta$.

  $\gH'$ has at most $n$ vertices and $m$ edges and can be constructed in time
  $O(n+m)$. Apart from its recursive calls, a call computes $N(\bC)$ and
  $\mathrm{cl}_\bF(\bC \cup \{V\})$ and performs two emptiness tests. Each takes
  time $O(n+m)$. Every call is made with $\Delta(\bC, \bK) \neq \emptyset$,
  so $t \not\in N(\bC)$ by Lemma~\ref{lem:takata}(a). As $N(\bC) \cap \bF =
  \emptyset$ and $s \in \bC$, we have $N(\bC) \subseteq \bR \setminus \bI$.
  Each recursive call thus moves a vertex $V \in N(\bC) \setminus \bK
  \subseteq \bR \setminus \bI$ that is not in $\bC \cup \bK$ into $\bC$ or
  into $\bK$, and $\bC$ and $\bK$ only grow in further recursive calls. Hence,
  the recursion depth is at most $|\bR \setminus \bI| \le n$. By
  Lemma~\ref{lem:takata}(b) and~(c), a call with $\Delta(\bC, \bK) \neq
  \emptyset$ either outputs a set or has a child with non-empty $\Delta$.
  Hence, after an output, the algorithm returns from at most $|\bR|$ calls
  and starts at most $|\bR|$ new calls before the next output or its
  termination. Thus, the delay is $O((|\bR|+1)(n+m)) \subseteq O(n(n+m))$.
\end{proof}

\subsection{Listing minimal GFD sets}

With Algorithm~\ref{alg:listminsep}, listing the minimal GFD sets reduces to
computing $\Zii$ and $\Mlin$ (Algorithm~\ref{alg:listminimal}).

\begin{algorithm}[t]
  \DontPrintSemicolon
  \SetKwInOut{Input}{input}\SetKwInOut{Output}{output}
  \Input{A DAG $\gG = (\bV, \bE)$ and sets $\bX$, $\bY$, $\bI \subseteq \bR \subseteq \bV$.}
  \Output{All minimal GFD sets $\bZ$ relative to $(\bX,\bY)$ with $\bI \subseteq \bZ \subseteq \bR$.}
  Compute $\Zi$ and $\Zii$ (Lemma~\ref{lem:sets}).\;
  \lIf{$\bI \not\subseteq \Zii$}{\Return}
  Construct $\Mlin$.\;
  $\textsc{ListMinimalSeparator}(\Mlin, \bX, \bY, \bI, \Zii)$\;
  \caption{\textsc{ListMinimalGFD}: listing all minimal GFD sets with delay
    $O(n(n+m))$.}
  \label{alg:listminimal}
\end{algorithm}

\begin{lemma}\label{lem:minimal:sep}
  A set $\bZ$ is a minimal GFD set relative to $(\bX, \bY)$
  with $\bI \subseteq \bZ \subseteq \bR$ if, and only if, $\bI \subseteq
  \Zii$ and $\bZ$ is a minimal $\bX$-$\bY$-separator in
  $\Mlin$ with $\bI \subseteq \bZ \subseteq \Zii$.
\end{lemma}
\begin{proof}
  If $\bI \not\subseteq \Zii$, no GFD set $\bZ$ with $\bI \subseteq \bZ
  \subseteq \bR$ exists (Theorem~\ref{thm:idea}), so both sides are false.
  Let $\bI \subseteq \Zii$. For every $\bZ'$ with $\bI \subseteq \bZ'
  \subseteq \Zii$, the set $\bZ'$ is a GFD set if, and only if, it separates
  $\bX$ and $\bY$ in $\Mlin$, by Lemmas~\ref{lem:mono} and~\ref{lem:lin},
  and since $\Zii \subseteq \Zi$.

  Let $\bZ$ be a minimal GFD set with $\bI \subseteq \bZ
  \subseteq \bR$. As shown in the proof of Theorem~\ref{thm:minimum}, $\bZ
  \subseteq \Zii$, so $\bZ$ separates $\bX$ and $\bY$ in $\Mlin$. A separator
  $\bZ'$ with $\bI \subseteq \bZ' \subsetneq \bZ$ would be a GFD set,
  contradicting minimality. Conversely, let $\bZ$ be a minimal $\bX$-$\bY$-separator in $\Mlin$ with $\bI \subseteq \bZ \subseteq
  \Zii$. Then $\bZ$ is a GFD set with $\bI \subseteq \bZ \subseteq \bR$, and a
  GFD set $\bZ'$ with $\bI \subseteq \bZ' \subsetneq \bZ$ would be a
  separator, contradicting minimality.
\end{proof}

\begin{theorem}\label{thm:listminimal}
  Algorithm~\ref{alg:listminimal} lists all minimal GFD sets
  $\bZ$ relative to $(\bX, \bY)$ with $\bI \subseteq \bZ \subseteq \bR$, each
  exactly once, with delay $O(n(n+m))$.
\end{theorem}
\begin{proof}
  Correctness follows from Lemma~\ref{lem:minimal:sep} and
  Theorem~\ref{thm:listminsep}, applied with $\bS = \bX$, $\bT = \bY$ and
  $\Zii$ in place of $\bR$. Note that $\bI \subseteq \Zii \subseteq \bA
  \setminus (\bX \cup \bY)$, which is a subset of the vertices of $\Mlin$.
  Computing $\Zii$ and $\Mlin$ takes time $O(n+m)$ (Lemmas~\ref{lem:sets}
  and~\ref{lem:lin}). Since $\Mlin$ has at most $2n$ vertices and $2m$ edges
  (Lemma~\ref{lem:lin}), Theorem~\ref{thm:listminsep}, applied to $\Mlin$,
  gives delay $O(n(n+m))$.
\end{proof}

\section{Front-door adjustment in CPDAGs}\label{sec:cpdag}

The previous sections assume that the causal DAG is known. Often, however,
only its Markov equivalence class is known, for instance if it has been
learned from observational data. In this section, we extend the GFD
criterion to CPDAGs, which represent Markov equivalence classes. We show that
it can be decided by collapsing the treatments into a single vertex and
applying the two conditions of Definition~\ref{def:gfd} to two DAGs, and that
all algorithms of Section~\ref{sec:algorithms} carry over. Apart from Definition~\ref{def:gfd}
and the algorithms of Section~\ref{sec:algorithms}, the section is
self-contained, except for the notation of Section~\ref{sec:prelim}.

\paragraph{CPDAGs.} A partially directed graph $\gC$ has directed edges $A
\to B$ and undirected edges $A \undirected B$. We write $\Pa_\gC(V)$ for the
vertices $A$ with $A \to V$, $\Ch_\gC(V)$ for the vertices $A$ with $V \to A$,
and $\Sib_\gC(V)$ for the vertices $A$ with $A \undirected V$; for sets, we
take unions. For a set $\bS$ of vertices, $\gC
\setminus \bS$ denotes $\gC$ with the vertices of $\bS$ deleted, and likewise
for DAGs. The \emph{chain components} of $\gC$
are the connected components of the graph formed by the undirected edges. A
CPDAG $\gC$ represents a Markov equivalence class $[\gC]$ of DAGs, the
\emph{members} of $\gC$: all DAGs in the class have the skeleton of $\gC$, and
the directed edges of $\gC$ are those that have the same orientation in all
members \citep{andersson1997characterization}. DAGs are Markov equivalent if,
and only if, they have the same skeleton and the same v-structures
\citep{verma1990equivalence}. We use the following known facts.

\begin{enumerate}[label=(F\arabic*), leftmargin=3em]
\item\label{f:members} A DAG $\gG$ is a member of $[\gC]$ if, and only if, $\gG$
  contains the directed edges of $\gC$ and orients the undirected edges of each
  chain component acyclically and without v-structures
  \citep{andersson1997characterization}. In particular, the chain components
  can be oriented independently of each other.
\item\label{f:parents} All vertices of a chain component have the same
  parents in $\gC$, i.e., $\Pa_\gC(A) = \Pa_\gC(B)$ for every undirected edge $A
  \undirected B$. Indeed, if $P \to A$, then $P$ is adjacent to $B$, since
  $P \to A \undirected B$ with $P$ and $B$ non-adjacent cannot occur in a
  CPDAG; and the edge is $P \to B$, since $P \undirected B$ or $B \to P$
  would close a partially directed cycle, which a CPDAG does not contain
  \citep{andersson1997characterization}.
\item\label{f:source} For every vertex $V$, there is a member of $[\gC]$ in
  which $V$ has no parent in its chain component. Chain components are
  chordal \citep{andersson1997characterization}. Orient the component of $V$
  along an ordering computed by maximum cardinality search started at $V$,
  i.e., from earlier to later vertices. The reverse of this ordering is a
  perfect elimination ordering \citep{tarjan1984simple}. Hence, the earlier
  neighbors of every vertex form a clique, so the orientation is acyclic and
  has no v-structures, and \ref{f:members} applies. In particular, every
  undirected edge of $\gC$ occurs in both orientations in $[\gC]$.
\end{enumerate}

\begin{definition}\label{def:gfd:cpdag}
  Let $\gC$ be a CPDAG and let $\bX$, $\bY$, $\bZ$ be pairwise disjoint with
  $\bI \subseteq \bZ \subseteq \bR$. The set $\bZ$ is a \emph{GFD set}
  relative to $(\bX, \bY)$ in $\gC$ if it is a GFD set relative to $(\bX,
  \bY)$ in every member of $[\gC]$.
\end{definition}

As for covariate adjustment in Markov equivalence classes
\citep{perkovic2018complete}, the front-door formula is then valid, no matter
which member of $[\gC]$ is the true causal DAG.

\begin{figure}[t]
  \centering
  \begin{tikzpicture}[scale=0.95]
    \node[gv] (x) at (0,0) {$X$};
    \node[gv] (a) at (1.2,0) {$A$};
    \node[gv] (z) at (2.4,0) {$Z$};
    \node[gv] (b) at (2.4,1.1) {$B$};
    \node[gv] (y) at (3.6,0) {$Y$};
    \draw[und] (x) -- (a); \draw[arc] (a) -- (z); \draw[arc] (b) -- (z);
    \draw[arc] (z) -- (y);
    \node at (1.8,-0.75) {(a)};
  \end{tikzpicture}
  \hfill
  \begin{tikzpicture}[scale=0.95]
    \node[gv] (x) at (0,0) {$X$};
    \node[gv] (a) at (1.2,0) {$A$};
    \node[gv] (y) at (2.4,0) {$Y$};
    \draw[und] (x) -- (a); \draw[und] (a) -- (y);
    \node at (1.2,-0.75) {(b)};
  \end{tikzpicture}
  \hfill
  \begin{tikzpicture}[scale=0.95]
    \node[gv] (x) at (0,0) {$X$};
    \node[gv] (a) at (1.2,0) {$A$};
    \node[gv] (y) at (2.4,0) {$Y$};
    \draw[arc] (x) -- (a); \draw[arc] (y) -- (a);
    \node at (1.2,-0.75) {(c)};
  \end{tikzpicture}
  \hfill
  \begin{tikzpicture}[scale=0.95]
    \node[gv] (x) at (0,0) {$\hat X$};
    \node[gv] (a) at (1.2,0) {$A$};
    \node[gv] (y) at (2.4,0) {$Y$};
    \draw[arc] (x) -- (a); \draw[arc] (y) -- (a);
    \draw[arc, orange!80!black, very thick] (x) to[bend left=40] (y);
    \node at (1.2,-0.75) {(d)};
  \end{tikzpicture}
  \caption{Definition~\ref{def:gfd} cannot be applied to a CPDAG directly
    (Example~\ref{ex:cpdag:naive}). (a)~The set $\{Z\}$ satisfies GFD(1) in
    the member with $X \rightarrow A$, but not in the member with $A
    \rightarrow X$. (b)~$\bZ = \emptyset$ satisfies GFD(2) in the members
    $Y \rightarrow A \rightarrow X$ and $Y \leftarrow A \rightarrow X$, but
    not in $X \rightarrow A \rightarrow Y$. (c)~Starting from the member $Y
    \rightarrow A \rightarrow X$ and only turning the undirected edge at $X$
    away from $X$ wrongly accepts $\emptyset$, as $A$ is a collider. (d)~The
    graph $\gH^+$ of Definition~\ref{def:cpdag:H} for (b), built from the same
    member: as $Y$ is reachable from $X$ by undirected edges, it also
    becomes a child of $\hat X$ (thick), and $\emptyset$ is correctly
    rejected.}
  \label{fig:cpdag:naive}
\end{figure}
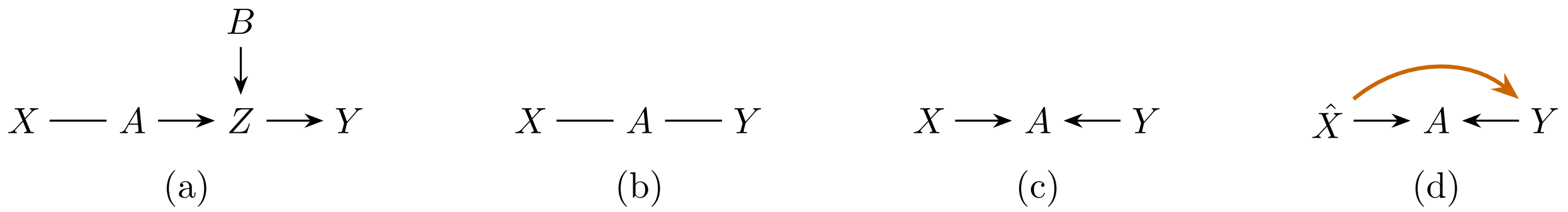

Definition~\ref{def:gfd} cannot simply be applied to $\gC$ itself, because
GFD(1) and GFD(2) refer to the graphs without the edges out of or into
$\bX$. Which edges these are depends on the orientation of the undirected
edges at $\bX$, and the resulting graphs of different members are in general
not Markov equivalent.

\begin{example}\label{ex:cpdag:naive}
  In the CPDAG of Fig.~\ref{fig:cpdag:naive}(a) with $\bX = \{X\}$ and $\bY =
  \{Y\}$, the set $\{Z\}$ satisfies GFD(1) in the member with $X \rightarrow
  A$, where removing the edges out of $X$ isolates $X$. It does not satisfy
  GFD(1) in the member with $A \rightarrow X$, because of the back-door path
  $X \leftarrow A \rightarrow Z$. Thus, deleting the undirected edges at
  $\bX$ before checking GFD(1) would wrongly accept $\{Z\}$. In the CPDAG
  $X \undirected A \undirected Y$ of Fig.~\ref{fig:cpdag:naive}(b), $\bZ = \emptyset$ violates
  GFD(2) only in the member $X \rightarrow A \rightarrow Y$, so deleting the
  undirected edges at $\bX$ before checking GFD(2) would wrongly accept
  $\emptyset$ as well.
\end{example}

Instead, the undirected edges at $\bX$ have to be turned \emph{into} $\bX$
for GFD(1) and \emph{out of} $\bX$ for GFD(2), where, for GFD(2), every
vertex that is connected to $\bX$ by undirected edges becomes a child of
$\bX$ (Fig.~\ref{fig:cpdag:naive}(c) and~(d) show why the latter is needed).
It suffices to do this for a single vertex $\hat X$ that replaces all of
$\bX$.

\begin{definition}\label{def:cpdag:H}
  Let $\gC$ be a CPDAG, $\bX$ a set of vertices, and $\gG_0 \in [\gC]$ an
  arbitrary member. Let $\bP$ be the set of vertices $P$ for which there is
  a proper path $\bX \undirectedplus P$, and let
  \[
    \bW := (\Pa_\gC(\bX) \cup \Sib_\gC(\bX)) \setminus \bX, \qquad \bK :=
    (\Ch_\gC(\bX) \cup \bP) \setminus \bX.
  \]
  Let $\hat X$ be a new vertex. We define the DAGs
  \begin{align*}
    \gH^- &:= (\gG_0 \setminus \bX) \cup \{ W \to \hat X \mid W \in \bW\}, \\
    \gH^+ &:= (\gG_0 \setminus \bX) \cup \{ \hat X \to K \mid K \in \bK \}.
  \end{align*}
\end{definition}

Thus, $\bX$ is collapsed into $\hat X$. In $\gH^-$, the parents of $\hat X$
are all vertices that are parents of $\bX$ in some member. In $\gH^+$, the
children of $\hat X$ are the children of $\bX$ in $\gC$ and all vertices that
are connected to $\bX$ by undirected edges. Both graphs are acyclic and have
$O(n+m)$ edges, where $n$ and $m$ are the numbers of vertices and edges of
$\gC$, and $\hat X$ has no outgoing edges in $\gH^-$ and no incoming edges in
$\gH^+$. Hence, the following theorem states that the GFD sets in $\gC$
are exactly the sets that satisfy GFD(1) in $\gH^-$ and GFD(2) in $\gH^+$,
relative to the single treatment $\hat X$.

\begin{theorem}\label{thm:cpdag}
  Let $\gC$ be a CPDAG, $\gG_0 \in [\gC]$, and let $\bX$, $\bY$, $\bZ$ be
  pairwise disjoint. Let $\gH^-$ and $\gH^+$ be constructed from $\gG_0$ as in
  Definition~\ref{def:cpdag:H}. Then $\bZ$ is a GFD set relative to $(\bX,
  \bY)$ in $\gC$ if, and only if,
  \[
    (\bZ \indep \hat X)_{\gH^-} \quad\text{and}\quad (\hat X \indep \bY \mid
    \bZ)_{\gH^+}.
  \]
\end{theorem}

Neither graph needs to be Markov equivalent to a member, or to a member
with edges removed. In $\gH^-$, the collapse creates v-structures $W \rightarrow
\hat X \leftarrow W'$, but they do not matter, since only d-separation from
$\hat X$ given $\emptyset$ is tested. In $\gH^+$, there may be v-structures
$\hat X \rightarrow K \leftarrow B$ with $K \in \bP$ that occur in no member.
The first condition makes them harmless: it implies that no vertex of $\bP$
is an ancestor of $\bZ$ (Lemma~\ref{lem:cpdag:gfd1}), so such colliders are
always blocked. For this reason, the two conditions cannot be separated:
$(\hat X \indep \bY \mid \bZ)_{\gH^+}$ alone is not equivalent to GFD(2)
holding in every member.

\begin{figure}[t]
  \centering
  \tikzset{
    forb/.style={circle, fill=black!15, inner sep=1pt, minimum size=15pt},
    added/.style={->, >={Stealth}, semithick, orange!80!black, densely dashed}
  }
  \newcommand{\cpdagnodes}[1]{%
    \node[gv] (y) at (-2.4,0) {$Y$};
    \node[#1] (m) at (-1.2,0) {$M$};
    \node[gv] (x1) at (0,0.9) {$X_1$};
    \node[gv] (x2) at (0,-0.9) {$X_2$};
  }
  \begin{tikzpicture}[scale=0.82]
    \cpdagnodes{gv}
    \node[gv] (s) at (1.2,0) {$S$}; \node[gv] (a) at (2.4,0) {$A$}; \node[gv] (c) at (3.6,0) {$C$};
    \draw[arc] (x1) -- (m); \draw[arc] (x2) -- (m); \draw[arc] (m) -- (y);
    \draw[und] (x1) -- (s); \draw[und] (x2) -- (s); \draw[und] (s) -- (a); \draw[und] (a) -- (c);
    \node at (0.6,-1.7) {(a) CPDAG $\gC$};
  \end{tikzpicture}
  \hspace{0.8cm}
  \begin{tikzpicture}[scale=0.82]
    \cpdagnodes{gv}
    \node[gv] (s) at (1.2,0) {$S$}; \node[gv] (a) at (2.4,0) {$A$}; \node[gv] (c) at (3.6,0) {$C$};
    \draw[arc] (x1) -- (m); \draw[arc] (x2) -- (m); \draw[arc] (m) -- (y);
    \draw[arc] (x1) -- (s); \draw[arc] (s) -- (x2); \draw[arc] (s) -- (a); \draw[arc] (a) -- (c);
    \node at (0.6,-1.7) {(b) a member $\gG_0$};
  \end{tikzpicture}

  \medskip
  \begin{tikzpicture}[scale=0.82]
    \node[gv] (y) at (-2.4,0) {$Y$};
    \node[gv] (m) at (-1.2,0) {$M$};
    \node[gv] (xh) at (0,0) {$\hat X$};
    \node[forb] (s) at (1.2,0) {$S$}; \node[forb] (a) at (2.4,0) {$A$}; \node[forb] (c) at (3.6,0) {$C$};
    \draw[arc] (m) -- (y);
    \draw[added] (s) -- (xh); \draw[arc] (s) -- (a); \draw[arc] (a) -- (c);
    \node at (0.6,-1.0) {(c) $\gH^-$};
  \end{tikzpicture}
  \hspace{0.8cm}
  \begin{tikzpicture}[scale=0.82]
    \node[gv] (y) at (-2.4,0) {$Y$};
    \node[sepv] (m) at (-1.2,0) {$M$};
    \node[gv] (xh) at (0,0) {$\hat X$};
    \node[forb] (s) at (1.2,0) {$S$}; \node[forb] (a) at (2.4,0) {$A$}; \node[forb] (c) at (3.6,0) {$C$};
    \draw[arc] (m) -- (y);
    \draw[added] (xh) -- (m); \draw[added] (xh) -- (s);
    \draw[added] (xh) to[bend left=30] (a); \draw[added] (xh) to[bend left=35] (c);
    \draw[arc] (s) -- (a); \draw[arc] (a) -- (c);
    \node at (0.6,-1.0) {(d) $\gH^+$};
  \end{tikzpicture}
  \caption{The construction of Definition~\ref{def:cpdag:H} for the CPDAG
    in (a) with $\bX = \{X_1, X_2\}$ and $\bY = \{Y\}$
    (Example~\ref{ex:cpdag:construction}). (b)~An arbitrary member $\gG_0$.
    (c)~$\gH^-$: $X_1$ and $X_2$ are replaced by $\hat X$, whose only parent
    is the sibling $S$ (dashed). The shaded vertices are d-connected to $\hat
    X$ in $\gH^-$, so they violate GFD(1). (d)~$\gH^+$: the children of $\hat X$
    (dashed) are the child $M$ of $\bX$ in $\gC$ and all vertices reachable
    from $\bX$ by undirected edges. The only GFD set in $\gC$, $\{M\}$
    (circled), separates $\hat X$ and $Y$ in $\gH^+$.}
  \label{fig:cpdag:construction}
\end{figure}
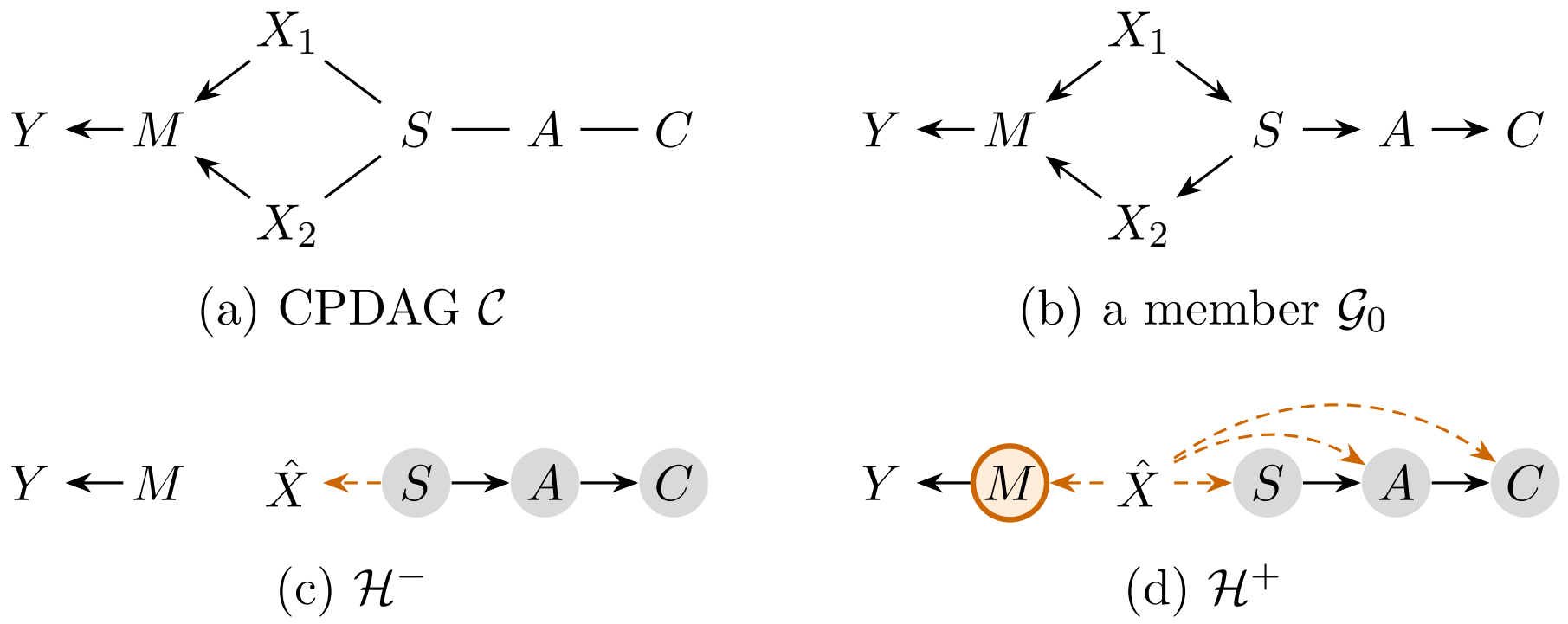

\begin{example}\label{ex:cpdag:construction}
  Consider the CPDAG $\gC$ of Fig.~\ref{fig:cpdag:construction}(a) with $\bX
  = \{X_1, X_2\}$ and $\bY = \{Y\}$. No member orients both undirected edges
  at $S$ away from $\bX$, since $X_1 \to S \gets X_2$ would be a
  v-structure. Here, $\bW = \{S\}$, $\bP = \{S, A, C\}$ and $\bK = \{M, S, A, C\}$.
  Starting from the member $\gG_0$ in (b), we obtain $\gH^-$ in (c), in which
  $S$, $A$ and $C$ are d-connected to $\hat X$, and $\gH^+$ in (d), in which
  all paths $\hat X \edgestar Y$ pass through $M$. By Theorem~\ref{thm:cpdag}, $\{M\}$ is a GFD
  set in $\gC$, and it is the only subset of $\{S, A, C, M\}$ that is.
\end{example}

\subsection{Proof of Theorem~\ref{thm:cpdag}}

Throughout, $\gC$, $\gG_0$, $\bX$, $\bY$, $\bZ$, $\bW$, $\bK$, $\bP$ and $\hat
X$ are as in Theorem~\ref{thm:cpdag} and Definition~\ref{def:cpdag:H}. Note
that $\Sib_\gC(\bX) \setminus \bX \subseteq \bP$. We repeatedly use that adding edges to a DAG
(keeping it acyclic) does not destroy d-connections: an open path remains a
path, and its colliders keep their descendants.

\begin{lemma}\label{lem:cpdag:delete}
  For all $\gG, \gG' \in [\gC]$, the DAGs $\gG \setminus \bX$ and $\gG' \setminus \bX$
  are Markov equivalent.
\end{lemma}
\begin{proof}
  Deleting vertices does not change the adjacencies between the remaining
  vertices. Hence, $\gG \setminus \bX$ has the skeleton of $\gC \setminus \bX$,
  and its v-structures are exactly the v-structures of $\gG$ that contain no
  vertex of $\bX$. As $\gG$ and $\gG'$ have the same v-structures, so do $\gG
  \setminus \bX$ and $\gG' \setminus \bX$.
\end{proof}

\begin{lemma}\label{lem:cpdag:gfd1}
  $\bZ$ satisfies GFD(1) in every member of $[\gC]$ if, and only if, $(\bZ
  \indep \hat X)_{\gH^-}$. In this case, for every $\gG \in [\gC]$, no vertex of
  $\bW \cup \bP$ is an ancestor of a vertex of $\bZ$ in $\gG \setminus \bX$; in
  particular, $\bZ \cap (\bW \cup \bP) = \emptyset$.
\end{lemma}
\begin{proof}
  Both sides of the equivalence are d-separations given $\emptyset$ from a
  set without outgoing edges: GFD(1) in a member $\gG$ is the d-separation of
  $\bZ$ from $\bX$ in $\gG_{\underline{\bX}}$, and $(\bZ \indep \hat X)_{\gH^-}$
  is the d-separation of $\bZ$ from $\hat X$ in $\gH^-$. We first show that
  such a d-separation is determined by the parents of this set, and then
  compare the parents of $\bX$ in the members with the parents of $\hat X$ in
  $\gH^-$.

  Let $\gG'$ be a DAG and $\bT$ a set of vertices without outgoing edges in
  $\gG'$. For every set $\bZ$ disjoint from $\bT$, $(\bZ \indep \bT)_{\gG'}$
  holds if, and only if, $\bZ$ is disjoint from $\Pa_{\gG'}(\bT) \setminus
  \bT$ and d-separated from $\Pa_{\gG'}(\bT) \setminus \bT$ given $\emptyset$
  in $\gG' \setminus \bT$. This holds because, given $\emptyset$, the open
  paths are exactly the paths without colliders. Let $Z \edgestar \bT$ be a
  collider-free path with $Z \in \bZ$ whose only vertex in $\bT$ is the last
  one. As the vertices of $\bT$ have no outgoing edges, it has the form $Z
  \edgestar W \to \bT$ with $W \in \Pa_{\gG'}(\bT) \setminus \bT$, where $Z
  \edgestar W$, possibly with $Z = W$, is a collider-free path in $\gG'
  \setminus \bT$. Conversely, every such collider-free path $Z \edgestar W$
  in $\gG' \setminus \bT$ with $W \in \Pa_{\gG'}(\bT)$ can be extended by an
  edge $W \to \bT$ to a collider-free path, as $W$ is not a collider on it.

  We apply this characterization twice. For a member $\gG$, GFD(1) is $(\bZ
  \indep \bX)_{\gG_{\underline{\bX}}}$, where $\bX$ has no outgoing edges in
  $\gG_{\underline{\bX}}$, $\Pa_{\gG_{\underline{\bX}}}(\bX) = \Pa_\gG(\bX)$, and
  $\gG_{\underline{\bX}} \setminus \bX = \gG \setminus \bX$. Hence, $\bZ$
  satisfies GFD(1) in every member if, and only if,
  \begin{itemize}[leftmargin=3em]
  \item[($\ast$)] for every $\gG \in [\gC]$, $\bZ$ is disjoint from $\Pa_\gG(\bX)
    \setminus \bX$ and d-separated from $\Pa_\gG(\bX) \setminus \bX$ given
    $\emptyset$ in $\gG \setminus \bX$.
  \end{itemize}
  Next, we replace the members $\gG$ by $\gG_0$, and their parents of $\bX$ by
  $\bW$. By Lemma~\ref{lem:cpdag:delete}, all graphs $\gG \setminus \bX$ with
  $\gG \in [\gC]$ have the same d-separations as $\gG_0 \setminus \bX$. Moreover,
  $\bW$ is the union of the sets $\Pa_\gG(\bX) \setminus \bX$ over all members
  $\gG$: the vertices of $\Pa_\gC(\bX)$ are parents of $\bX$ in every member, every
  vertex of $\Sib_\gC(\bX) \setminus \bX$ is a parent of a vertex of $\bX$ in
  some member by~\ref{f:source}, and no member has other parents of $\bX$.
  As d-separation from a set given $\emptyset$ means d-separation from each
  of its vertices, ($\ast$) is equivalent to
  \begin{itemize}[leftmargin=3em]
  \item[($\ast\ast$)] $\bZ$ is disjoint from $\bW$ and d-separated from
    $\bW$ given $\emptyset$ in $\gG_0 \setminus \bX$.
  \end{itemize}
  Finally, in $\gH^-$, the vertex $\hat X$ has no outgoing edges, its parents
  are $\Pa_{\gH^-}(\hat X) = \bW$, and $\gH^- \setminus \hat X = \gG_0 \setminus
  \bX$. Thus, ($\ast\ast$) is exactly the characterization above for $\gG' =
  \gH^-$ and $\bT = \{\hat X\}$, i.e., it is equivalent to $(\bZ \indep \hat
  X)_{\gH^-}$. This shows the equivalence.

  For the second statement, assume $(\bZ \indep \hat X)_{\gH^-}$, and let $\gG
  \in [\gC]$. By ($\ast\ast$) and Lemma~\ref{lem:cpdag:delete}, $\bZ$ is
  disjoint from $\bW$ and d-separated from $\bW$ given $\emptyset$ in $\gG
  \setminus \bX$. Given $\emptyset$, two vertices are d-connected if, and
  only if, they have a common ancestor. Thus, no vertex of $\bZ$ has a common
  ancestor with a vertex of $\bW$ in $\gG \setminus \bX$. In particular, no
  vertex of $\bW$ is an ancestor of a vertex of $\bZ$. It remains to show
  that every $P \in \bP$ has a common ancestor with a vertex of $\bW$, as
  then $P$ cannot be an ancestor of a vertex of $\bZ$ either. By definition,
  there is a proper path $\bX \undirected S \undirectedstar P$, where $S \in
  \Sib_\gC(\bX) \setminus \bX \subseteq \bW$. Let $\sigma: S \undirectedstar
  P$ be a shortest such path that avoids $\bX$. No two non-consecutive
  vertices of $\sigma$ are adjacent: an edge between them would be
  undirected, as a directed edge would close a partially directed cycle with
  $\sigma$, and it would yield a shorter such path. Thus, every inner vertex
  has non-adjacent neighbors on $\sigma$, and it is not a collider in $\gG$, as
  otherwise $\gG$ would have a v-structure that $\gC$ does not have. Hence,
  $\sigma$ is a path without colliders in $\gG \setminus \bX$, and $S$ and $P$
  have a common ancestor. As every vertex is an ancestor of itself, $\bZ
  \cap (\bW \cup \bP) = \emptyset$.
\end{proof}

\begin{lemma}\label{lem:cpdag:directed}
  Assume $(\bZ \indep \hat X)_{\gH^-}$. Let $\gD = \gG_{\overline{\bX}}$ and $\bT
  = \bX$ for some $\gG \in [\gC]$, or $\gD = \gH^+$ and $\bT = \{\hat X\}$. Let
  $\pi$ be a proper path $\bT \to \bP \edgestar \bY$ in $\gD$ that is open
  given $\bZ$. Then $\pi$ is a directed path.
\end{lemma}
\begin{proof}
  Let $T \in \bT$ and $V \in \bP$ be the first two vertices of $\pi$. In both
  cases, the vertices of $\bT$ have no parents in $\gD$, and $\gD \setminus \bT$
  equals $\gG \setminus \bX$ or $\gG_0 \setminus \bX$. Hence, a vertex outside of
  $\bT$ is an ancestor of $\bZ$ in $\gD$ if, and only if, it is one in $\gD
  \setminus \bT$. All vertices of $\pi$ except $T$ are in $\gD \setminus \bT$.
  Suppose $\pi$ has a collider, and let $B$ be the one closest to $T$. Since
  $\pi$ starts with $T \to V$ and has no collider before $B$, the subpath
  $\subpath\pi|V-B$ is directed. As $\pi$ is open, $B$ is an ancestor of
  $\bZ$, so $V$ is an ancestor of $\bZ$ in $\gD \setminus \bT$, contradicting
  Lemma~\ref{lem:cpdag:gfd1}. Hence, $\pi$ has no collider, and as its first
  edge points away from $T$, it is directed.
\end{proof}

\begin{lemma}\label{lem:cpdag:children}
  For $\gG \in [\gC]$, let $\gH_\gG := (\gG \setminus \bX) \cup \{\hat X \to V \mid V
  \in \Ch_\gC(\bX) \setminus \bX\}$. All graphs $\gH_\gG$ with $\gG \in [\gC]$ are
  Markov equivalent.
\end{lemma}
\begin{proof}
  All graphs $\gH_\gG$ with $\gG \in [\gC]$ have the same skeleton. By
  Lemma~\ref{lem:cpdag:delete}, they also have the same v-structures that do
  not contain $\hat X$, and $\hat X$ has no parents. Consider a
  v-structure $\hat X \rightarrow V \leftarrow B$. The edge between $B$ and
  $V$ is directed in $\gC$: if it were undirected, then for an $X \in \bX$
  with $X \rightarrow V$ in $\gC$, we would have $X \in \Pa_\gC(V) = \Pa_\gC(B)$
  by~\ref{f:parents}, so $\hat X \rightarrow B$ would be in $\gH_\gG$,
  contradicting that $\hat X$ and $B$ are non-adjacent. Hence, all graphs
  $\gH_\gG$ have the same v-structures.
\end{proof}

A walk $A \toOrUndirectedstar B$ in $\gC$, i.e., a walk whose edges are
directed towards $B$ or undirected, is called \emph{possibly causal}. Proper
walks are defined like proper paths.

\begin{lemma}\label{lem:cpdag:walks}
  \begin{enumerate}[label=(\alph*)]
  \item If there is a proper walk $\pi: \bX \toOrUndirectedplus \bY$ without
    vertices in $\bZ$, then there is a proper walk $\pi': \bX \undirectedstar
    Q \tostar \bY$, for some vertex $Q$, whose vertices are vertices of
    $\pi$.
  \item For every $Q \in \bP$, some member of $[\gC]$ contains a directed path
    $\bX \toplus Q$ whose vertices other than the first are in $\bP$.
  \end{enumerate}
\end{lemma}
\begin{proof}
  (a) Suppose $\pi$ contains a subwalk $A \to B \undirectedplus B'$, where
  $B \undirectedplus B'$ is a maximal run of undirected edges. As $B$ and
  $B'$ are in the same chain component, $A \to B'$ is an edge of $\gC$
  by~\ref{f:parents}. Replacing $A \to B \undirectedplus B'$ by $A \to B'$
  shortens the walk. Repeat until no directed edge is followed by an
  undirected one. Each replacement keeps the first and the last vertex and
  only removes vertices of the walk, so the resulting walk $\pi'$ starts at
  the same vertex of $\bX$, ends in $\bY$, and is proper, as its other
  vertices are vertices of $\pi$ other than the first. Hence, $\pi'$ has the
  claimed form.

  (b) Let $X = V_0 \undirected V_1 \undirected \dots \undirected V_k = Q$ be
  a shortest proper path $\bX \undirectedplus Q$; it exists by the definition
  of $\bP$, and $V_1, \dots, V_k \in \bP$. As in the proof of
  Lemma~\ref{lem:cpdag:gfd1}, $V_{i-1}$ and $V_{i+1}$ are non-adjacent for
  $0 < i < k$, since an edge between them would be undirected and would
  yield a shorter such path. By~\ref{f:source}, there is a member $\gG$ in which $X$ has no
  parent in its chain component, so $X \to V_1$ in $\gG$. If $V_{i-1} \to V_i$
  in $\gG$, then $V_i \to V_{i+1}$, since $V_{i-1} \to V_i \gets V_{i+1}$ with
  non-adjacent $V_{i-1}$ and $V_{i+1}$ would be a v-structure that $\gC$ does
  not have. By induction, the
  path is directed in $\gG$.
\end{proof}

\begin{proof}[Proof of Theorem~\ref{thm:cpdag}]
  By Lemma~\ref{lem:cpdag:gfd1}, GFD(1) holds in every member if, and only
  if, $(\bZ \indep \hat X)_{\gH^-}$. Assume this condition from now on; it
  remains to show that GFD(2) holds in every member if, and only if, $(\hat X
  \indep \bY \mid \bZ)_{\gH^+}$. We show both directions by contraposition: an
  open path in $\gH^+$ yields a member that violates GFD(2), and a member that
  violates GFD(2) yields an open path in $\gH^+$.

  Suppose that $(\hat X \indep \bY \mid \bZ)_{\gH^+}$ fails, so there is a path
  $\pi: \hat X \to \bK \edgestar \bY$ in $\gH^+$ that is open given $\bZ$. Due
  to the construction of $\gH^+$, $\pi$ starts with an edge $\hat X \to V$ with
  $V \in \bK = (\Ch_\gC(\bX) \cup \bP) \setminus \bX$.
  \begin{itemize}[leftmargin=*]
  \item If $V \in \bP$, there is a proper undirected path $\pi_{XV}: \bX
    \undirectedplus V$ in $\gC$. By Lemma~\ref{lem:cpdag:directed}, $\pi$ is
    directed, so $\subpath\pi|V-\bY$ is a directed path in $\gG_0 \setminus
    \bX$, i.e., a walk $V \toOrUndirectedstar \bY$ in $\gC$. Concatenating
    $\pi_{XV}$ and $\subpath\pi|V-\bY$, we obtain a proper walk $\pi_{XVY}:
    \bX \toOrUndirectedplus V \toOrUndirectedstar \bY$ in $\gC$. We need to show
    that some member $\gG$ contains a directed path $\bX \toplus \bY$ without
    vertices in $\bZ$: its subpath from its last vertex in $\bX$ is then a
    path in $\gG_{\overline{\bX}}$ that is open given $\bZ$, and GFD(2) fails
    in $\gG$.

    The walk $\pi_{XVY}$ contains no vertex of $\bZ$: the vertices of the
    first part $\pi_{XV}$ are in $\bX \cup \bP$, so they are not in $\bZ$ by
    Lemma~\ref{lem:cpdag:gfd1}, and the vertices of the second part
    $\subpath\pi|V-\bY$ are non-colliders of the open path $\pi$ or in $\bY$.
    By Lemma~\ref{lem:cpdag:walks}(a), there is a proper walk $\pi': \bX
    \undirectedstar Q \tostar \bY$ whose vertices are vertices of $\pi_{XVY}$,
    and hence not in $\bZ$.
    \begin{itemize}
    \item If $Q \not\in \bX$, the proper undirected walk $\bX \undirectedplus
      Q$ contains a proper path $\bX \undirectedplus Q$, obtained by removing
      cycles, so $Q \in \bP$. By Lemma~\ref{lem:cpdag:walks}(b), some member
      $\gG$ contains a directed path $\bX \toplus Q$ whose vertices other than
      the first are in $\bP$, and thus not in $\bZ$. The part $Q \tostar \bY$
      of $\pi'$ consists of directed edges of $\gC$, which are also edges of
      $\gG$. Together, $\gG$ contains a directed walk $\bX \toplus Q \tostar \bY$,
      and thus, as $\gG$ is acyclic, a directed path $\bX \toplus \bY$ without
      vertices in $\bZ$.
    \item If $Q \in \bX$, then $\pi' = Q \tostar \bY$ consists of directed
      edges of $\gC$, so every member contains this directed path without
      vertices in $\bZ$.
    \end{itemize}
  \item Otherwise, $V \in \Ch_\gC(\bX) \setminus \bX$, so $X \to V$ is an edge
    of $\gC$, and hence of $\gG_0$, for some $X \in \bX$. We show that GFD(2)
    fails in $\gG_0$. As $\gH^+ \setminus \hat X = \gG_0 \setminus \bX$, replacing
    $\hat X$ by $X$ turns $\pi$ into a proper path $X \to V \edgestar \bY$ in
    $(\gG_0)_{\overline{\bX}}$. It has the same non-colliders as $\pi$, and its
    colliders are ancestors of $\bZ$ in $\gG_0 \setminus \bX$, as in the proof
    of Lemma~\ref{lem:cpdag:directed}. Hence, it is open given $\bZ$.
  \end{itemize}

  Conversely, suppose that GFD(2) fails in some $\gG \in [\gC]$, so there is a
  path $\pi: \bX \edgestar \bY$ in $\gG_{\overline{\bX}}$ that is open given
  $\bZ$. Let $X$ be its last vertex in $\bX$. As $X$ has no parents in
  $\gG_{\overline{\bX}}$, the subpath $\subpath\pi|X-\bY$ is an open proper
  path $X \to V \edgestar \bY$. We show that $(\hat X \indep \bY \mid
  \bZ)_{\gH^+}$ fails.
  \begin{itemize}[leftmargin=*]
  \item If $X \undirected V$ in $\gC$, then $V \in \bP$, and
    $\subpath\pi|X-\bY$ is directed by Lemma~\ref{lem:cpdag:directed}. Its
    vertices are not in $\bZ$, as they are non-colliders of an open path or in
    $\bX \cup \bY$. Hence, it is a proper walk $\bX \toOrUndirectedplus \bY$
    in $\gC$ without vertices in $\bZ$. We need to show that $\gH^+$ contains a
    directed path $\hat X \toplus \bY$ without vertices in $\bZ$, as such a
    path is open given $\bZ$. By Lemma~\ref{lem:cpdag:walks}(a), there is a
    proper walk $\pi': \bX \undirectedstar Q \tostar \bY$ without vertices in
    $\bZ$.
    \begin{itemize}
    \item If $Q \not\in \bX$, the proper undirected walk $\bX \undirectedplus
      Q$ contains a proper path $\bX \undirectedplus Q$, obtained by removing
      cycles, so $Q \in \bP$ and $\gH^+$ contains the edge $\hat X \to Q$.
    \item If $Q \in \bX$, then $\pi'$ starts with a directed edge $Q \to Q'$
      of $\gC$, where $Q' \in \Ch_\gC(\bX) \setminus \bX$ as $\pi'$ is proper, so
      $\gH^+$ contains the edge $\hat X \to Q'$.
    \end{itemize}
    In both cases, the remaining edges of $\pi'$ are directed edges of $\gC$
    between vertices outside of $\bX$, so they are in $\gG_0 \setminus \bX$ and
    thus in $\gH^+$. Together, $\gH^+$ contains a directed walk, and thus a
    directed path, $\hat X \toplus \bY$ without vertices in $\bZ$.
  \item If $X \to V$ is an edge of $\gC$, then replacing $X$ by $\hat X$ turns
    $\subpath\pi|X-\bY$ into a path $\hat X \to V \edgestar \bY$ in $\gH_\gG$
    (Lemma~\ref{lem:cpdag:children}). It is open given $\bZ$ in $\gH_\gG$, as its
    colliders are ancestors of $\bZ$ in $\gG \setminus \bX$. By
    Lemma~\ref{lem:cpdag:children}, $\gH_\gG$ and $\gH_{\gG_0}$ are Markov
    equivalent, so $\hat X$ and $\bY$ are also d-connected given $\bZ$ in
    $\gH_{\gG_0}$. As $\gH_{\gG_0}$ is a subgraph of $\gH^+$, and adding edges does not
    destroy d-connections, $(\hat X \indep \bY \mid \bZ)_{\gH^+}$ fails.
    \qedhere
  \end{itemize}
\end{proof}

\subsection{Algorithms}

Theorem~\ref{thm:cpdag} has the same form as Definition~\ref{def:gfd} for
the single treatment $\hat X$: a condition on each single vertex of $\bZ$,
as d-separation given $\emptyset$ holds for a set if, and only if, it holds
for each of its elements, and a d-separation statement in a DAG in which
$\hat X$ has no parents. The proofs in Sections~\ref{sec:idea}
and~\ref{sec:algorithms} use only these two properties of GFD(1) and of $\gD =
\gG_{\overline{\bX}}$.

\begin{corollary}\label{cor:cpdag}
  Let $\Zi$ be the set of vertices $V \in \bR \setminus (\bX \cup \bY)$ with
  $(V \indep \hat X)_{\gH^-}$, and let $\gD := \gH^+$ with the treatment set $\{\hat X\}$.
  Then the algorithms for GFD sets of Table~\ref{tab:overview} solve the
  corresponding problems for GFD sets in a CPDAG within the same time
  bounds, where $n$ and $m$ are the numbers of vertices and edges of $\gC$.
\end{corollary}
\begin{proof}
  Correctness follows from Theorem~\ref{thm:cpdag} as explained above. A
  member $\gG_0$ can be computed in time $O(n+m)$ by orienting each chain
  component along a maximum cardinality search \citep{tarjan1984simple}
  (\ref{f:members}, \ref{f:source}). The sets $\bW$ and $\bK$ are obtained
  from the edges at $\bX$ and a single graph search from $\bX$ that follows
  undirected edges and does not enter $\bX$. Hence, $\gH^-$ and $\gH^+$, which
  have $O(n+m)$ edges, are constructed in time $O(n+m)$.
\end{proof}

\begin{validation}
\paragraph{Validation.} We compared Theorem~\ref{thm:cpdag} with brute force
on random DAGs with up to $9$ vertices and up to three treatment vertices,
enumerating all members of their Markov equivalence classes and testing
Definition~\ref{def:gfd} in each member. For $103{,}474$ candidate sets in
$4{,}500$ classes, with a randomly chosen member $\gG_0$, the theorem agreed
with brute force in all cases. Making only the vertices of $(\Ch_\gC(\bX) \cup
\Sib_\gC(\bX)) \setminus \bX$ children of $\hat X$, instead of all of $\bK$, would have given
$152$ wrong answers, and $(\hat X \indep \bY \mid \bZ)_{\gH^+}$ without the
first condition differed from GFD(2) in every member for $3{,}317$ sets. With
$\Zi$ and $\gD$ as in Corollary~\ref{cor:cpdag}, the algorithms of
Table~\ref{tab:overview} agreed with brute force on $1{,}446$ further
classes, $477$ of which have a GFD set.
\end{validation}
\section{Front-door adjustment in MAGs}\label{sec:mag}

The previous sections assume that the causal DAG is known, including its
unobserved variables. Often, only the observed variables $\bO$ and their
ancestral relations and conditional independences are known. These are
represented by a \emph{maximal ancestral graph (MAG)} over $\bO$, which stands
for infinitely many DAGs with unobserved, \emph{latent}, variables. In this
section, we extend the GFD criterion to MAGs, assuming that there is no
selection bias. We show that it can be decided with the manipulations of MAGs
introduced by \citet{zhang2008causal}, and by applying
Definition~\ref{def:gfd} to a single DAG, so that all algorithms of
Section~\ref{sec:algorithms} carry over. Apart from Definition~\ref{def:gfd},
the notation of Section~\ref{sec:prelim} and the algorithms of
Section~\ref{sec:algorithms}, the section is self-contained. In this section,
$\gM$ always denotes a MAG.

\paragraph{Mixed graphs and MAGs.} A \emph{mixed graph} over a set $\bO$ of
vertices has directed edges $A \to B$ and bidirected edges $A \bidirected B$,
and at most one edge between two vertices. Parents, children, ancestors and
directed paths are defined by the directed edges only, as in
Section~\ref{sec:prelim}. An edge $A \to B$ or $A \bidirected B$ is \emph{into}
$B$, or has an \emph{arrowhead} at $B$; we write $A \toOrBidirected B$ for
such an edge. Colliders, open paths and separation are defined as for DAGs in
Section~\ref{sec:prelim}, where an inner vertex $V$ of a path is a collider if
both path edges at $V$ are into $V$. We call this \emph{m-separation} and
also write $(\bA \indep \bB \mid \bC)_{\gM}$. A mixed graph is
\emph{ancestral} if it has no directed cycle and $B \not\in \An(A)$ for every
edge $A \toOrBidirected B$. In particular, $A \bidirected B$ implies that
neither of $A$ and $B$ is an ancestor of the other.

Let $\gG = (\bV, \bE)$ be a DAG and $\bL \subseteq \bV$ a set of \emph{latent}
vertices, and let $\bO := \bV \setminus \bL$. The \emph{MAG} $\gM = \gG{[}_\bL$ of
$\gG$ is the mixed graph over $\bO$ with an edge between $U, W \in \bO$ if, and
only if, $U$ and $W$ cannot be d-separated in $\gG$ by any $\bZ \subseteq \bO
\setminus \{U, W\}$. This edge has an arrowhead at $W$ if $W \not\in
\An_\gG(U)$, and a tail at $W$ otherwise, so it is $U \to W$ if $U \in
\An_\gG(W)$, and $U \bidirected W$ if neither vertex is an ancestor of the
other. The mixed graphs of the form $\gG{[}_\bL$ are the \emph{maximal ancestral
graphs (MAGs)} without selection bias, and they are ancestral
\citep{richardson2002ancestral}. We say that $\gG$ is \emph{represented} by $\gM$, and always assume that the latent
vertices of a DAG represented by a MAG $\gM$ over $\bO$ are the vertices outside
of $\bO$. Every MAG represents infinitely many DAGs, which have the same
ancestral relations among $\bO$. For a mixed graph $\gM'$ over $\bO$ without
directed cycles, the \emph{canonical DAG} $\canonicaldag(\gM')$ is obtained from
$\gM'$ by replacing every edge $A \bidirected B$ with $A \gets L_{AB} \to B$,
where $L_{AB}$ is a new latent vertex. We use the following known facts.

\begin{enumerate}[label=(R\arabic*), leftmargin=3em]
\item\label{r:inducing} Let $\gG$ be a DAG with latent vertices $\bL$ and $U, W
  \in \bO$. Then $U$ and $W$ are adjacent in $\gG{[}_\bL$ if, and only if, $\gG$
  contains an \emph{inducing path} between $U$ and $W$, i.e., a path $U
  \edgestar W$ on which every inner vertex in $\bO$ is a collider, and every
  collider is an ancestor of $U$ or $W$
  \citep{verma1990equivalence,richardson2002ancestral}.
\item\label{r:canonical} Every MAG $\gM$ represents its canonical DAG, i.e.,
  $\canonicaldag(\gM){[}_\bL = \gM$ for the latent vertices $\bL$ of
  $\canonicaldag(\gM)$ \citep{richardson2002ancestral}.
\end{enumerate}

\paragraph{Visible edges and manipulations.} The edge $A \to B$ of a MAG $\gM$
means that $A$ is an ancestor of $B$ in every represented DAG. It does not
exclude that $A$ and $B$ also have a latent common cause.
\citet{zhang2008causal} showed that this can only be excluded if the edge is
\emph{visible}: An edge $A \to B$ of $\gM$ is \emph{visible} if there are a
vertex $C \neq B$ that is not adjacent to $B$ and a path $C \toOrBidirected
\bidirectedstar A$ in $\gM$ whose inner vertices are parents of $B$; otherwise,
$A \to B$ is \emph{invisible}. The path is either a single edge $C
\toOrBidirected A$, or a path whose inner vertices are colliders and parents
of $B$. If no edge is into $A$, every edge out of $A$ is invisible. For
a set $\bX \subseteq \bO$, the manipulated graphs of
\citet[Definition~11]{zhang2008causal} are the mixed graphs
\begin{itemize}[leftmargin=*]
\item $\gM_{\underline{\bX}}$, obtained from $\gM$ by deleting all visible edges
  out of $\bX$ and replacing every invisible edge $X \to W$ with $X \in \bX$
  by $X \bidirected W$, and
\item $\gM_{\overline{\bX}}$, obtained from $\gM$ by deleting all edges into
  $\bX$, i.e., all edges $V \to X$ and $V \bidirected X$ with $X \in \bX$.
\end{itemize}
For DAGs, the notation $\gG_{\underline{\bX}}$ keeps its meaning from
Section~\ref{sec:prelim}. Both $\gM_{\underline{\bX}}$ and $\gM_{\overline{\bX}}$
have no directed cycles, but they need not be MAGs.

\begin{definition}\label{def:gfd:mag}
  Let $\gM$ be a MAG over $\bO$, and let $\bX, \bY, \bZ \subseteq \bO$ be
  pairwise disjoint with $\bI \subseteq \bZ \subseteq \bR \subseteq \bO$. The
  set $\bZ$ is a \emph{GFD set} relative to $(\bX, \bY)$ in $\gM$ if it is a GFD
  set relative to $(\bX, \bY)$ in every DAG represented by $\gM$.
\end{definition}

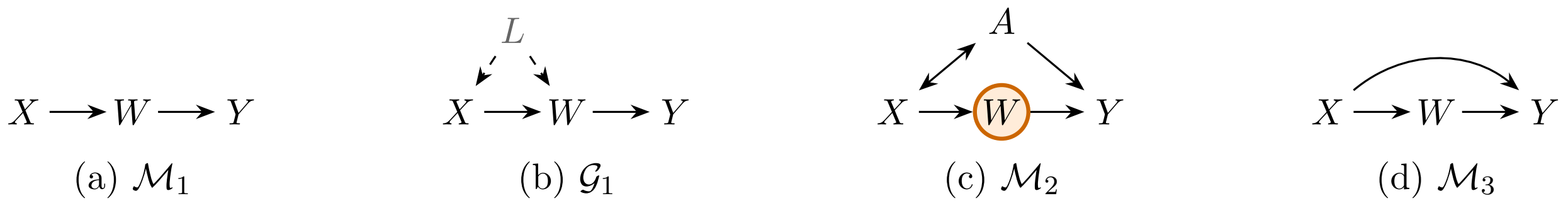
\begin{figure}[t]
  \centering
  \tikzset{
    bid/.style={<->, >={Stealth}, semithick},
    lat/.style={inner sep=1pt, minimum size=15pt, text=black!60}
  }
  \begin{tikzpicture}[scale=0.95]
    \node[gv] (x) at (0,0) {$X$};
    \node[gv] (w) at (1.2,0) {$W$};
    \node[gv] (y) at (2.4,0) {$Y$};
    \draw[arc] (x) -- (w); \draw[arc] (w) -- (y);
    \node at (1.2,-0.75) {(a) $\gM_1$};
  \end{tikzpicture}
  \hfill
  \begin{tikzpicture}[scale=0.95]
    \node[gv] (x) at (0,0) {$X$};
    \node[gv] (w) at (1.2,0) {$W$};
    \node[gv] (y) at (2.4,0) {$Y$};
    \node[lat] (l) at (0.6,0.9) {$L$};
    \draw[arc] (x) -- (w); \draw[arc] (w) -- (y);
    \draw[uarc] (l) -- (x); \draw[uarc] (l) -- (w);
    \node at (1.2,-0.75) {(b) $\gG_1$};
  \end{tikzpicture}
  \hfill
  \begin{tikzpicture}[scale=0.95]
    \node[gv] (x) at (0,0) {$X$};
    \node[sepv] (w) at (1.2,0) {$W$};
    \node[gv] (y) at (2.4,0) {$Y$};
    \node[gv] (a) at (1.2,1.0) {$A$};
    \draw[arc] (x) -- (w); \draw[arc] (w) -- (y);
    \draw[bid] (a) -- (x); \draw[arc] (a) -- (y);
    \node at (1.2,-0.75) {(c) $\gM_2$};
  \end{tikzpicture}
  \hfill
  \begin{tikzpicture}[scale=0.95]
    \node[gv] (x) at (0,0) {$X$};
    \node[gv] (w) at (1.2,0) {$W$};
    \node[gv] (y) at (2.4,0) {$Y$};
    \draw[arc] (x) -- (w); \draw[arc] (w) -- (y);
    \draw[arc] (x) to[bend left=40] (y);
    \node at (1.2,-0.75) {(d) $\gM_3$};
  \end{tikzpicture}
  \caption{MAGs with $\bX = \{X\}$ and $\bY = \{Y\}$
    (Example~\ref{ex:mag}). (a)~In $\gM_1$, the edge $X \to W$ is invisible.
    (b)~A DAG $\gG_1$ represented by $\gM_1$, with the latent vertex $L$; $\{W\}$
    violates GFD(1) in $\gG_1$. (c)~In $\gM_2$, the edge $X \to W$ is visible
    because of $A \bidirected X$, and $\{W\}$ (circled) is a GFD set in
    $\gM_2$. (d)~The MAG $\gM_3$ of Pearl's front-door DAG $X \gets U \to Y$, $X
    \to W \to Y$ with latent $U$; it has no GFD set.}
  \label{fig:mag}
\end{figure}

\begin{example}\label{ex:mag}
  Definition~\ref{def:gfd} cannot simply be applied to $\gM$ as if it were a
  DAG, nor with the edges at $\bX$ deleted as in DAGs.
  \begin{enumerate}[label=(\alph*), leftmargin=*]
  \item In the MAG $\gM_1$ of Fig.~\ref{fig:mag}(a), the set $\{W\}$ satisfies
    GFD(1) and GFD(2) if $\gM_1$ is read as a DAG, and $\gM_1$ is indeed a DAG
    represented by $\gM_1$. However, $\gM_1$ also represents the DAG $\gG_1$ of
    Fig.~\ref{fig:mag}(b): $X$ and $W$ are still adjacent with $X \in
    \An_{\gG_1}(W)$, and $\{W\}$ still d-separates $X$ and $Y$. In
    $(\gG_1)_{\underline{X}}$, the path $W \gets L \to X$ is open, so
    $\{W\}$ is not a GFD set in $\gM_1$. Deleting the edges out of $\bX$ from
    $\gM_1$ is therefore not enough for GFD(1). The invisible edge $X \to W$
    has to be treated as $X \bidirected W$, as in $(\gM_1)_{\underline{X}}$.
  \item In the MAG $\gM_2$ of Fig.~\ref{fig:mag}(c), $X \to W$ is visible,
    since $A \bidirected X$ and $A$ is not adjacent to $W$. The set $\{W\}$
    is a GFD set in $\gM_2$ by Theorem~\ref{thm:mag} below. Deleting only the
    directed edges into $X$ leaves the path $X \bidirected A \to Y$, which is
    open given $\{W\}$. Hence, the bidirected edges at $\bX$ have to be
    deleted for GFD(2), as in $(\gM_2)_{\overline{X}}$.
  \item The MAG $\gM_3$ of Pearl's front-door DAG in Fig.~\ref{fig:mag}(d)
    contains the edge $X \to Y$, as $X$ and $Y$ cannot be d-separated by any
    set of observed variables, and $X$ is an ancestor of $Y$. $\gM_3$ has no
    GFD set: it also represents the DAG $\gM_3$ itself, in which $X \to Y$
    is a direct effect that no set intercepts. Similarly, the MAG of the
    running example of Fig.~\ref{fig:examples}(a) over $\{X, A, B, Y\}$ is
    $X \to B \gets A \to Y$, $B \to Y$. Its edge $X \to B$ is invisible, so
    by Corollary~\ref{cor:mag:amenable} below, it has no GFD set, although
    $\{A, B\}$ is a GFD set in the DAG itself.
  \end{enumerate}
\end{example}

The following theorem states that the two conditions of
Definition~\ref{def:gfd} have to be applied to the two manipulations of $\gM$.

\begin{theorem}\label{thm:mag}
  Let $\gM$ be a MAG over $\bO$ and let $\bX, \bY, \bZ \subseteq \bO$ be
  pairwise disjoint. Then $\bZ$ is a GFD set relative to $(\bX, \bY)$ in $\gM$
  if, and only if,
  \begin{enumerate}[label=(M\arabic*), leftmargin=3em]
  \item\label{m:1} $(\bZ \indep \bX)_{\gM_{\underline{\bX}}}$, and
  \item\label{m:2} $(\bX \indep \bY \mid \bZ)_{\gM_{\overline{\bX}}}$.
  \end{enumerate}
  Moreover, \ref{m:1} holds if, and only if, $\bZ$ satisfies GFD(1) in every
  DAG represented by $\gM$, and \ref{m:2} holds if, and only if, $\bZ$
  satisfies GFD(2) in every DAG represented by $\gM$.
\end{theorem}

That \ref{m:1} and \ref{m:2} are sufficient follows from a result of
\citet{zhang2008causal}: m-separation in a manipulated MAG implies
d-separation in the correspondingly manipulated DAG, for every DAG
represented by the MAG. \citet{zhang2008causal} also showed that the
converse is not true in general. Theorem~\ref{thm:mag} shows that it holds for
the two statements of the GFD criterion. In contrast to CPDAGs
(Theorem~\ref{thm:cpdag}), the two conditions can be checked independently of
each other.

Theorem~\ref{thm:mag} is a criterion on the MAG. To apply the algorithms of
Section~\ref{sec:algorithms}, we also characterize it by
Definition~\ref{def:gfd} in a single DAG.

\begin{definition}\label{def:mag:H}
  Let $\gM$ be a MAG over $\bO$ and $\bX \subseteq \bO$. The DAG $\gH$ is
  obtained from the canonical DAG $\canonicaldag(\gM)$ by adding, for every
  invisible edge $X \to W$ of $\gM$ with $X \in \bX$ and $W \not\in \bX$, a new
  latent vertex $L_{XW}$ with the edges $X \gets L_{XW} \to W$.
\end{definition}

\begin{corollary}\label{cor:mag:H}
  Let $\gM$ be a MAG over $\bO$ and let $\bX, \bY, \bZ \subseteq \bO$ be
  pairwise disjoint. Then $\bZ$ is a GFD set relative to $(\bX, \bY)$ in $\gM$
  if, and only if, it is a GFD set relative to $(\bX, \bY)$ in the DAG $\gH$.
\end{corollary}

The DAG $\gH$ need not be represented by $\gM$. For example, in the MAG $A \to
B$, $A \to C$, both edges are invisible. Adding a latent common cause of $A$
and $B$, or one of $A$ and $C$, yields a DAG represented by the MAG
(Lemma~\ref{lem:mag:invisible} below). Adding both yields the inducing path
$B \gets L_{AB} \to A \gets L_{AC} \to C$, so $B$ and $C$ are adjacent in its
MAG. This does not matter for Corollary~\ref{cor:mag:H}, as every path that
is relevant for GFD(1) or GFD(2) in $\gH$ uses at most one of the added latent
vertices.

Following \citet{van2019separators}, a MAG $\gM$ is \emph{amenable} relative to
$(\bX, \bY)$ if the first edge of every proper directed path $\bX \toplus
\bY$ in $\gM$ is visible. As for covariate adjustment in MAGs
\citep{perkovic2018complete,van2019separators}, there is no GFD set if $\gM$ is
not amenable. This is a consequence of Theorem~\ref{thm:mag}, so the
algorithms need no separate test for amenability.

\begin{corollary}\label{cor:mag:amenable}
  Let $\gM$ be a MAG over $\bO$, and let $\bX, \bY \subseteq \bO$ be disjoint.
  If $\gM$ is not amenable relative to $(\bX, \bY)$, then there is no GFD set
  relative to $(\bX, \bY)$ in $\gM$. There is also none if $\gM$ contains an edge
  $\bX \to \bY$, visible or not.
\end{corollary}

\subsection{Proof of Theorem~\ref{thm:mag}}

We repeatedly use that, for a DAG or a mixed graph $\gK$ and disjoint sets $\bZ$
and $\bX$, $(\bZ \indep \bX)_\gK$ fails if, and only if, $\gK$ contains a proper
path $\bX \edgestar \bZ$ without colliders.

The first lemma relates m-separation in a mixed graph to d-separation in its
canonical DAG, also after adding latent vertices with at most one child.

\begin{lemma}\label{lem:mag:canonical}
  Let $\gM'$ be a mixed graph over $\bO$ without directed cycles, and let $\gG'$
  be a DAG obtained from $\canonicaldag(\gM')$ by adding new vertices outside
  of $\bO$, each of which has no parents and at most one child. Then, for
  pairwise disjoint $\bA, \bB, \bC \subseteq \bO$, $(\bA \indep \bB \mid
  \bC)_{\gM'}$ holds if, and only if, $(\bA \indep \bB \mid \bC)_{\gG'}$ holds.
\end{lemma}
\begin{proof}
  All vertices of $\gG'$ outside of $\bO$ are latent vertices without parents:
  the vertices $L_{AB}$ of $\canonicaldag(\gM')$, each with exactly the two
  children $A$ and $B$, and the added vertices, each with at most one child.
  The directed edges of $\gG'$ between vertices of $\bO$ are exactly the
  directed edges of $\gM'$.

  First, we show that $\An_{\gG'}(\bC) \cap \bO = \An_{\gM'}(\bC)$. A directed
  path in $\gG'$ that ends in $\bO$ and starts in $\bO$ contains no latent
  vertex, since a latent vertex on it would be an inner vertex and would
  need an incoming edge. Hence, it consists of directed edges between
  vertices of $\bO$, i.e., of directed edges of $\gM'$, and vice versa.

  Next, we compare the paths. Let $\pi'$ be a path in $\gG'$ between two
  vertices of $\bO$. A latent vertex on $\pi'$ is an inner vertex, so it has
  two neighbors on $\pi'$, which are children of it, as it has no parents.
  Hence, it is a vertex $L_{AB}$ of $\canonicaldag(\gM')$, and $\pi'$ contains
  the subpath $A \gets L_{AB} \to B$. Replacing every such subpath by $A
  \bidirected B$ yields a path $\pi$ in $\gM'$ with the same vertices of $\bO$
  in the same order. Conversely, replacing every edge $A \bidirected B$ of a
  path $\pi$ in $\gM'$ by $A \gets L_{AB} \to B$ yields a path $\pi'$ in $\gG'$,
  and the two replacements are inverse to each other. At every vertex $V \in
  \bO$, the corresponding edges of $\pi$ and $\pi'$ have the same mark at
  $V$: an edge $A \bidirected B$ and the subpath $A \gets L_{AB} \to B$ both
  have an arrowhead at $A$ and at $B$, and directed edges are the same in
  both paths. Hence, a vertex of $\bO$ is a collider on $\pi$ if, and only
  if, it is a collider on $\pi'$. The latent vertices on $\pi'$ have no
  parents, so they are non-colliders, and they are not in $\bC \subseteq
  \bO$.

  Thus, $\pi$ is open given $\bC$ in $\gM'$ if, and only if, $\pi'$ is open
  given $\bC$ in $\gG'$: the non-colliders in $\bO$ are the same on both
  paths, the latent non-colliders of $\pi'$ are not in $\bC$, and the
  colliders are the same vertices of $\bO$, which are in $\An_{\gM'}(\bC)$ if,
  and only if, they are in $\An_{\gG'}(\bC)$. As the correspondence is a
  bijection between the paths of $\gM'$ and the paths of $\gG'$ with endpoints in
  $\bO$, $\bA$ and $\bB$ are m-separated given $\bC$ in $\gM'$ if, and only
  if, they are d-separated given $\bC$ in $\gG'$.
\end{proof}

The second lemma is the maximality of MAGs, phrased as a statement about
paths in $\gM$.

\begin{lemma}\label{lem:mag:inducing}
  Let $\gM$ be a MAG and let $U$ and $W$ be non-adjacent vertices of $\gM$. Then
  $\gM$ contains no path $U \edgestar W$ on which every inner vertex is a
  collider and an ancestor of $U$ or $W$.
\end{lemma}
\begin{proof}
  Suppose $\pi$ is such a path. Replace every edge $A \bidirected B$ on $\pi$
  by $A \gets L_{AB} \to B$. The result is a path $\pi'$ in
  $\canonicaldag(\gM)$ between $U$ and $W$. As in the proof of
  Lemma~\ref{lem:mag:canonical}, the inner vertices of $\pi'$ in $\bO$ have
  the same marks as on $\pi$, so they are colliders, and the latent vertices
  on $\pi'$ are non-colliders. Hence, the colliders of $\pi'$ are exactly the
  inner vertices of $\pi$, which are ancestors of $U$ or $W$ in $\gM$, and thus
  in $\canonicaldag(\gM)$, which contains all directed edges of $\gM$. Therefore,
  $\pi'$ is an inducing path between $U$ and $W$ in $\canonicaldag(\gM)$, and
  by~\ref{r:inducing}, $U$ and $W$ are adjacent in the MAG of
  $\canonicaldag(\gM)$. By~\ref{r:canonical}, this MAG is $\gM$, a contradiction.
\end{proof}

The third lemma shows that a single invisible edge can be confounded by a
latent vertex. It is Lemma~10 of \citet{zhang2008causal}, which states that
some DAG represented by $\gM$ contains $A \gets L \to B$. The proof of
\citet{zhang2008causal} constructs the DAG of the lemma, i.e.,
$\canonicaldag(\gM)$ with this latent vertex. We need this specific DAG, and
include a proof for completeness.

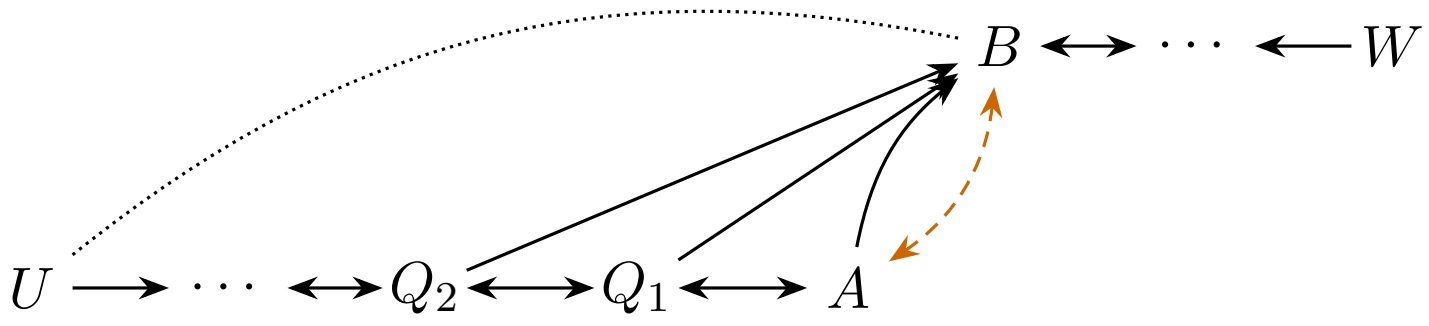
\begin{figure}[t]
  \centering
  \tikzset{
    bid/.style={<->, >={Stealth}, semithick},
    newbid/.style={<->, >={Stealth}, semithick, densely dashed, orange!80!black}
  }
  \begin{tikzpicture}[scale=1.0]
    \node[gv] (u) at (0,0) {$U$};
    \node (d1) at (1.3,0) {$\cdots$};
    \node[gv] (q2) at (2.6,0) {$Q_2$};
    \node[gv] (q1) at (4.0,0) {$Q_1$};
    \node[gv] (a) at (5.4,0) {$A$};
    \node[gv] (b) at (6.4,1.6) {$B$};
    \node (d2) at (7.7,1.6) {$\cdots$};
    \node[gv] (w) at (9.0,1.6) {$W$};
    \draw[arc] (u) -- (d1);
    \draw[bid] (d1) -- (q2);
    \draw[bid] (q2) -- (q1); \draw[bid] (q1) -- (a);
    \draw[newbid] (a) to[bend right=25] (b);
    \draw[arc] (a) to[bend left=20] (b);
    \draw[arc] (q1) -- (b);
    \draw[arc] (q2) -- (b);
    \draw[densely dotted, semithick] (u) to[bend left=25] (b);
    \draw[bid] (b) -- (d2);
    \draw[arc] (w) -- (d2);
  \end{tikzpicture}
  \caption{Case~2 in the proof of Lemma~\ref{lem:mag:invisible}. The path
    $\pi_\gM = U \edgestar Q_2 \bidirected Q_1 \bidirected A \bidirected B
    \edgestar W$ uses the added edge $A \bidirected B$ (dashed), and all its
    inner vertices are colliders. As $A \to B$ is invisible, each $Q_t$ must
    be adjacent to $B$. The edge $B \to Q_t$ is impossible, an edge $Q_t \to B$
    (solid) lets the argument continue with $Q_{t+1}$, and an edge $Q_t
    \bidirected B$, or finally the edge between $U$ and $B$ (dotted), yields a
    shorter path in $\gM$ that contradicts Lemma~\ref{lem:mag:inducing}.}
  \label{fig:mag:proof}
\end{figure}

\begin{lemma}\label{lem:mag:invisible}
  Let $\gM$ be a MAG over $\bO$ with an invisible edge $A \to B$. Let $\gG'$ be
  the DAG obtained from $\canonicaldag(\gM)$ by adding a new latent vertex $L$
  with the edges $A \gets L \to B$. Then $\gG'$ is represented by $\gM$.
\end{lemma}
\begin{proof}
  Let $\bL'$ be the set of latent vertices of $\gG'$, i.e., of
  $\canonicaldag(\gM)$ together with $L$. We show that $\gG'{[}_{\bL'}$ and $\gM$
  have the same ancestral relations on $\bO$ (Step~1), the same adjacencies
  (Steps~2 and~3), and therefore the same edges (Step~4).

  \emph{Step 1: ancestors.} The directed edges of $\gG'$ between vertices of
  $\bO$ are exactly the directed edges of $\gM$, and the latent vertices of
  $\gG'$ have no parents. As in the proof of Lemma~\ref{lem:mag:canonical}, a
  directed path between two vertices of $\bO$ contains no latent vertex.
  Hence, for $U, W \in \bO$, we have $U \in \An_{\gG'}(W)$ if, and only if, $U
  \in \An_\gM(W)$.

  \emph{Step 2: adjacencies of $\gM$ are kept.} Let $U$ and $W$ be adjacent in
  $\gM$. By~\ref{r:canonical} and~\ref{r:inducing}, there is an inducing path
  between $U$ and $W$ in $\canonicaldag(\gM)$. It is also a path in $\gG'$, its
  inner vertices in $\bO$ are still colliders, and its colliders are still
  ancestors of $U$ or $W$, since $\gG'$ contains $\canonicaldag(\gM)$. Thus, it is
  an inducing path in $\gG'$, and $U$ and $W$ are adjacent in $\gG'{[}_{\bL'}$
  by~\ref{r:inducing}.

  \emph{Step 3: there are no further adjacencies.} Suppose that $U$ and $W$
  are not adjacent in $\gM$, but $\gG'$ contains an inducing path $\pi$ between
  them. As in the proof of Lemma~\ref{lem:mag:canonical}, every latent vertex
  on $\pi$ occurs in a subpath $P \gets L_{PQ} \to Q$, or in the subpath $A
  \gets L \to B$. Let $\gM^+$ be the mixed graph obtained from $\gM$ by adding a
  second edge $A \bidirected B$ between $A$ and $B$, besides $A \to B$.
  Replacing every subpath $P \gets L_{PQ} \to Q$ by $P \bidirected Q$, and $A
  \gets L \to B$ by the new edge $A \bidirected B$, turns $\pi$ into a path
  $\pi_\gM$ in $\gM^+$ between $U$ and $W$ with the same vertices of $\bO$. Every
  inner vertex of $\pi_\gM$ is an inner vertex of $\pi$ in $\bO$, so it is a
  collider on $\pi$, and thus on $\pi_\gM$, as the marks are the same. It is
  also an ancestor of $U$ or $W$ in $\gG'$, and thus in $\gM$ by Step~1. In
  short, every inner vertex of $\pi_\gM$ is a collider and an ancestor of $U$
  or $W$. We derive a contradiction to Lemma~\ref{lem:mag:inducing} by
  constructing such a path in $\gM$ itself.

  If $\pi_\gM$ does not use the new edge $A \bidirected B$, it is already a path
  in $\gM$. So assume that it does. As $A$ and $B$ are adjacent in $\gM$, but $U$
  and $W$ are not, $\{A, B\} \neq \{U, W\}$.

  \emph{Case 1: $A$ is an endpoint of $\pi_\gM$.} By swapping the names of $U$
  and $W$ if necessary, $A = U$, so $\pi_\gM$ starts with the edge $A
  \bidirected B$, and $B \neq W$ is an inner vertex. Replace this edge by the
  edge $A \to B$ of $\gM$. The edge $A \to B$ still has an arrowhead at $B$, so
  $B$ is still a collider, and all other inner vertices are unchanged. The
  result is a path in $\gM$ on which every inner vertex is a collider and an
  ancestor of $U$ or $W$, contradicting Lemma~\ref{lem:mag:inducing}.

  \emph{Case 2: $A$ is an inner vertex of $\pi_\gM$.} By swapping the names of
  $U$ and $W$ if necessary, $B$ follows $A$ on $\pi_\gM$. Write $\pi_\gM$ as
  \[
    U = Q_j \edge Q_{j-1} \edge \cdots \edge Q_1 \edge Q_0 = A \bidirected B
    \edgestar W,
  \]
  with $j \ge 1$ (Fig.~\ref{fig:mag:proof}). As $Q_0 = A$ and $Q_1, \dots,
  Q_{j-1}$ are inner vertices, they are colliders on $\pi_\gM$. Hence, for $1
  \le t \le j$, the edge between $Q_t$ and $Q_{t-1}$ has an arrowhead at
  $Q_{t-1}$, and for $t < j$, also at $Q_t$. We consider $t = 1, 2, \dots,
  j$ in turn and show for each $t$ that either a contradiction arises, or
  $Q_t$ is a parent of $B$; for $t = j$, the latter yields a contradiction as
  well.

  Let $1 \le t \le j$, and assume that $Q_1, \dots, Q_{t-1}$ are parents of
  $B$. The subpath $Q_t \toOrBidirected Q_{t-1} \bidirected \cdots
  \bidirected Q_0 = A$ of $\pi_\gM$ is a path $Q_t \toOrBidirected
  \bidirectedstar A$ in $\gM$, as the edges between $Q_{s}$ and $Q_{s-1}$ for
  $s < t$ have arrowheads at both ends. Its inner vertices $Q_1, \dots,
  Q_{t-1}$ are parents of $B$. Since $A \to B$ is invisible, $Q_t$ is
  adjacent to $B$ (note that $Q_t \neq B$, as $\pi_\gM$ is a path). We
  distinguish the three possible edges between $Q_t$ and $B$.
  \begin{itemize}[leftmargin=*]
  \item $B \to Q_t$: We have $Q_{t-1} \to B$, by the assumption for $t \ge
    2$ and as $A \to B$ for $t = 1$. Then $Q_{t-1} \to B \to Q_t$, so
    $Q_{t-1} \in \An_\gM(Q_t)$. But the edge between $Q_t$ and $Q_{t-1}$ has an
    arrowhead at $Q_{t-1}$, so $Q_{t-1} \not\in \An_\gM(Q_t)$, as $\gM$ is
    ancestral. This case is impossible.
  \item $Q_t \bidirected B$: Replace the subpath $Q_t \edgestar A
    \bidirected B$ of $\pi_\gM$ by the edge $Q_t \bidirected B$. The result is
    a path $U \edgestar Q_t \bidirected B \edgestar W$ in $\gM$, as it does not
    use the new edge. If $Q_t$ is an inner vertex, i.e., $t < j$, it is a
    collider, as its edge to $Q_{t+1}$ is into $Q_t$, as on $\pi_\gM$, and $Q_t
    \bidirected B$ is into $Q_t$. If $B$ is an inner vertex, it is a
    collider, as $Q_t \bidirected B$ is into $B$, and its other edge is into
    $B$, as on $\pi_\gM$. All other inner vertices are unchanged. This
    contradicts Lemma~\ref{lem:mag:inducing}. (If the result is the single
    edge $U \bidirected W$, it directly contradicts that $U$ and $W$ are not
    adjacent.)
  \item $Q_t \to B$: Then $Q_1, \dots, Q_t$ are parents of $B$. If $t < j$,
    we continue with $t + 1$. If $t = j$, then $U = Q_j \to
    B$. Replace the subpath $U \edgestar A \bidirected B$ of $\pi_\gM$ by the
    edge $U \to B$. The result is a path $U \to B \edgestar W$ in $\gM$. If $B$
    is an inner vertex, it is a collider, as $U \to B$ is into $B$. All other
    inner vertices are unchanged, so this contradicts
    Lemma~\ref{lem:mag:inducing}.
  \end{itemize}
  As $t$ cannot exceed $j$, every case eventually leads to a
  contradiction. Hence, $U$ and $W$ are not adjacent in $\gG'{[}_{\bL'}$.

  \emph{Step 4: the marks.} By Steps~2 and~3, $\gG'{[}_{\bL'}$ and $\gM$ have the
  same adjacencies. Let $U$ and $W$ be adjacent. In $\gG'{[}_{\bL'}$, the edge
  has an arrowhead at $W$ if, and only if, $W \not\in \An_{\gG'}(U)$, i.e., by
  Step~1, if, and only if, $W \not\in \An_\gM(U)$. In $\gM$, an edge $U \to W$
  has a tail at $U$ with $U \in \An_\gM(W)$, and an arrowhead at $W$ with $W
  \not\in \An_\gM(U)$, as $\gM$ has no directed cycle; an edge $U \bidirected W$
  has arrowheads at both ends, and neither vertex is an ancestor of the other,
  as $\gM$ is ancestral. Hence, both graphs have the same marks, and
  $\gG'{[}_{\bL'} = \gM$.
\end{proof}

Now we prove the two equivalences of Theorem~\ref{thm:mag}, together with the
corresponding statements for $\gH$. For sufficiency, we use two special cases
of Corollary~13 of \citet{zhang2008causal}, which allows both manipulations
at once: for $A, B \in \bO$ and $\bC \subseteq \bO \setminus \{A, B\}$, if $A$
and $B$ are m-separated given $\bC$ in $\gM_{\underline{\bX}}$ (respectively,
in $\gM_{\overline{\bX}}$), then they are d-separated given $\bC$ in
$\gG_{\underline{\bX}}$ (respectively, in $\gG_{\overline{\bX}}$) for every DAG
$\gG$ represented by $\gM$. Note that m- and d-separation of sets hold if, and
only if, they hold for every pair of a vertex of the first and a vertex of the
second set.

\begin{lemma}\label{lem:mag:m1}
  Let $\bZ, \bX \subseteq \bO$ be disjoint. The following statements are
  equivalent:
  \begin{enumerate}[label=(\alph*)]
  \item $(\bZ \indep \bX)_{\gM_{\underline{\bX}}}$,
  \item $\bZ$ satisfies GFD(1) in every DAG represented by $\gM$, i.e., $(\bZ
    \indep \bX)_{\gG_{\underline{\bX}}}$ for every such DAG $\gG$, and
  \item $(\bZ \indep \bX)_{\gH_{\underline{\bX}}}$.
  \end{enumerate}
\end{lemma}
\begin{proof}
  (a) implies (b) by Corollary~13 of \citet{zhang2008causal}, applied to all
  pairs of a vertex of $\bZ$ and a vertex of $\bX$ with $\bC = \emptyset$.

  We show that the negation of (a) implies the negations of (b) and (c).
  Suppose (a) fails. Then $\gM_{\underline{\bX}}$ contains a proper path $\pi:
  X \edge V_1 \edgestar Z$ without colliders, with $X \in \bX$ and $Z \in
  \bZ$. The edges of $\gM_{\underline{\bX}}$ between vertices outside of
  $\bX$ are the edges of $\gM$ between them, as only edges out of $\bX$ are
  manipulated. The first edge of $\pi$ is one of the following edges, since
  the visible edges out of $\bX$ are deleted:
  \begin{enumerate}[label=(\roman*)]
  \item an edge $X \gets V_1$ of $\gM$,
  \item an edge $X \bidirected V_1$ of $\gM$, or
  \item an edge $X \bidirected V_1$ that replaces an invisible edge $X \to
    V_1$ of $\gM$.
  \end{enumerate}
  In cases (i) and (ii), let $\gG := \canonicaldag(\gM)$, which is represented by
  $\gM$ by~\ref{r:canonical}. In case (iii), let $\gG$ be $\canonicaldag(\gM)$ with
  an additional latent vertex $L$ and the edges $X \gets L \to V_1$, which is
  represented by $\gM$ by Lemma~\ref{lem:mag:invisible}. In $\gG$, replace every
  edge $P \bidirected Q$ of $\pi$ that is an edge of $\gM$ by $P \gets L_{PQ}
  \to Q$, and in case (iii) replace the first edge $X \bidirected V_1$ by $X
  \gets L \to V_1$. The result is a path $\pi'$ in $\gG$. Its only vertex in
  $\bX$ is $X$, and the edge of $\pi'$ at $X$ is into $X$ ($X \gets V_1$,
  $X \gets L_{V_1X}$ or $X \gets L$). Hence, $\pi'$ contains no edge out of $\bX$
  and is a path in $\gG_{\underline{\bX}}$. It has no colliders: the latent
  vertices have no parents, and every inner vertex in $\bO$ has the same
  marks as on $\pi$. Thus, $\pi'$ is open given $\emptyset$ in
  $\gG_{\underline{\bX}}$, and GFD(1) fails in $\gG$, which is represented by
  $\gM$. So (b) fails. In case (iii), $\gH$ contains $X \gets L_{XV_1} \to V_1$,
  as $V_1 \not\in \bX$, and in all cases $\gH$ contains $\canonicaldag(\gM)$. So
  the same construction with $L_{XV_1}$ in place of $L$ yields an open path
  in $\gH_{\underline{\bX}}$, and (c) fails.

  It remains to show that the negation of (c) implies the negation of (a).
  Suppose (c) fails. Then $\gH_{\underline{\bX}}$ contains a proper path
  $\pi'$ from some $X \in \bX$ to some $Z \in \bZ$ without colliders. Every
  latent vertex on $\pi'$ is an inner vertex without parents, so $\pi'$ passes
  through both of its children. The children of a latent vertex $L_{PQ}$ of
  $\canonicaldag(\gM)$ are $P$ and $Q$, and those of an added vertex $L_{X'W}$
  are $X' \in \bX$ and $W$. As $X$ is the only vertex of $\pi'$ in $\bX$, an
  added vertex $L_{X'W}$ on $\pi'$ satisfies $X' = X$, and $\pi'$ starts with
  $X \gets L_{XW} \to W$. Replace this subpath by the edge $X \bidirected W$
  of $\gM_{\underline{\bX}}$, which replaces the invisible edge $X \to W$, and
  replace every subpath $P \gets L_{PQ} \to Q$ by the edge $P \bidirected Q$
  of $\gM$. The directed edges of $\pi'$ are directed edges of $\gM$. Those at $X$
  are into $X$, as $\gH_{\underline{\bX}}$ has no edges out of $\bX$. They are
  kept in $\gM_{\underline{\bX}}$, as are the bidirected edges at $X$ and all
  edges between vertices outside of $\bX$. Hence, the result is a proper path
  $\bX \edgestar \bZ$ in $\gM_{\underline{\bX}}$ with the same marks at the
  vertices of $\bO$, so it has no colliders, and (a) fails.

  Altogether, (a) implies (b), the negation of (a) implies the negations of
  (b) and (c), and the negation of (c) implies the negation of (a). Thus, the
  three statements are equivalent.
\end{proof}

\begin{lemma}\label{lem:mag:m2}
  Let $\bX, \bY, \bZ \subseteq \bO$ be pairwise disjoint. The following
  statements are equivalent:
  \begin{enumerate}[label=(\alph*)]
  \item $(\bX \indep \bY \mid \bZ)_{\gM_{\overline{\bX}}}$,
  \item $\bZ$ satisfies GFD(2) in every DAG represented by $\gM$, i.e., $(\bX
    \indep \bY \mid \bZ)_{\gG_{\overline{\bX}}}$ for every such DAG $\gG$,
  \item $(\bX \indep \bY \mid \bZ)_{\canonicaldag(\gM)_{\overline{\bX}}}$, and
  \item $(\bX \indep \bY \mid \bZ)_{\gH_{\overline{\bX}}}$.
  \end{enumerate}
\end{lemma}
\begin{proof}
  (a) implies (b) by Corollary~13 of \citet{zhang2008causal}, applied to all
  pairs of a vertex of $\bX$ and a vertex of $\bY$ with $\bC = \bZ$, which
  contains neither of them. (b) implies (c), as $\canonicaldag(\gM)$ is
  represented by $\gM$~\ref{r:canonical}.

  To show that (c) implies (a), and that (a) and (d) are equivalent, we apply
  Lemma~\ref{lem:mag:canonical} with $\gM' := \gM_{\overline{\bX}}$, which has no
  directed cycles, as it is a subgraph of $\gM$. Its canonical DAG
  $\canonicaldag(\gM_{\overline{\bX}})$ consists of the directed edges of $\gM$
  that are not into $\bX$, and of the latent vertices $L_{PQ}$ with their two
  edges for the bidirected edges $P \bidirected Q$ of $\gM$ with $P, Q \not\in
  \bX$.

  The DAG $\canonicaldag(\gM)_{\overline{\bX}}$ has the same directed edges
  between vertices of $\bO$, namely those of $\gM$ that are not into $\bX$, and
  the same latent vertices $L_{PQ}$ with $P, Q \not\in \bX$. In addition, it
  contains the latent vertices $L_{PX}$ for the bidirected edges $P
  \bidirected X$ of $\gM$ with $X \in \bX$, whose edge $L_{PX} \to X$ is
  deleted. Each of them has no parents and at most one child, namely $P$ if
  $P \not\in \bX$. Hence, $\canonicaldag(\gM)_{\overline{\bX}}$ is obtained from
  $\canonicaldag(\gM_{\overline{\bX}})$ by adding vertices without parents and
  with at most one child. The DAG $\gH_{\overline{\bX}}$ contains, in addition,
  the latent vertices $L_{XW}$ of Definition~\ref{def:mag:H}. Their edges
  $L_{XW} \to X$ are deleted, so each of them has no parents and only the
  child $W$. Hence, $\gH_{\overline{\bX}}$ is also obtained from
  $\canonicaldag(\gM_{\overline{\bX}})$ by adding vertices without parents and
  with at most one child.

  By Lemma~\ref{lem:mag:canonical}, applied to both DAGs, (a) is equivalent
  to (c) and to (d). Together with (a) $\Rightarrow$ (b) $\Rightarrow$ (c),
  all four statements are equivalent.
\end{proof}

\begin{proof}[Proof of Theorem~\ref{thm:mag}]
  By Lemma~\ref{lem:mag:m1}, \ref{m:1} holds if, and only if, GFD(1) holds in
  every DAG represented by $\gM$. By Lemma~\ref{lem:mag:m2}, \ref{m:2} holds
  if, and only if, GFD(2) holds in every DAG represented by $\gM$. By
  Definition~\ref{def:gfd:mag}, $\bZ$ is a GFD set in $\gM$ if, and only if,
  every DAG represented by $\gM$ satisfies both GFD(1) and GFD(2). This is the
  case if, and only if, GFD(1) holds in every represented DAG and GFD(2)
  holds in every represented DAG, i.e., if, and only if, \ref{m:1}
  and~\ref{m:2} hold.
\end{proof}

\begin{proof}[Proof of Corollary~\ref{cor:mag:H}]
  By Lemma~\ref{lem:mag:m1}, \ref{m:1} is equivalent to GFD(1) in $\gH$, and by
  Lemma~\ref{lem:mag:m2}, \ref{m:2} is equivalent to GFD(2) in $\gH$. The
  claim follows from Theorem~\ref{thm:mag}.
\end{proof}

\begin{proof}[Proof of Corollary~\ref{cor:mag:amenable}]
  Let $\pi: X \to W \tostar Y$ be a proper path in $\gM$ with $X \in \bX$ and
  $Y \in \bY$ whose first edge $X \to W$ is invisible, which exists if $\gM$ is
  not amenable, or let $\pi$ be an edge $X \to Y$. Suppose that $\bZ$ is a
  GFD set. All edges of $\pi$ point away from $X$, and its vertices other than
  $X$ are not in $\bX$, so no edge of $\pi$ is into $\bX$, and $\pi$ is a
  path in $\gM_{\overline{\bX}}$. It has no colliders, and its endpoints are
  not in $\bZ$. By~\ref{m:2}, it is not open given $\bZ$, so some inner
  vertex $V$ of $\pi$ is in $\bZ$. If $\pi$ is the single edge $X \to Y$, it
  has no inner vertices, which already contradicts~\ref{m:2}. Otherwise, $V$
  lies on $\subpath\pi|W-Y$, possibly $V = W$. In $\gM_{\underline{\bX}}$, the
  invisible edge $X \to W$ is replaced by $X \bidirected W$, and the edges of
  $\subpath\pi|W-V$ are kept, as they are not out of $\bX$. Thus, $X
  \bidirected W \tostar V$ is a proper path in $\gM_{\underline{\bX}}$. It has
  no colliders, as all its inner vertices have an outgoing edge on it. This
  contradicts~\ref{m:1}.
\end{proof}

\subsection{Algorithms}

By Corollary~\ref{cor:mag:H}, the GFD sets in a MAG $\gM$ are the GFD sets in
the DAG $\gH$ that only contain vertices of $\bO$. Hence, the algorithms of
Section~\ref{sec:algorithms} can be run on $\gH$ with constraints $\bI
\subseteq \bR \subseteq \bO$. To construct $\gH$, we have to find the
invisible edges out of $\bX$. Algorithm~\ref{alg:mag:H} decides the
visibility of all edges into a vertex $B$ at once, based on the following
lemma.

\begin{lemma}\label{lem:mag:visible}
  Let $B$ be a vertex of a MAG $\gM$. Call a parent $P$ of $B$ \emph{good} if
  there is an edge $C \toOrBidirected P$ such that $C \neq B$ is not adjacent
  to $B$, and let $\gK_B$ be the graph on $\Pa_\gM(B)$ formed by the bidirected
  edges of $\gM$ between parents of $B$. Then an edge $A \to B$ is visible if,
  and only if, the connected component of $A$ in $\gK_B$ contains a good
  vertex.
\end{lemma}
\begin{proof}
  If $A \to B$ is visible, there are a vertex $C \neq B$ that is not adjacent
  to $B$ and a path $C \toOrBidirected P \bidirectedstar A$ whose inner
  vertices are parents of $B$. Then $P$ is good, and $P \bidirectedstar A$ is
  a path in $\gK_B$, as all its vertices are parents of $B$; for the inner
  vertices, this holds by assumption, and $A$ is a parent of $B$. Conversely,
  let $P$ be a good vertex in the component of $A$ in $\gK_B$, with an edge $C
  \toOrBidirected P$ such that $C \neq B$ is not adjacent to $B$, and let $P
  \bidirectedstar A$ be a path in $\gK_B$. Its vertices are parents of $B$,
  and thus adjacent to $B$, whereas $C$ is not, so $C$ is not on it. Hence,
  $C \toOrBidirected P \bidirectedstar A$ is a path whose inner vertices are
  parents of $B$, and $A \to B$ is visible.
\end{proof}

\begin{algorithm}[t]
  \DontPrintSemicolon
  \SetKwInOut{Input}{input}\SetKwInOut{Output}{output}
  \Input{A MAG $\gM$ over $\bO$ and a set $\bX \subseteq \bO$.}
  \Output{The DAG $\gH$ of Definition~\ref{def:mag:H}.}
  $\gH := \canonicaldag(\gM)$\;
  \ForEach{$B \in \Ch_\gM(\bX) \setminus \bX$}{
    Mark the vertices adjacent to $B$.\;
    Determine the good parents of $B$: the parents $P$ with an edge $C
    \toOrBidirected P$ from an unmarked vertex $C \neq B$.\;
    Compute the connected components of the graph $\gK_B$ of the bidirected
    edges between parents of $B$.\;
    \ForEach{$X \in \Pa_\gM(B) \cap \bX$}{
      \If{the component of $X$ in $\gK_B$ contains no good parent, i.e., $X \to
        B$ is invisible}{
        Add a new latent vertex $L_{XB}$ and the edges $X \gets L_{XB} \to B$
        to $\gH$.\;
      }
    }
  }
  \Return $\gH$
  \caption{\textsc{ConstructH}: computing $\gH$ in time $O(|\Ch_\gM(\bX)| \cdot (n+m))$.}
  \label{alg:mag:H}
\end{algorithm}

\begin{corollary}\label{cor:mag:alg}
  Let $\gM$ be a MAG with $n$ vertices and $m$ edges. After computing the DAG
  $\gH$ in time $O(|\Ch_\gM(\bX)|\cdot(n+m))$ with Algorithm~\ref{alg:mag:H},
  the algorithms of Table~\ref{tab:overview} for GFD sets, run on $\gH$ with
  $\bI \subseteq \bR \subseteq \bO$, solve the corresponding problems for GFD
  sets in $\gM$ within the same time bounds.
\end{corollary}
\begin{proof}
  By Lemma~\ref{lem:mag:visible}, Algorithm~\ref{alg:mag:H} adds a latent
  vertex for exactly the invisible edges $X \to B$ with $X \in \bX$ and $B
  \not\in \bX$, so it computes $\gH$. The canonical DAG is constructed in time
  $O(n+m)$. For each $B$, marking the adjacent vertices, scanning the edges
  at the parents of $B$ for good parents, and computing the components of
  $\gK_B$ take time $O(n+m)$, which gives the total time $O(|\Ch_\gM(\bX)| \cdot
  (n+m))$.

  Correctness of the algorithms run on $\gH$ follows from
  Corollary~\ref{cor:mag:H}. The DAG $\gH$ has at most $n + m$ vertices and at
  most $3m$ edges, so the bounds $O(n+m)$ remain valid. In the bounds
  $O(n(n+m))$, the factor $n$ only bounds the number of augmenting paths or
  of recursion levels, which is at most $|\bR| \le n$ (see the Discussion),
  so these bounds remain valid as well.
\end{proof}

The bound $O(|\Ch_\gM(\bX)|\cdot(n+m))$ for the visibility tests matches the
bound for testing amenability
\citep[Section~9.1]{van2019separators}.

\begin{validation}
\paragraph{Validation.} We tested Theorem~\ref{thm:mag} and
Corollary~\ref{cor:mag:H} on random DAGs with up to $6$ observed and $4$
latent vertices and up to three treatment vertices, grouped by their MAGs.
For each MAG $\gM$, we compared the criteria with Definition~\ref{def:gfd} in
all sampled DAGs with MAG $\gM$, and in $\canonicaldag(\gM)$ with latent common
causes added to every subset of invisible edges for which the result is
still represented by $\gM$. For $23{,}950$ candidate sets in $1{,}689$ MAGs,
which represent $27{,}150$ of these DAGs, \ref{m:1} and~\ref{m:2} agreed with
GFD(1) and GFD(2) in all of them. On $23{,}384$ further sets, Definition~\ref{def:gfd} in $\gH$ agreed as
well, and for all $8{,}664$ invisible edges, adding a single latent common
cause kept the MAG (Lemma~\ref{lem:mag:invisible}). Run on $\gH$, the algorithms of
Table~\ref{tab:overview} agreed with brute force on $3{,}306$ instances,
$1{,}882$ of which have a GFD set. None of the $985$ instances in which $\gM$ is
not amenable had a GFD set (Corollary~\ref{cor:mag:amenable}). In a separate run with $20{,}672$ sets,
applying Definition~\ref{def:gfd} to $\canonicaldag(\gM)$ instead accepted $507$
sets that are not GFD sets in $\gM$, deleting all edges out of $\bX$ instead of
using $\gM_{\underline{\bX}}$ decided GFD(1) wrongly for $3{,}234$ sets, and
deleting only the directed edges into $\bX$ instead of using
$\gM_{\overline{\bX}}$ rejected $685$ GFD sets.
\end{validation}

\section{Front-door adjustment in PAGs}\label{sec:pag}

A MAG is rarely known exactly. Constraint-based algorithms such as FCI learn
only its Markov equivalence class from data, which is represented by a
\emph{partial ancestral graph (PAG)} \citep{zhang2008completeness}. In this
section, we extend the GFD criterion to PAGs, again assuming that there is no
selection bias. We combine the techniques of the two previous sections. As for
CPDAGs, we collapse the treatments into a single vertex $\hat X$ and test the
two conditions of Definition~\ref{def:gfd} in two graphs that are constructed
from a single member of the class. As for MAGs, these graphs are mixed graphs,
and edges at $\bX$ that may be confounded are treated as bidirected edges for
the first condition. Apart from Definition~\ref{def:gfd}, the notation of
Section~\ref{sec:prelim}, the algorithms of Section~\ref{sec:algorithms}, and
the definitions and results of Section~\ref{sec:mag}, the section is
self-contained. Throughout, $\gP$ denotes a PAG over $\bO$.

\paragraph{PAGs.} Two MAGs over $\bO$ are \emph{Markov equivalent} if they
have the same m-separations. For a MAG $\gM$ over $\bO$, let $[\gM]$ be the set of
MAGs over $\bO$ that are Markov equivalent to $\gM$. The \emph{PAG} of $[\gM]$ is
the graph over $\bO$ with the adjacencies of $\gM$ in which every edge has one of
three marks at each of its two endpoints: an arrowhead if all MAGs in $[\gM]$
have an arrowhead there, a tail if all MAGs in $[\gM]$ have a tail there, and a
\emph{circle} otherwise \citep[Definition~3]{zhang2008causal}. For the PAG
$\gP$ of $[\gM]$, we write $[\gP] := [\gM]$ and call the MAGs in $[\gP]$ the
\emph{members} of $\gP$. Thus, the arrowheads and tails of $\gP$ are marks of
every member, and every circle is an arrowhead in some member and a tail in
another. A MAG without selection bias has no undirected edges, so a tail at one
endpoint of an edge of $\gP$ implies an arrowhead at the other endpoint in
every member, and hence in $\gP$. Therefore, the edges of $\gP$ are of the
forms $A \to B$, $A \bidirected B$, $A \circto B$ and $A \circcirc B$. We write
$A \anyto B$ for an edge with an arrowhead at $B$ and an arbitrary mark at $A$.
A vertex $A$ is a \emph{parent} of $B$ in $\gP$ if $\gP$ contains $A \to B$;
it is then a parent of $B$ in every member. The \emph{circle component} of
$\gP$ is the undirected graph over $\bO$ formed by the edges $A \circcirc B$.
A path $\langle V_0, \dots, V_k \rangle$ is \emph{possibly directed} if, for
$1 \le i \le k$, the edge between $V_{i-1}$ and $V_i$ has no arrowhead at
$V_{i-1}$, i.e., it is $V_{i-1} \to V_i$, $V_{i-1} \circto V_i$ or $V_{i-1}
\circcirc V_i$. Every directed path of a member is possibly directed in $\gP$.
Extending our notation for paths, $A \circcircplus B$ and $A \circcircstar B$
are paths from $A$ to $B$ whose edges are of the form $\circcirc$, and $A
\toOrCirctostar B$ is a path whose edges are of the form $\to$ or $\circto$,
pointing towards $B$.

In a mixed graph, three vertices form an \emph{unshielded triple} $\langle A,
B, C\rangle$ if $B$ is adjacent to $A$ and to $C$, but $A$ and $C$ are not
adjacent. It is an \emph{unshielded collider} if both edges are into $B$. A
path $u = \langle \theta, Q_1, \dots, Q_k, \beta, \gamma\rangle$ with $k \ge 1$
is a \emph{discriminating path} for $\beta$ if $\theta$ is not adjacent to
$\gamma$, and every $Q_i$ is a collider on $u$ and a parent of $\gamma$
\citep[Definition~3.8]{ali2009markov}. We use the following known facts.

\begin{enumerate}[label=(P\arabic*), leftmargin=3em]
\item\label{p:equiv} Two MAGs over $\bO$ are Markov equivalent if, and only
  if, they have the same adjacencies and the same unshielded colliders, and for
  every path $u$ that is a discriminating path for a vertex $\beta$ in both
  MAGs, $\beta$ is a collider on $u$ in one MAG if, and only if, it is a
  collider on $u$ in the other \citep{spirtes1997polynomial},
  \citep[Theorem~4.1]{ali2009markov}.
\item\label{p:p1} If $\gP$ contains $A \anyto B \circcirc C$, then it contains
  an edge $A \anyto C$ \citep[Lemma~2]{zhang2007characterization}.
\item\label{p:minimal} The circle component of $\gP$ is chordal
  \citep[proof of Lemma~3]{zhang2007characterization}. Replacing every edge $A
  \circto B$ by $A \to B$, and orienting the edges of the circle component
  acyclically and without unshielded colliders, yields a member of $[\gP]$
  \citep[Lemma~4]{zhang2007characterization}. For every vertex $V$, such an
  orientation exists in which $V$ has no parent among its neighbors in the
  circle component: orient every edge from the earlier to the later vertex in
  an ordering computed by maximum cardinality search started at $V$. The
  reverse of this ordering is a perfect elimination ordering of the chordal
  circle component \citep{tarjan1984simple}, so the earlier neighbors of every
  vertex are pairwise adjacent, and the orientation is acyclic and has no
  unshielded colliders.
\end{enumerate}

We call the members constructed in~\ref{p:minimal} \emph{arrowhead-minimal}:
their arrowheads are the arrowheads of $\gP$ and one arrowhead on each edge $A
\circcirc B$. An arrowhead-minimal member contains $A \to B$ for every edge $A
\to B$ or $A \circto B$ of $\gP$, and its bidirected edges are exactly the
edges $A \bidirected B$ of $\gP$. In particular, it contains every path $A
\toOrCirctostar B$ of $\gP$ as a directed path.

\paragraph{Visibility in PAGs.} Following \citet[Section~4]{zhang2008causal},
an edge $A \to B$ of $\gP$ is \emph{visible} if it satisfies the definition of
visibility of Section~\ref{sec:mag} in $\gP$, i.e., if there are a vertex $C
\neq B$ that is not adjacent to $B$ and a path $C \anyto \bidirectedstar A$ in
$\gP$ whose inner vertices are parents of $B$ in $\gP$. \citet{zhang2008causal}
calls such edges \emph{definitely visible}. All marks of such a path are marks
of every member, and $\gP$ and its members have the same adjacencies. Hence, a
visible edge of $\gP$ is visible in every member. Conversely, an edge $A \to
B$ of $\gP$ that is not visible is invisible in some member
(Lemma~\ref{lem:pag:invisible} below).

\begin{definition}\label{def:gfd:pag}
  Let $\gP$ be a PAG over $\bO$, and let $\bX, \bY, \bZ \subseteq \bO$ be
  pairwise disjoint with $\bI \subseteq \bZ \subseteq \bR \subseteq \bO$. The
  set $\bZ$ is a \emph{GFD set} relative to $(\bX, \bY)$ in $\gP$ if it is a
  GFD set relative to $(\bX, \bY)$ in every member of $[\gP]$, i.e., in every
  DAG represented by a member of $[\gP]$.
\end{definition}

By Theorem~\ref{thm:mag}, $\bZ$ is a GFD set in $\gP$ if, and only if,
\ref{m:1} and~\ref{m:2} hold in every member of $[\gP]$. It does not suffice to
check them in a single member, because the members differ at $\bX$: an edge $X
\circcirc V$ is $X \to V$ in some members and $V \to X$ in others, an edge $V
\circto X$ is $V \to X$ in some members and $V \bidirected X$ in others, and an
edge $X \circto V$ is $X \bidirected V$ in some members and a directed edge,
visible or not, in others (Example~\ref{ex:pag} below). As for CPDAGs, we therefore turn
the edges at $\bX$ into $\bX$ for the first condition and out of $\bX$ for the
second one, after collapsing $\bX$ into a single vertex. As for MAGs, edges
that may be confounded become bidirected edges for the first condition.

\begin{definition}\label{def:pag:H}
  Let $\gP$ be a PAG over $\bO$, $\bX \subseteq \bO$, and $\gM_0$ an
  arrowhead-minimal member of $[\gP]$. Let $\bP$ be the set of vertices $P$
  for which there is a proper path $\bX \circcircplus P$ in $\gP$, and let
  $\bW$, $\bS$ and $\bD$ be the sets of vertices $V \not\in \bX$ for which
  $\gP$ contains, for some $X \in \bX$,
  \begin{itemize}[leftmargin=3em]
  \item[$\bW$:] an edge $V \to X$, $V \circto X$ or $V \circcirc X$,
  \item[$\bS$:] an edge $X \bidirected V$, an edge $X \circto V$, or an edge $X
    \to V$ that is not visible,
  \item[$\bD$:] an edge $X \to V$ or $X \circto V$,
  \end{itemize}
  respectively, and let $\bK := \bD \cup \bP$. Let $\hat X$ be a new vertex. We
  define the mixed graphs
  \begin{align*}
    \gH^- &:= (\gM_0 \setminus \bX) \cup \{ W \to \hat X \mid W \in \bW\} \cup \{ S
    \bidirected \hat X \mid S \in \bS \setminus \bW\}, \\
    \gH^+ &:= (\gM_0 \setminus \bX) \cup \{ \hat X \to K \mid K \in \bK \}.
  \end{align*}
\end{definition}

Thus, $\bX$ is collapsed into $\hat X$. In $\gH^-$, the parents of $\hat X$ are
the vertices outside of $\bX$ that are parents of $\bX$ in some member, and its
spouses are the remaining vertices that are joined to $\bX$ by a bidirected
edge or by an invisible edge out of $\bX$ in some member (see the proof of
Lemma~\ref{lem:pag:gfd1} below). In $\gH^+$, the children of $\hat X$ are the
vertices with an edge $X \to V$ or $X \circto V$ from some $X \in \bX$, and, as
for CPDAGs, all vertices that are reachable from $\bX$ along circle edges.
Both graphs have no directed cycles and $O(n+m)$ edges, where $n$ and $m$ are
the numbers of vertices and edges of $\gP$, no edge is out of $\hat X$ in $\gH^-$,
and no edge is into $\hat X$ in $\gH^+$. If $\gP$ has no circles, then $\gP$ is
its only member, $\bP = \emptyset$, and $\gH^-$ and $\gH^+$ are obtained from
$\gP_{\underline{\bX}}$ and $\gP_{\overline{\bX}}$ by collapsing $\bX$ into
$\hat X$, where an edge $W \bidirected \hat X$ is omitted if $W \to \hat X$ is
present.

\begin{theorem}\label{thm:pag}
  Let $\gP$ be a PAG over $\bO$, $\gM_0$ an arrowhead-minimal member of
  $[\gP]$, and let $\bX, \bY, \bZ \subseteq \bO$ be pairwise disjoint. Let
  $\gH^-$ and $\gH^+$ be constructed from $\gM_0$ as in
  Definition~\ref{def:pag:H}. Then $\bZ$ is a GFD set relative to $(\bX, \bY)$
  in $\gP$ if, and only if,
  \[
    (\bZ \indep \hat X)_{\gH^-} \quad\text{and}\quad (\hat X \indep \bY \mid
    \bZ)_{\gH^+}.
  \]
  Moreover, $(\bZ \indep \hat X)_{\gH^-}$ holds if, and only if, $\bZ$ satisfies
  GFD(1) in every DAG represented by a member of $[\gP]$.
\end{theorem}

As for CPDAGs, neither graph needs to be Markov equivalent to a member with
edges removed, and the two conditions cannot be separated. In $\gH^+$, there
may be colliders $\hat X \to P \gets B$ with $P \in \bP$ that have no
counterpart in the members, but the first condition implies that no vertex of
$\bP$ is an ancestor of $\bZ$ (Lemma~\ref{lem:pag:gfd1}), so that such
colliders are blocked. The member $\gM_0$ has to be arrowhead-minimal, as the proof transfers
directed paths from other members to $\gM_0$ along edges $A \circto B$ of $\gP$
(Lemma~\ref{lem:pag:jump}), which are $A \bidirected B$ in some members.

As for MAGs (Corollary~\ref{cor:mag:amenable}), there is no GFD set if some
proper possibly directed path from $\bX$ to $\bY$ starts with an edge that is
not a visible edge out of $\bX$, similar to the amenability condition of
\citet{perkovic2018complete} for covariate adjustment in PAGs. This follows from
Theorem~\ref{thm:pag}, so the algorithms need no separate test.

\begin{corollary}\label{cor:pag:amenable}
  Let $\bX, \bY \subseteq \bO$ be disjoint. If $\gP$ contains a proper possibly
  directed path from $\bX$ to $\bY$ whose first edge is not a visible edge $X
  \to V$, then there is no GFD set relative to $(\bX, \bY)$ in $\gP$. There is
  also none if $\gP$ contains an edge $X \to Y$ with $X \in \bX$ and $Y \in
  \bY$, visible or not.
\end{corollary}

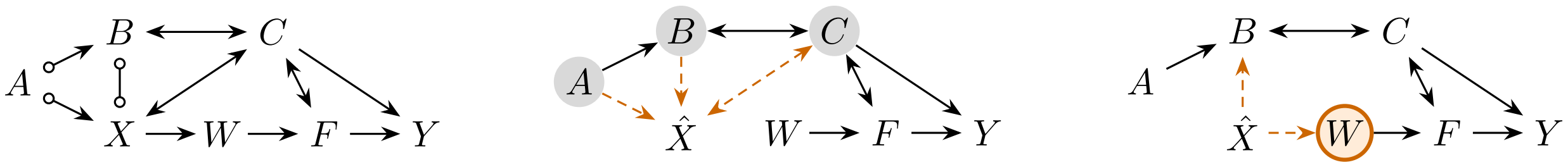
\begin{figure}[t]
  \centering
  \tikzset{
    bid/.style={<->, >={Stealth}, semithick},
    circarc/.style={{Circle[open,length=3.5pt,width=3.5pt]}-{Stealth}, semithick},
    circcirc/.style={{Circle[open,length=3.5pt,width=3.5pt]}-{Circle[open,length=3.5pt,width=3.5pt]}, semithick},
    forb/.style={circle, fill=black!15, inner sep=1pt, minimum size=15pt},
    added/.style={->, >={Stealth}, semithick, orange!80!black, densely dashed},
    addedbid/.style={<->, >={Stealth}, semithick, orange!80!black, densely dashed}
  }
  \begin{tikzpicture}[scale=0.82]
    \node[gv] (a) at (-1.3,0.65) {$A$};
    \node[gv] (b) at (0,1.3) {$B$};
    \node[gv] (x) at (0,0) {$X$};
    \node[gv] (c) at (1.95,1.3) {$C$};
    \node[gv] (w) at (1.3,0) {$W$};
    \node[gv] (f) at (2.6,0) {$F$};
    \node[gv] (y) at (3.9,0) {$Y$};
    \draw[circarc] (a) -- (x); \draw[circarc] (a) -- (b); \draw[circcirc] (b) -- (x);
    \draw[bid] (b) -- (c); \draw[bid] (c) -- (x); \draw[bid] (c) -- (f);
    \draw[arc] (c) -- (y);
    \draw[arc] (x) -- (w); \draw[arc] (w) -- (f); \draw[arc] (f) -- (y);
    \node at (1.3,-0.8) {(a) PAG $\gP$};
  \end{tikzpicture}
  \hfill
  \begin{tikzpicture}[scale=0.82]
    \node[forb] (a) at (-1.3,0.65) {$A$};
    \node[forb] (b) at (0,1.3) {$B$};
    \node[gv] (x) at (0,0) {$\hat X$};
    \node[forb] (c) at (1.95,1.3) {$C$};
    \node[gv] (w) at (1.3,0) {$W$};
    \node[gv] (f) at (2.6,0) {$F$};
    \node[gv] (y) at (3.9,0) {$Y$};
    \draw[added] (a) -- (x); \draw[arc] (a) -- (b); \draw[added] (b) -- (x);
    \draw[bid] (b) -- (c); \draw[addedbid] (c) -- (x); \draw[bid] (c) -- (f);
    \draw[arc] (c) -- (y);
    \draw[arc] (w) -- (f); \draw[arc] (f) -- (y);
    \node at (1.3,-0.8) {(b) $\gH^-$};
  \end{tikzpicture}
  \hfill
  \begin{tikzpicture}[scale=0.82]
    \node[gv] (a) at (-1.3,0.65) {$A$};
    \node[gv] (b) at (0,1.3) {$B$};
    \node[gv] (x) at (0,0) {$\hat X$};
    \node[gv] (c) at (1.95,1.3) {$C$};
    \node[sepv] (w) at (1.3,0) {$W$};
    \node[gv] (f) at (2.6,0) {$F$};
    \node[gv] (y) at (3.9,0) {$Y$};
    \draw[arc] (a) -- (b); \draw[added] (x) -- (b);
    \draw[bid] (b) -- (c); \draw[bid] (c) -- (f);
    \draw[arc] (c) -- (y);
    \draw[added] (x) -- (w); \draw[arc] (w) -- (f); \draw[arc] (f) -- (y);
    \node at (1.3,-0.8) {(c) $\gH^+$};
  \end{tikzpicture}
  \caption{The construction of Definition~\ref{def:pag:H} for the PAG $\gP$
    in (a) with $\bX = \{X\}$ and $\bY = \{Y\}$ (Example~\ref{ex:pag}). (b)~In
    $\gH^-$, the parents of $\hat X$ are $A$ and $B$, and its spouse is $C$
    (dashed). The shaded vertices are m-connected to $\hat X$ in $\gH^-$, so they
    violate the first condition of Theorem~\ref{thm:pag}. (c)~In $\gH^+$, the
    children of $\hat X$ (dashed) are $W$, as $\gP$ contains $X \to W$, and
    $B$, as $\gP$ contains $X \circcirc B$. The GFD set $\{W\}$ (circled)
    m-separates $\hat X$ and $Y$ in $\gH^+$.}
  \label{fig:pag:construction}
\end{figure}

\begin{example}\label{ex:pag}
  Consider the PAG $\gP$ of Fig.~\ref{fig:pag:construction}(a) with $\bX =
  \{X\}$ and $\bY = \{Y\}$. It has ten members. Depending on the member, $B$ is
  a parent, a child or a spouse of $X$, and $A$ is a parent or a spouse of $X$.
  The edge $X \to W$ is visible, as $\gP$ contains $A \circto X$, and $A$ is
  not adjacent to $W$. Here, $\bW = \{A, B\}$, $\bS = \{C\}$, $\bD = \{W\}$ and
  $\bP = \{B\}$, so $\bK = \{B, W\}$. In every arrowhead-minimal member $\gM_0$,
  the graph $\gM_0 \setminus \bX$ is obtained from $\gP \setminus \bX$ by
  replacing $A \circto B$ with $A \to B$. Figs.~\ref{fig:pag:construction}(b)
  and~(c) show $\gH^-$ and $\gH^+$. In $\gH^-$, the vertices $A$, $B$, $C$ and $Y$ are
  m-connected to $\hat X$, so only subsets of $\{W, F\}$ satisfy the first
  condition of Theorem~\ref{thm:pag}. In $\gH^+$, the set $\{W\}$ blocks the path
  $\hat X \to W \to F \to Y$, and the path $\hat X \to B \bidirected C \to Y$ is
  blocked, as $B$ is a collider that is not an ancestor of $W$. By
  Theorem~\ref{thm:pag}, $\{W\}$ and $\{W, F\}$ are the GFD sets in $\gP$, as
  confirmed by testing \ref{m:1} and~\ref{m:2} in all ten members.

  Adding the edge $B \to Y$ to $\gP$ yields the PAG of another Markov
  equivalence class, again with ten members. In the members of this class with
  $B \to X$, \ref{m:1} and~\ref{m:2} still hold for $\{W\}$, whereas in the
  members with $X \to B$, the path $X \to B \to Y$ is open given $\{W\}$, so
  \ref{m:2} fails. Hence, it does not suffice to test the conditions of
  Theorem~\ref{thm:mag} in a single member. Accordingly, $\gH^+$ then contains the path $\hat X \to B \to
  Y$, which cannot be blocked, as $B \in \bW$ must not be in a GFD set by
  Lemma~\ref{lem:pag:gfd1} below. So this PAG has no GFD set.
\end{example}

\subsection{Proof of Theorem~\ref{thm:pag}}

Throughout, $\gP$, $\gM_0$, $\bX$, $\bY$, $\bZ$, $\bW$, $\bS$, $\bD$, $\bP$,
$\bK$, $\hat X$, $\gH^-$ and $\gH^+$ are as in Theorem~\ref{thm:pag} and
Definition~\ref{def:pag:H}. For a mixed graph $\gK$, a path is
\emph{collider-free} if it has no colliders, and two vertices $A$ and $B$ are
\emph{connected} in $\gK$ if $A = B$ or $\gK$ contains a collider-free path between
them, i.e., if $A = B$ or $A$ and $B$ are m-connected given $\emptyset$. As
directed paths are collider-free, $A \in \An_\gK(B)$ implies that $A$ and $B$ are
connected. Besides the characterization of $(\bZ \indep \bX)_\gK$ by proper
collider-free paths from Section~\ref{sec:mag}, we repeatedly use the following
simple facts about a mixed graph $\gK$.
\begin{enumerate}[label=(S\arabic*), leftmargin=3em]
\item\label{s:directed} A collider-free path whose first edge is out of its
  first vertex is directed: every further vertex has an arrowhead on the
  previous edge, so the next edge has a tail at it.
\item\label{s:tail} If $\gK$ is ancestral, $A \in \An_\gK(B)$ and $A \neq B$ are
  adjacent, then $\gK$ contains $A \to B$: an edge with an arrowhead at $A$ would
  imply $A \not\in \An_\gK(B)$.
\item\label{s:add} Adding edges to $\gK$ without creating directed cycles does not
  destroy m-connections: an open path remains a path with the same colliders
  and non-colliders, and ancestor sets only grow.
\end{enumerate}

The first lemma shows that the graphs that we construct from members are MAGs.

\begin{lemma}\label{lem:pag:sub}
  Let $\gK$ be an ancestral mixed graph over a set $\bO'$ such that, for all
  non-adjacent $U, W \in \bO'$, $\gK$ contains no path $U \edgestar W$ on which
  every inner vertex is a collider and an ancestor of $U$ or $W$. Then
  $\canonicaldag(\gK){[}_\bL = \gK$ for the latent vertices $\bL$ of
  $\canonicaldag(\gK)$; in particular, $\gK$ is a MAG. Moreover, for every MAG $\gM$
  over $\bO$, the graph $\gM \setminus \bX$ is a MAG over $\bO \setminus \bX$.
\end{lemma}
\begin{proof}
  Let $\gG := \canonicaldag(\gK)$. As in the proof of
  Lemma~\ref{lem:mag:invisible}, we show that $\gG{[}_\bL$ and $\gK$ have the same
  ancestral relations, the same adjacencies, and the same marks.

  \emph{Ancestors.} The directed edges of $\gG$ between vertices of $\bO'$ are
  exactly the directed edges of $\gK$, and the latent vertices of $\gG$ have no
  parents. As in the proof of Lemma~\ref{lem:mag:canonical}, a directed path
  of $\gG$ between two vertices of $\bO'$ contains no latent vertex. Hence, for
  $U, W \in \bO'$, we have $U \in \An_\gG(W)$ if, and only if, $U \in \An_\gK(W)$.

  \emph{Adjacencies of $\gK$ are adjacencies of $\gG{[}_\bL$.} Let $U$ and $W$ be
  adjacent in $\gK$. If $\gK$ contains $U \to W$, then $\gG$ contains this edge,
  which is an inducing path without inner vertices. If $\gK$ contains $U
  \bidirected W$, then $\gG$ contains the path $U \gets L_{UW} \to W$, whose only
  inner vertex is latent and not a collider, so it is an inducing path as well.
  By~\ref{r:inducing}, $U$ and $W$ are adjacent in $\gG{[}_\bL$.

  \emph{There are no further adjacencies.} Let $U$ and $W$ be non-adjacent in
  $\gK$, and suppose that $\gG$ contains an inducing path $\pi$ between $U$ and
  $W$. As in the proof of Lemma~\ref{lem:mag:canonical}, every latent vertex on
  $\pi$ occurs in a subpath $A \gets L_{AB} \to B$, and replacing every such
  subpath by $A \bidirected B$ yields a path $\pi_\gK$ in $\gK$ between $U$ and $W$
  with the same vertices of $\bO'$ in the same order and with the same marks
  at them. Every inner vertex of $\pi_\gK$ is an inner vertex of $\pi$ in $\bO'$,
  so it is a collider on $\pi$, and thus on $\pi_\gK$, and it is an ancestor of
  $U$ or $W$ in $\gG$, and thus in $\gK$. This contradicts the assumption on $\gK$.

  \emph{The marks.} Let $U$ and $W$ be adjacent. In $\gG{[}_\bL$, the edge between
  them has an arrowhead at $W$ if, and only if, $W \not\in \An_\gG(U)$, i.e., if,
  and only if, $W \not\in \An_\gK(U)$. As in Step~4 of the proof of
  Lemma~\ref{lem:mag:invisible}, the same holds in $\gK$, since $\gK$ is
  ancestral. Hence, $\gG{[}_\bL = \gK$.

  For the second statement, let $\gM$ be a MAG over $\bO$. The graph $\gM
  \setminus \bX$ is ancestral: it has no directed cycles, and for every edge $A
  \toOrBidirected B$ of $\gM \setminus \bX$, we have $B \not\in \An_\gM(A)
  \supseteq \An_{\gM \setminus \bX}(A)$. Two vertices of $\bO \setminus \bX$ are
  adjacent in $\gM \setminus \bX$ if, and only if, they are adjacent in $\gM$. A
  path in $\gM \setminus \bX$ on which every inner vertex is a collider and an
  ancestor of an endpoint in $\gM \setminus \bX$ is such a path in $\gM$, as $\gM
  \setminus \bX$ contains all edges of $\gM$ between its vertices, and its
  ancestral relations are ancestral relations in $\gM$. By
  Lemma~\ref{lem:mag:inducing}, $\gM$ contains no such path between non-adjacent
  vertices, so neither does $\gM \setminus \bX$, and the first statement applies.
\end{proof}

The next lemma is the analogue of Lemma~\ref{lem:cpdag:delete} for PAGs.

\begin{lemma}\label{lem:pag:delete}
  For all $\gM, \gM' \in [\gP]$, the MAGs $\gM \setminus \bX$ and $\gM' \setminus
  \bX$ are Markov equivalent. In particular, two vertices are connected in $\gM
  \setminus \bX$ if, and only if, they are connected in $\gM' \setminus \bX$.
\end{lemma}
\begin{proof}
  By Lemma~\ref{lem:pag:sub}, $\gM \setminus \bX$ and $\gM' \setminus \bX$ are
  MAGs over $\bO \setminus \bX$. We verify the three conditions
  of~\ref{p:equiv} for them, using that $\gM$ and $\gM'$ satisfy these conditions,
  as they are Markov equivalent. Deleting $\bX$ does not change the edges
  between the remaining vertices.
  \begin{itemize}[leftmargin=*]
  \item Both graphs have the adjacencies of $\gP$ between vertices of $\bO
    \setminus \bX$.
  \item A triple of vertices of $\bO \setminus \bX$ is an unshielded triple in
    $\gM \setminus \bX$ if, and only if, it is one in $\gM$, and it is an
    unshielded collider in $\gM \setminus \bX$ if, and only if, it is one in $\gM$.
    The same holds for $\gM'$. As $\gM$ and $\gM'$ have the same unshielded
    colliders, so have $\gM \setminus \bX$ and $\gM' \setminus \bX$.
  \item Let $u$ be a discriminating path for a vertex $\beta$ in both $\gM
    \setminus \bX$ and $\gM' \setminus \bX$. The definition of a discriminating
    path only refers to the edges of $u$, to the adjacency of the endpoints of
    $u$, and to edges into the last vertex $\gamma$ of $u$ from vertices of $u$.
    These are the same in $\gM \setminus \bX$ and in $\gM$, and in $\gM' \setminus
    \bX$ and in $\gM'$. Hence, $u$ is a discriminating path for $\beta$ in $\gM$
    and in $\gM'$, and by~\ref{p:equiv}, $\beta$ is a collider on $u$ in $\gM$ if,
    and only if, it is a collider on $u$ in $\gM'$. As $\beta$ has the same edges
    on $u$ in $\gM \setminus \bX$ as in $\gM$, and in $\gM' \setminus \bX$ as in
    $\gM'$, the same holds for $\gM \setminus \bX$ and $\gM' \setminus \bX$.
  \end{itemize}
  By~\ref{p:equiv}, $\gM \setminus \bX$ and $\gM' \setminus \bX$ are Markov
  equivalent. In particular, two distinct vertices are m-connected given
  $\emptyset$ in one of them if, and only if, they are m-connected given
  $\emptyset$ in the other.
\end{proof}

The next lemma characterizes m-separation from a set without outgoing edges,
given $\emptyset$. It applies to the first condition in the members and in
$\gH^-$.

\begin{lemma}\label{lem:pag:local}
  Let $\gK$ be a mixed graph without directed cycles, and let $\bT$ be a set of
  vertices of $\gK$ such that no edge of $\gK$ is out of a vertex of $\bT$. Let
  $\bA := \Pa_\gK(\bT) \setminus \bT$, and let $\bB$ be the set of vertices $V
  \not\in \bT$ with an edge $V \bidirected T$ for some $T \in \bT$. Then, for
  every set $\bZ$ of vertices that is disjoint from $\bT$, $(\bZ \indep
  \bT)_\gK$ holds if, and only if,
  \begin{enumerate}[label=(\alph*)]
  \item no vertex of $\bZ$ is connected to a vertex of $\bA$ in $\gK \setminus
    \bT$, and
  \item no vertex of $\bB$ is an ancestor of a vertex of $\bZ$ in $\gK \setminus
    \bT$.
  \end{enumerate}
\end{lemma}
\begin{proof}
  The statement $(\bZ \indep \bT)_\gK$ fails if, and only if, $\gK$ contains a
  proper collider-free path $\pi$ from a vertex $T \in \bT$ to a vertex $Z \in
  \bZ$. Let $V_1$ be the second vertex of $\pi$. Then $V_1 \not\in \bT$, as
  $\pi$ is proper, and since no edge is out of $T$, the first edge of $\pi$ is
  $T \gets V_1$ with $V_1 \in \bA$, or $T \bidirected V_1$ with $V_1 \in \bB$.
  All vertices of $\pi$ except $T$ are outside of $\bT$, so $\sigma :=
  \subpath\pi|V_1-Z$ is a path in $\gK \setminus \bT$, which has the same edges
  between these vertices as $\gK$.

  First, let $\pi$ start with $T \gets V_1$. As $\pi$ is collider-free, so is
  its subpath $\sigma$, and $V_1 \in \bA$ and $Z$ are connected in $\gK
  \setminus \bT$. Hence, (a) fails.
  Conversely, if (a) fails, there are $Z \in \bZ$ and $V_1 \in \bA$ with $V_1 =
  Z$ or with a collider-free path $\sigma$ between $V_1$ and $Z$ in $\gK
  \setminus \bT$. For $T \in \bT$ with $V_1 \to T$, the edge $T \gets V_1$,
  followed by $\sigma$ if $V_1 \neq Z$, is a proper collider-free path in $\gK$,
  as the edge $T \gets V_1$ has a tail at $V_1$, so $V_1$ is not a collider on
  it. So $(\bZ \indep \bT)_\gK$ fails.

  Next, let $\pi$ start with $T \bidirected V_1$. If $V_1 \neq Z$, then $V_1$
  is an inner vertex with an arrowhead on this edge, so the next edge of $\pi$
  is out of $V_1$, as $V_1$ is not a collider. By~\ref{s:directed}, $\sigma$ is
  a directed path. In both cases, $V_1 \in \bB$ is an ancestor of $Z$ in $\gK
  \setminus \bT$, and (b) fails. Conversely, if (b) fails, there are $V_1 \in
  \bB$ and a directed path $\sigma$ from $V_1$ to some $Z \in \bZ$ in $\gK
  \setminus \bT$, possibly with $V_1 = Z$. For $T \in \bT$ with $T \bidirected
  V_1$, the edge $T \bidirected V_1$ followed by $\sigma$ is a proper
  collider-free path in $\gK$, as $V_1$ is not a collider on it. So $(\bZ \indep
  \bT)_\gK$ fails.
\end{proof}

The next lemma is the soundness of the orientation rules R1 and R4 of FCI
\citep{zhang2008completeness}, restricted to the situation that we need. We
use it to show that certain edges of $\gP$ are directed.

\begin{lemma}\label{lem:pag:circle}
  Let $\pi: C \anyto Q_1 \bidirectedstar Q_k \edge B$ be a path in $\gP$ with
  inner vertices $Q_1, \dots, Q_k$, $k \ge 1$, such that $C$ is not adjacent
  to $B$, and $Q_1, \dots, Q_{k-1}$ are parents of $B$ in $\gP$. Then the mark
  at $Q_k$ on the edge between $Q_k$ and $B$ is not a circle.
\end{lemma}
\begin{proof}
  All arrowheads and tails of $\gP$ are marks of every member $\gM$. The edge
  of $\pi$ before $Q_k$, i.e., $C \anyto Q_1$ if $k = 1$, and $Q_{k-1}
  \bidirected Q_k$ if $k \geq 2$, has an arrowhead at $Q_k$. Hence, $Q_k$ is a
  collider on $\pi$ in $\gM$ if, and only if, $\gM$ has an arrowhead at $Q_k$
  on the edge between $Q_k$ and $B$. We show that $Q_k$ is a collider on $\pi$
  in all members or in none, so this mark is the same in all members, and it
  is not a circle in $\gP$.

  If $k = 1$, then $\langle C, Q_1, B\rangle$ is an unshielded triple, as $C$
  and $B$ are not adjacent. By~\ref{p:equiv}, it is an unshielded collider in
  all members or in none.

  If $k \ge 2$, then $\pi$ is a discriminating path for $Q_k$ in every member
  $\gM$: $C$ is not adjacent to $B$, and $Q_1, \dots, Q_{k-1}$ are parents of
  $B$ and colliders on $\pi$, as the edges $C \anyto Q_1$ and $Q_i \bidirected
  Q_{i+1}$ have arrowheads at $Q_1, \dots, Q_k$. By~\ref{p:equiv}, $Q_k$ is a
  collider on $\pi$ in all members or in none.
\end{proof}

The next lemma shortens possibly directed paths, similar to
Lemma~\ref{lem:cpdag:walks}(a) for CPDAGs: after the initial circle edges,
only edges $\to$ and $\circto$ are needed.

\begin{lemma}\label{lem:pag:jump}
  Let $\langle V_0, \dots, V_k\rangle$ be a possibly directed path in $\gP$,
  and let $j$ be the largest index such that $V_{i-1} \circcirc V_i$ for $1 \le
  i \le j$. Then $\gP$ contains a path $V_j \toOrCirctostar V_k$ whose
  vertices are among $V_j, \dots, V_k$. In particular, every arrowhead-minimal
  member contains a directed path $V_j \tostar V_k$ whose vertices are among
  $V_j, \dots, V_k$.
\end{lemma}
\begin{proof}
  We show by induction on $i = j, \dots, k$ that $\gP$ contains a path
  $\rho_i: V_j \toOrCirctostar V_i$ whose vertices are among $V_j, \dots,
  V_i$. Let $\rho_j$ consist of the single vertex $V_j$. Let $j \le i < k$,
  and let $\rho_i$ be as claimed. As the given path is possibly directed, the
  edge between $V_i$ and $V_{i+1}$ is $V_i \to V_{i+1}$, $V_i \circto V_{i+1}$
  or $V_i \circcirc V_{i+1}$.
  \begin{itemize}[leftmargin=*]
  \item In the first two cases, let $\rho_{i+1}$ be $\rho_i$ followed by this
    edge. It is a path, as $V_{i+1}$ is not on $\rho_i$.
  \item Let $V_i \circcirc V_{i+1}$. Then $i > j$ by the choice of $j$, so
    $\rho_i$ has a last edge $U \to V_i$ or $U \circto V_i$, where $U$ is one of
    $V_j, \dots, V_{i-1}$. By~\ref{p:p1}, applied to $U \anyto V_i \circcirc
    V_{i+1}$, $\gP$ contains an edge $U \anyto V_{i+1}$. This edge has no
    arrowhead at $U$: in an arrowhead-minimal member $\gM$ in which $V_i$ has no
    parent in the circle component~\ref{p:minimal}, we have $U \to V_i \to
    V_{i+1}$, so $U \in \An_\gM(V_{i+1})$, and $\gM$ contains $U \to V_{i+1}$
    by~\ref{s:tail}. Hence, $\gP$ contains $U \to V_{i+1}$ or $U \circto
    V_{i+1}$, and we obtain $\rho_{i+1}$ from $\rho_i$ by replacing its last
    edge with this edge.
  \end{itemize}
  The path $\rho_k$ is the claimed path. An arrowhead-minimal member contains
  $A \to B$ for every edge $A \to B$ or $A \circto B$ of $\gP$, so it contains
  $\rho_k$ as a directed path.
\end{proof}

The following two lemmas concern the vertices of $\bS$. The first shows that
$\bS$ is closed under circle edges, which is needed because the members orient
these edges differently.

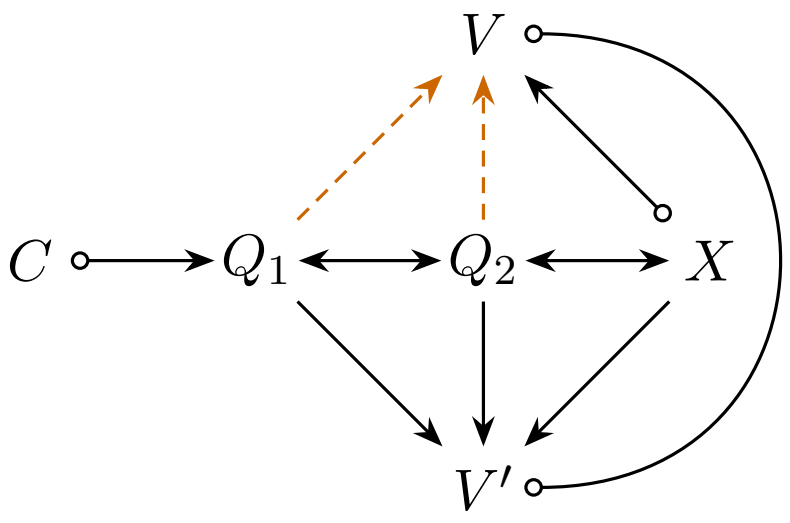
\begin{figure}[t]
  \centering
  \tikzset{
    bid/.style={<->, >={Stealth}, semithick},
    circarc/.style={{Circle[open,length=3.5pt,width=3.5pt]}-{Stealth}, semithick},
    circcirc/.style={{Circle[open,length=3.5pt,width=3.5pt]}-{Circle[open,length=3.5pt,width=3.5pt]}, semithick},
    derived/.style={->, >={Stealth}, semithick, densely dashed, orange!80!black}
  }
  \begin{tikzpicture}[scale=1.0]
    \node[gv] (c) at (0,0) {$C$};
    \node[gv] (q1) at (1.5,0) {$Q_1$};
    \node[gv] (q2) at (3.0,0) {$Q_2$};
    \node[gv] (x) at (4.5,0) {$X$};
    \node[gv] (vp) at (3.0,-1.5) {$V'$};
    \node[gv] (v) at (3.0,1.5) {$V$};
    \draw[circarc] (c) -- (q1); \draw[bid] (q1) -- (q2); \draw[bid] (q2) -- (x);
    \draw[arc] (q1) -- (vp); \draw[arc] (q2) -- (vp); \draw[arc] (x) -- (vp);
    \draw[circcirc] (vp) to[out=0, in=0, looseness=1.9] (v);
    \draw[circarc] (x) -- (v);
    \draw[derived] (q1) -- (v);
    \draw[derived] (q2) -- (v);
  \end{tikzpicture}
  \caption{The situation in the proof of Lemma~\ref{lem:pag:spouses}, for
    $k = 2$. The edge $X \to V'$ is visible because of the path $C \anyto Q_1
    \bidirected Q_2 \bidirected X$, where $Q_1, Q_2$ are parents of $V'$ and
    $C$ is not adjacent to $V'$. As $V \circcirc V'$, Steps~3 and~4 show that
    $C$ is not adjacent to $V$, and that $\gP$ contains $Q_1 \to V$ and $Q_2
    \to V$ (dashed). Then the mark at $X$ on the edge between $X$ and $V$
    cannot be a circle (Lemma~\ref{lem:pag:circle}), and an edge $X \to V$
    would be visible because of the same path.}
  \label{fig:pag:proof}
\end{figure}

\begin{lemma}\label{lem:pag:spouses}
  Let $V \in \bS$, and let $V' \not\in \bX$ be a vertex with $V \circcirc V'$.
  Then $V' \in \bS$.
\end{lemma}
\begin{proof}
  As $V \in \bS$, there is a vertex $X \in \bX$ such that $\gP$ contains $X
  \bidirected V$, $X \circto V$, or an edge $X \to V$ that is not visible. In
  each case, the edge has an arrowhead at $V$, so $\gP$ contains an edge $X
  \anyto V'$ by~\ref{p:p1}, applied to $X \anyto V \circcirc V'$. If this edge
  is $X \bidirected V'$, $X \circto V'$, or an edge $X \to V'$ that is not
  visible, then $V' \in \bS$, as $V' \not\in \bX$. Suppose, for a
  contradiction, that it is a visible edge $X \to V'$
  (Fig.~\ref{fig:pag:proof}). Let $\gM$ be an arrowhead-minimal member in which
  $V'$ has no parent in the circle component~\ref{p:minimal}. Then $\gM$
  contains $X \to V'$, which is an edge of $\gP$, and $V' \to V$.

  \emph{Step 1: The edge between $X$ and $V$ is $X \circto V$ or an edge $X \to
  V$ that is not visible.} In $\gM$, we have $X \to V' \to V$, so $X \in
  \An_\gM(V)$, and $\gM$ contains $X \to V$ by~\ref{s:tail}. Hence, $\gP$ does not
  contain $X \bidirected V$.

  \emph{Step 2: A path that makes $X \to V'$ visible.} As $X \to V'$ is
  visible, there are a vertex $C \neq V'$ that is not adjacent to $V'$ and a
  path $C \anyto Q_1 \bidirected \cdots \bidirected Q_k \bidirected X$ in
  $\gP$, with $k \ge 0$, such that $Q_1, \dots, Q_k$ are parents of $V'$ in
  $\gP$; for $k = 0$, this is an edge $C \anyto X$. The vertex $V$ is not on
  this path: $V \neq C$, as $V$ is adjacent to $V'$; $V \neq Q_i$, as $Q_i \to
  V'$, but $V \circcirc V'$; and $V \neq X$, as $V \not\in \bX$.

  \emph{Step 3: $C$ is not adjacent to $V$.} Suppose it is. The edge between
  $C$ and $V$ has no arrowhead at $V$, as otherwise~\ref{p:p1}, applied to $C
  \anyto V \circcirc V'$, would yield an edge between $C$ and $V'$. So it is $V
  \to C$, $V \circto C$ or $V \circcirc C$ in $\gP$. In each case, $\gM$
  contains $V \to C$. In the first two cases, this holds as $\gM$ is
  arrowhead-minimal. In the last case, $\langle V', V, C\rangle$ is an
  unshielded triple, as $C$ and $V'$ are not adjacent. It is not an unshielded
  collider in any member, as otherwise, by~\ref{p:equiv}, it would be one in
  every member, and $\gP$ would have arrowheads at $V$ on both edges. As $\gM$
  contains $V' \to V$, the edge between $V$ and $C$ thus has a tail at $V$ in
  $\gM$. Now, if $k = 0$, then $X \to V \to C$ in $\gM$, so $X \in \An_\gM(C)$,
  which contradicts the arrowhead at $X$ on the edge between $C$ and $X$, as
  $\gM$ is ancestral. If $k \ge 1$, then $Q_1 \to V' \to V \to C$ in $\gM$, so
  $Q_1 \in \An_\gM(C)$, which contradicts the arrowhead at $Q_1$ on the edge
  between $C$ and $Q_1$.

  \emph{Step 4: $Q_1, \dots, Q_k$ are parents of $V$ in $\gP$.} Let $1 \le i
  \le k$, and assume that $Q_1, \dots, Q_{i-1}$ are parents of $V$ in $\gP$.
  By~\ref{p:p1}, applied to $Q_i \to V' \circcirc V$, the vertex $Q_i$ is
  adjacent to $V$. By Steps~2 and~3, the path $C \anyto Q_1 \bidirectedstar
  Q_i \edge V$ satisfies the conditions of Lemma~\ref{lem:pag:circle}, so the
  mark at $Q_i$ on the edge between $Q_i$ and $V$ is not a circle. In $\gM$, we
  have $Q_i \to V' \to V$, so this mark is a tail in $\gM$ by~\ref{s:tail}.
  Hence, it is a tail in $\gP$, and $\gP$ contains $Q_i \to V$.

  \emph{Step 5: A contradiction.} By Steps~2 to~4, the path of Step~2,
  followed by the edge between $X$ and $V$, satisfies the conditions of
  Lemma~\ref{lem:pag:circle}, so the mark at $X$ on the edge between $X$ and
  $V$ is not a circle. By Step~1, $\gP$ contains an edge $X \to V$ that is not
  visible. However, $C$ is not adjacent to $V$, and $C \anyto Q_1 \bidirected
  \cdots \bidirected Q_k \bidirected X$ is a path whose inner vertices are
  parents of $V$ in $\gP$, so $X \to V$ is visible, a contradiction.
\end{proof}

The second lemma shows that an edge of $\gP$ that is not visible is
invisible in a suitable arrowhead-minimal member, simultaneously for all edges
out of a given vertex.

\begin{lemma}\label{lem:pag:invisible}
  Let $\gP$ contain $A \circto B$ or an edge $A \to B$ that is not visible,
  and let $\gM$ be an arrowhead-minimal member in which $A$ has no parent in the
  circle component~\ref{p:minimal}. Then $\gM$ contains $A \to B$, and this edge
  is invisible in $\gM$. In particular, an edge $A \to B$ of $\gP$ is visible
  if, and only if, it is visible in every member of $[\gP]$.
\end{lemma}
\begin{proof}
  As $\gM$ is arrowhead-minimal, it contains $A \to B$. Suppose, for a
  contradiction, that this edge is visible in $\gM$. Then there are a vertex $C
  \neq B$ that is not adjacent to $B$ and a path $C \toOrBidirected Q_1
  \bidirected \cdots \bidirected Q_k \bidirected A$ in $\gM$, with $k \ge 0$,
  whose inner vertices $Q_1, \dots, Q_k$ are parents of $B$ in $\gM$; for $k =
  0$, this is an edge $C \toOrBidirected A$. Choose $C$ and this path such that
  $k$ is minimal. The vertex $B$ is not on the path, as $B \neq C$, $B \neq A$,
  and $Q_i \to B$.

  \emph{Step 1: All arrowheads on the path are arrowheads of $\gP$.} The
  bidirected edges of $\gM$ are edges of $\gP$, as $\gM$ is arrowhead-minimal.
  Consider the first edge, i.e., the edge between $C$ and $Q_1$, or between
  $C$ and $A$ if $k = 0$, and suppose that its arrowhead at $Q_1$, respectively
  $A$, is not an arrowhead of $\gP$. In an arrowhead-minimal member, such an
  arrowhead is on an edge of the circle component, so $\gP$ contains $C
  \circcirc Q_1$, respectively $C \circcirc A$, and $\gM$ contains $C \to Q_1$,
  respectively $C \to A$. The latter is impossible, as $A$ has no parent in the
  circle component of $\gM$. So $k \ge 1$, and $\gP$ contains $A' \bidirected
  Q_1 \circcirc C$, where $A' := Q_2$ if $k \ge 2$, and $A' := A$ if $k = 1$.
  By~\ref{p:p1}, $\gP$ contains an edge $A' \anyto C$. If this edge had a
  tail at $A'$ in $\gM$, then $A' \to C \to Q_1$ would make $A'$ an ancestor of
  $Q_1$, which contradicts the edge $A' \bidirected Q_1$ of $\gM$, as $\gM$ is
  ancestral. So $\gM$ contains $A' \bidirected C$. But then $C \bidirected Q_2
  \bidirected \cdots \bidirected Q_k \bidirected A$, respectively $C
  \bidirected A$ if $k = 1$, is a shorter path of the same kind, which
  contradicts the minimality of $k$.

  \emph{Step 2: $Q_1, \dots, Q_k$ are parents of $B$ in $\gP$.} Let $1 \le i
  \le k$, and assume that $Q_1, \dots, Q_{i-1}$ are parents of $B$ in $\gP$.
  By Step~1, the path $C \anyto Q_1 \bidirectedstar Q_i \edge B$ satisfies the
  conditions of Lemma~\ref{lem:pag:circle}, so the mark at $Q_i$ on the edge
  between $Q_i$ and $B$ is not a circle. As it is a tail in $\gM$, it is a tail
  in $\gP$, and $\gP$ contains $Q_i \to B$.

  \emph{Step 3: A contradiction.} By Steps~1 and~2, the chosen path, followed
  by the edge between $A$ and $B$, satisfies the conditions of
  Lemma~\ref{lem:pag:circle} in $\gP$, so the mark at $A$ on the edge between
  $A$ and
  $B$ is not a circle. As it is a tail in $\gM$, $\gP$ contains $A \to B$.
  Moreover, by Steps~1 and~2, $C \anyto Q_1 \bidirected \cdots \bidirected Q_k
  \bidirected A$ is a path in $\gP$ whose inner vertices are parents of $B$ in
  $\gP$, and $C$ is not adjacent to $B$. So $A \to B$ is visible in $\gP$,
  which contradicts the assumption.

  For the second statement, recall that a visible edge of $\gP$ is visible in
  every member. Conversely, an edge $A \to B$ of $\gP$ that is not visible is
  invisible in the member $\gM$.
\end{proof}

Now we prove the statements of Theorem~\ref{thm:pag} about the first
condition.

\begin{lemma}\label{lem:pag:gfd1}
  $(\bZ \indep \hat X)_{\gH^-}$ holds if, and only if, \ref{m:1} holds in every
  member of $[\gP]$, i.e., if, and only if, $\bZ$ satisfies GFD(1) in every
  DAG represented by a member of $[\gP]$. In this case, for every $\gM \in
  [\gP]$, no vertex of $\bW \cup \bS \cup \bP$ is an ancestor of a vertex of
  $\bZ$ in $\gM \setminus \bX$; in particular, $\bZ \cap (\bW \cup \bS \cup \bP)
  = \emptyset$.
\end{lemma}
\begin{proof}
  For a member $\gM$, let $\bA_\gM := \Pa_\gM(\bX) \setminus \bX$, and let $\bB_\gM$
  be the set of vertices $V \not\in \bX$ such that $\gM$ contains $X \bidirected
  V$ or an invisible edge $X \to V$ for some $X \in \bX$. In
  $\gM_{\underline{\bX}}$, no edge is out of a vertex of $\bX$, the parents of
  $\bX$ outside of $\bX$ are those in $\gM$, the vertices outside of $\bX$ with a
  bidirected edge to a vertex of $\bX$ are those of $\bB_\gM$, and
  $\gM_{\underline{\bX}} \setminus \bX = \gM \setminus \bX$. By
  Lemma~\ref{lem:pag:local} for $\gK = \gM_{\underline{\bX}}$ and $\bT = \bX$,
  \ref{m:1} holds in $\gM$ if, and only if,
  \begin{itemize}[leftmargin=3.5em]
  \item[(a$_\gM$)] no vertex of $\bZ$ is connected to a vertex of $\bA_\gM$ in $\gM
    \setminus \bX$, and
  \item[(b$_\gM$)] no vertex of $\bB_\gM$ is an ancestor of a vertex of $\bZ$ in
    $\gM \setminus \bX$.
  \end{itemize}
  Likewise, no edge is out of $\hat X$ in $\gH^-$, the parents of $\hat X$ are
  the vertices of $\bW$, the vertices with a bidirected edge to $\hat X$ are
  those of $\bS \setminus \bW$, and $\gH^- \setminus \hat X = \gM_0 \setminus
  \bX$. By Lemma~\ref{lem:pag:local} for $\gK = \gH^-$ and $\bT = \{\hat X\}$,
  $(\bZ \indep \hat X)_{\gH^-}$ holds if, and only if,
  \begin{itemize}[leftmargin=3.5em]
  \item[(a$^-$)] no vertex of $\bZ$ is connected to a vertex of $\bW$ in $\gM_0
    \setminus \bX$, and
  \item[(b$^-$)] no vertex of $\bS \setminus \bW$ is an ancestor of a vertex
    of $\bZ$ in $\gM_0 \setminus \bX$.
  \end{itemize}
  We relate these conditions in four steps.

  \emph{Step 1: For every member $\gM$, we have $\bA_\gM \subseteq \bW$ and $\bB_\gM
  \subseteq \bW \cup \bS$.} Let $V \in \bA_\gM$, with $V \to X$ in $\gM$ for some
  $X \in \bX$. The mark of $\gP$ at $V$ on this edge is a tail or a circle, so
  $\gP$ contains $V \to X$, $V \circto X$ or $V \circcirc X$, and $V \in \bW$.
  Let $V \in \bB_\gM$. If $\gM$ contains $X \bidirected V$, then $\gP$ has an
  arrowhead or a circle at each endpoint of this edge. So $\gP$ contains $V
  \circto X$ or $X \circcirc V$, and $V \in \bW$, or it contains $X
  \bidirected V$ or $X \circto V$, and $V \in \bS$. If $\gM$ contains an
  invisible edge $X \to V$, then $\gP$ contains $X \circcirc V$, and $V \in
  \bW$, or $X \circto V$, and $V \in \bS$, or $X \to V$. In the last case, $X
  \to V$ is not visible in $\gP$, as visible edges of $\gP$ are visible in
  $\gM$, so $V \in \bS$.

  \emph{Step 2: Every vertex of $\bW$ is in $\bA_\gM$ for some member $\gM$, and
  every vertex of $\bS$ is in $\bB_\gM$ for some arrowhead-minimal member $\gM$.}
  Let $V \in \bW$, with an edge $V \to X$, $V \circto X$ or $V \circcirc X$ of
  $\gP$, where $X \in \bX$. Then $V \to X$ is an edge of every member, of
  every arrowhead-minimal member, or of every arrowhead-minimal member in which
  $V$ has no parent in the circle component~\ref{p:minimal}, respectively. Let
  $V \in \bS$, with an edge $X \bidirected V$, an edge $X \circto V$, or an edge
  $X \to V$ of $\gP$ that is not visible, where $X \in \bX$. Let $\gM$ be an
  arrowhead-minimal member in which $X$ has no parent in the circle component.
  Then $\gM$ contains $X \bidirected V$ or, by Lemma~\ref{lem:pag:invisible}, an
  invisible edge $X \to V$, so $V \in \bB_\gM$.

  \emph{Step 3: If (a$^-$) holds, then, for every member $\gM$, (a$_\gM$) holds,
  and no vertex of $\bW \cup \bP$ is an ancestor of a vertex of $\bZ$ in $\gM
  \setminus \bX$.} Let $V \in \bW$ and $Z \in \bZ$. If $V$ and $Z$ were
  connected in $\gM \setminus \bX$, they would be connected in $\gM_0 \setminus
  \bX$ by Lemma~\ref{lem:pag:delete}, which contradicts (a$^-$). As $\bA_\gM
  \subseteq \bW$ by Step~1, (a$_\gM$) holds, and as ancestors are connected, $V
  \not\in \An_{\gM \setminus \bX}(Z)$.

  Now let $V \in \bP$, and let $X = U_0 \circcirc U_1 \circcirc \cdots
  \circcirc U_m = V$ be a shortest proper path $\bX \circcircplus V$. Any two
  non-consecutive vertices of this path are non-adjacent. Indeed, let $U_a$ and
  $U_b$ with $b \ge a + 2$ be adjacent. If the edge between them had an
  arrowhead at $U_b$, then applying~\ref{p:p1} to $U_a \anyto U_b \circcirc
  U_{b-1}$, then to $U_a \anyto U_{b-1} \circcirc U_{b-2}$, and so on, would
  yield an edge $U_a \anyto U_{a+1}$, contradicting $U_a \circcirc U_{a+1}$.
  Symmetrically, the edge has no arrowhead at $U_a$. Hence, it is $U_a
  \circcirc U_b$, as a tail at one endpoint would imply an arrowhead at the
  other, and replacing the subpath between $U_a$ and $U_b$ by this edge would
  yield a shorter proper path $\bX \circcircplus V$. Consequently, $\langle
  U_{i-1}, U_i, U_{i+1}\rangle$ is an unshielded triple for $0 < i < m$. It is
  not an unshielded collider in any member, as otherwise, by~\ref{p:equiv}, it
  would be one in every member, and $\gP$ would have arrowheads at $U_i$.
  Hence, the subpath $\sigma$ from $U_1$ to $U_m$ is a collider-free path in $\gM
  \setminus \bX$. Suppose that $V$ is an ancestor of some $Z \in \bZ$ in $\gM
  \setminus \bX$, via a directed path $\delta: V \tostar Z$. Let $U_a$ be the
  first vertex of $\sigma$ that is on $\delta$; it exists, as $U_m = V$ is on
  $\delta$. Then $\subpath\sigma|U_1-U_a$ followed by $\subpath\delta|U_a-Z$
  is a path, and it is collider-free: the inner vertices of both parts are
  non-colliders, and the edge of $\delta$ at $U_a$, if any, is out of $U_a$.
  So $U_1$ and $Z$ are connected in $\gM \setminus \bX$. As $X \circcirc U_1$,
  we have $U_1 \in \bW$, which contradicts the first part of this step.

  \emph{Step 4: If (a$^-$) and (b$^-$) hold, then, for every member $\gM$, (b$_\gM$)
  holds, and no vertex of $\bS$ is an ancestor of a vertex of $\bZ$ in $\gM
  \setminus \bX$.} Let $V \in \bS$, and suppose that $\gM \setminus \bX$ contains
  a directed path $V = V_0 \to V_1 \to \cdots \to V_k$ with $V_k \in \bZ$. It
  is a possibly directed path in $\gP$. Let $j$ be the largest index such
  that $V_{i-1} \circcirc V_i$ for $1 \le i \le j$. Applying
  Lemma~\ref{lem:pag:spouses} $j$ times shows that $V_j \in \bS$, and by
  Lemma~\ref{lem:pag:jump}, $\gM_0$ contains a directed path from $V_j$ to $V_k$
  whose vertices are among $V_j, \dots, V_k$, so $V_j$ is an ancestor of $V_k$
  in $\gM_0 \setminus \bX$. If $V_j \in \bW$, this contradicts Step~3 for $\gM_0$.
  Otherwise, $V_j \in \bS \setminus \bW$, which contradicts (b$^-$). As $\bB_\gM
  \subseteq \bW \cup \bS$ by Step~1, (b$_\gM$) follows from Step~3 and what we
  have just shown.

  \emph{Conclusion.} If $(\bZ \indep \hat X)_{\gH^-}$, i.e., (a$^-$) and
  (b$^-$) hold, then (a$_\gM$) and (b$_\gM$) hold for every member $\gM$ by Steps~3
  and~4, i.e., \ref{m:1} holds in every member, and no vertex of $\bW \cup \bS
  \cup \bP$ is an ancestor of a vertex of $\bZ$ in $\gM \setminus \bX$. As every
  vertex is an ancestor of itself, $\bZ \cap (\bW \cup \bS \cup \bP) =
  \emptyset$.

  Conversely, suppose that $(\bZ \indep \hat X)_{\gH^-}$ fails. If (a$^-$)
  fails, some $Z \in \bZ$ is connected to some $V \in \bW$ in $\gM_0 \setminus
  \bX$. By Step~2, $V \in \bA_\gM$ for some member $\gM$, and by
  Lemma~\ref{lem:pag:delete}, $Z$ and $V$ are connected in $\gM \setminus \bX$.
  So (a$_\gM$) and \ref{m:1} fail in $\gM$. If (b$^-$) fails, $\gM_0 \setminus \bX$
  contains a directed path $V = V_0 \to \cdots \to V_k$ with $V \in \bS
  \setminus \bW$ and $V_k \in \bZ$. With $j$ as in Step~4, we have $V_j \in
  \bS$, and by Lemma~\ref{lem:pag:jump}, $V_j$ is an ancestor of $V_k$ in $\gM
  \setminus \bX$ for every arrowhead-minimal member $\gM$. By Step~2, $V_j \in
  \bB_\gM$ for some arrowhead-minimal member $\gM$. So (b$_\gM$) and \ref{m:1} fail
  in $\gM$.

  Finally, by Lemma~\ref{lem:mag:m1}, \ref{m:1} holds in a member $\gM$ if, and
  only if, $\bZ$ satisfies GFD(1) in every DAG represented by $\gM$.
\end{proof}

For the second condition, the edges $\hat X \to \bD$ play the role of the
children of $\bX$, as in Lemma~\ref{lem:cpdag:children} for CPDAGs.

\begin{lemma}\label{lem:pag:children}
  For a member $\gM$ of $[\gP]$, let $\gH_\gM := (\gM \setminus \bX) \cup \{\hat X
  \to V \mid V \in \bD\}$. All graphs $\gH_\gM$ with $\gM \in [\gP]$ are Markov
  equivalent MAGs.
\end{lemma}
\begin{proof}
  Let $\gM \in [\gP]$. As no edge is into $\hat X$ in $\gH_\gM$, no directed path
  ends in $\hat X$ except the path consisting of $\hat X$ alone, and no
  directed path between two other vertices contains $\hat X$. Hence,
  $\An_{\gH_\gM}(\hat X) = \{\hat X\}$, and two vertices other than $\hat X$ have
  the same ancestral relation in $\gH_\gM$ as in $\gM \setminus \bX$.

  \emph{$\gH_\gM$ is a MAG.} $\gH_\gM$ is ancestral: $\gM \setminus \bX$ is ancestral by
  Lemma~\ref{lem:pag:sub}, so the edges of $\gM \setminus \bX$ satisfy the
  condition by the above, and an edge $\hat X \to V$ does, as $V \neq \hat X$
  is not an ancestor of $\hat X$. Let $U$ and $W$ be non-adjacent vertices of
  $\gH_\gM$, and suppose that $\pi$ is a path between them on which every inner
  vertex is a collider and an ancestor of $U$ or $W$. The vertex $\hat X$ is
  not an inner vertex of $\pi$, as all its edges are out of it, so it is not a
  collider. If $\hat X$ is not on $\pi$, then $\pi$ is a path in $\gM \setminus
  \bX$, and its inner vertices are ancestors of $U$ or $W$ in $\gM \setminus
  \bX$. As shown in the proof of Lemma~\ref{lem:pag:sub}, this is impossible.
  If $\hat X$ is an endpoint of $\pi$, say $U = \hat X$, then $\pi$ has an
  inner vertex, as $\hat X$ and $W$ are not adjacent. Let $Q$ be the inner
  vertex next to $W$. As $Q$ is a collider, the edge between $Q$ and $W$ has
  an arrowhead at $Q$. As $Q$ is not an ancestor of $\hat X$, it is an
  ancestor of $W$, which contradicts that $\gH_\gM$ is ancestral. By
  Lemma~\ref{lem:pag:sub}, $\gH_\gM$ is a MAG.

  \emph{Markov equivalence.} Let $\gM' \in [\gP]$. We verify the conditions
  of~\ref{p:equiv} for $\gH_\gM$ and $\gH_{\gM'}$.
  \begin{itemize}[leftmargin=*]
  \item Both graphs have the adjacencies of $\gP$ between vertices of $\bO
    \setminus \bX$, and $\hat X$ is adjacent to the vertices of $\bD$.
  \item An unshielded triple without $\hat X$ is an unshielded collider in
    $\gH_\gM$ if, and only if, it is one in $\gM \setminus \bX$, and likewise for
    $\gM'$. By Lemma~\ref{lem:pag:delete}, $\gM \setminus \bX$ and $\gM' \setminus
    \bX$ have the same unshielded colliders. The vertex $\hat X$ is never a
    collider. Consider an unshielded triple $\langle \hat X, V, U\rangle$, so
    $V \in \bD$ and $U \in \bO \setminus (\bX \cup \bD)$. As $\hat X \to V$
    has an arrowhead at $V$, it is an unshielded collider if, and only if, the
    edge between $V$ and $U$ has an arrowhead at $V$. We show that $\gP$ has
    no circle at $V$ on this edge, so this mark is the same in $\gM$ and $\gM'$.
    Let $X \in \bX$ with $X \to V$ or $X \circto V$ in $\gP$, and suppose
    that $\gP$ contains $V \circcirc U$ or $V \circto U$.

    If $V \circcirc U$, then~\ref{p:p1}, applied to $X \anyto V \circcirc U$,
    yields an edge $X \anyto U$, which is $X \bidirected U$, as $U \not\in
    \bD$. In an arrowhead-minimal member in which $V$ has no parent in the
    circle component, we have $X \to V \to U$, so $X \in \An(U)$, which
    contradicts $X \bidirected U$.

    If $V \circto U$ and $X$ is not adjacent to $U$, then
    Lemma~\ref{lem:pag:circle} for the path $X \anyto V \edge U$ shows that
    the mark at $V$ is not a circle, a contradiction. If $X$ is adjacent to
    $U$, then in every arrowhead-minimal member, $X \to V \to U$, so the edge
    between $X$ and $U$ is $X \to U$ by~\ref{s:tail}. Hence, $\gP$ has a tail
    or a circle at $X$ on this edge, and as $U \not\in \bD$, $\gP$ contains
    $X \circcirc U$. Then~\ref{p:p1}, applied to $V \anyto U \circcirc X$,
    yields an arrowhead at $X$ on the edge between $V$ and $X$, which
    contradicts $X \to V$ or $X \circto V$.
  \item Let $u = \langle \theta, Q_1, \dots, Q_k, \beta, \gamma\rangle$ be a
    discriminating path for $\beta$ in both $\gH_\gM$ and $\gH_{\gM'}$. Neither a
    vertex $Q_i$, which is a collider, nor $\gamma$, which has the parent
    $Q_1$, is $\hat X$. If $\beta = \hat X$, then $\beta$ is a non-collider in
    both graphs. If $\hat X$ is not on $u$, then $u$ is a discriminating path
    for $\beta$ in $\gM \setminus \bX$ and in $\gM' \setminus \bX$, as the parents
    of $\gamma$ other than $\hat X$ are the same in $\gH_\gM$ and in $\gM \setminus
    \bX$. By Lemma~\ref{lem:pag:delete} and~\ref{p:equiv}, $\beta$ is a
    collider on $u$ in $\gM \setminus \bX$ if, and only if, it is one in $\gM'
    \setminus \bX$, and $\beta$ has the same edges on $u$ in $\gH_\gM$ as in $\gM
    \setminus \bX$, and in $\gH_{\gM'}$ as in $\gM' \setminus \bX$.

    It remains to consider $\theta = \hat X$. Then $Q_1 \in \bD$, so $\gP$
    contains $X \to Q_1$ or $X \circto Q_1$ for some $X \in \bX$, and $\gamma
    \in \bO \setminus (\bX \cup \bD)$, as $\gamma$ is not adjacent to $\hat
    X$. As $Q_1 \to \gamma$ in $\gM$, $\gP$ contains $Q_1 \to \gamma$, $Q_1
    \circto \gamma$ or $Q_1 \circcirc \gamma$. We show that $X$ is not
    adjacent to $\gamma$. Let $\gM^*$ be an arrowhead-minimal member in which
    $Q_1$ has no parent in the circle component, so that $X \to Q_1 \to
    \gamma$ in $\gM^*$. Suppose that $X$ and $\gamma$ are adjacent. As $\gamma
    \not\in \bD$, $\gP$ contains $X \bidirected \gamma$, $\gamma \to X$,
    $\gamma \circto X$ or $X \circcirc \gamma$. The first contradicts $X \in
    \An_{\gM^*}(\gamma)$, as $\gM^*$ is ancestral. In the second and third case,
    $\gM^*$ contains the directed cycle $X \to Q_1 \to \gamma \to X$. In the
    last case, if $\gP$ contains $Q_1 \to \gamma$ or $Q_1 \circto \gamma$,
    then~\ref{p:p1}, applied to $Q_1 \anyto \gamma \circcirc X$, yields an
    arrowhead at $X$ on the edge between $Q_1$ and $X$, contradicting $X \to
    Q_1$ or $X \circto Q_1$; and if $\gP$ contains $Q_1 \circcirc \gamma$,
    then~\ref{p:p1}, applied to $X \anyto Q_1 \circcirc \gamma$, yields $X
    \anyto \gamma$, contradicting $X \circcirc \gamma$.

    Hence, $u' := \langle X, Q_1, \dots, Q_k, \beta, \gamma\rangle$ is a
    discriminating path for $\beta$ in $\gM$: $X$ is not adjacent to $\gamma$,
    $Q_1$ is a collider on $u'$, as the edge between $X$ and $Q_1$ has an
    arrowhead at $Q_1$ in every member, and the other edge of $u'$ at $Q_1$ is
    the same as on $u$, and $Q_2, \dots, Q_k$ are colliders on $u'$ and all
    $Q_i$ are parents of $\gamma$, as on $u$. Likewise, $u'$ is a
    discriminating path for $\beta$ in $\gM'$. By~\ref{p:equiv}, $\beta$ is a
    collider on $u'$ in $\gM$ if, and only if, it is one in $\gM'$. The edges of
    $u$ at $\beta$ are the edges of $u'$ at $\beta$, so the same holds for $u$
    in $\gH_\gM$ and $\gH_{\gM'}$.
  \end{itemize}
  By~\ref{p:equiv}, $\gH_\gM$ and $\gH_{\gM'}$ are Markov equivalent.
\end{proof}

\begin{proof}[Proof of Theorem~\ref{thm:pag}]
  By Definition~\ref{def:gfd:pag} and Theorem~\ref{thm:mag}, $\bZ$ is a GFD
  set in $\gP$ if, and only if, \ref{m:1} and~\ref{m:2} hold in every member
  of $[\gP]$. By Lemma~\ref{lem:pag:gfd1}, \ref{m:1} holds in every member
  if, and only if, $(\bZ \indep \hat X)_{\gH^-}$, and this lemma also shows the
  second statement of the theorem. Assume $(\bZ \indep \hat X)_{\gH^-}$ from now
  on. It remains to show that \ref{m:2} holds in every member if, and only if,
  $(\hat X \indep \bY \mid \bZ)_{\gH^+}$. We show both directions by
  contraposition.

  First, we note which colliders are ancestors of $\bZ$. Let $\gM$ be a member.
  As no edge of $\gM_{\overline{\bX}}$ is into $\bX$, a directed path from a
  vertex outside of $\bX$ does not reach $\bX$, and $\gM_{\overline{\bX}}
  \setminus \bX = \gM \setminus \bX$. Hence, a vertex $B \not\in \bX$ is in
  $\An_{\gM_{\overline{\bX}}}(\bZ)$ if, and only if, it is in $\An_{\gM \setminus
  \bX}(\bZ)$. Likewise, as no edge is into $\hat X$ in $\gH^+$, and $\gH^+
  \setminus \hat X = \gM_0 \setminus \bX$, a vertex $B \neq \hat X$ is in
  $\An_{\gH^+}(\bZ)$ if, and only if, it is in $\An_{\gM_0 \setminus \bX}(\bZ)$.

  Suppose that \ref{m:2} fails in some member $\gM$, so $\gM_{\overline{\bX}}$
  contains a path from $\bX$ to $\bY$ that is open given $\bZ$. Let $X$ be its
  last vertex in $\bX$, and let $\pi$ be its subpath from $X$, which is open
  given $\bZ$ as well. As no edge is into $X$ in $\gM_{\overline{\bX}}$, $\pi$ is
  a proper path $X \to V \edgestar Y$ with $Y \in \bY$. The edge $X \to V$ of
  $\gM$ is $X \to V$, $X \circto V$ or $X \circcirc V$ in $\gP$.
  \begin{itemize}[leftmargin=*]
  \item If $\gP$ contains $X \to V$ or $X \circto V$, then $V \in \bD$.
    Replacing $X$ by $\hat X$ turns $\pi$ into a path $\hat X \to V \edgestar
    Y$ in the graph $\gH_\gM$ of Lemma~\ref{lem:pag:children}, whose other edges
    are edges of $\gM \setminus \bX$. Its inner vertices have the same edges as
    on $\pi$, so they are colliders, respectively non-colliders, as on $\pi$.
    The non-colliders are not in $\bZ$, and the colliders are in $\An_{\gM
    \setminus \bX}(\bZ) \subseteq \An_{\gH_\gM}(\bZ)$. Hence, $\hat X$ and $Y$ are
    m-connected given $\bZ$ in $\gH_\gM$. By Lemma~\ref{lem:pag:children}, they are
    also m-connected given $\bZ$ in $\gH_{\gM_0}$. As $\bD \subseteq \bK$, the
    graph $\gH^+$ is obtained from $\gH_{\gM_0}$ by adding edges out of $\hat X$, so
    they are m-connected given $\bZ$ in $\gH^+$ by~\ref{s:add}.
  \item If $\gP$ contains $X \circcirc V$, then $V \in \bW \cap \bP$. We show
    that $\pi$ is directed. Otherwise, let $B$ be the collider on $\pi$ that
    is closest to $X$. The subpath $\subpath\pi|X-B$ is collider-free and
    starts with $X \to V$, so it is directed by~\ref{s:directed}. As $\pi$ is
    open, $B \in \An_{\gM \setminus \bX}(\bZ)$, and hence $V \in \An_{\gM
    \setminus \bX}(\bZ)$, which contradicts Lemma~\ref{lem:pag:gfd1}. So $\pi$
    is a directed path $X \to V_0 \to V_1 \to \cdots \to V_k$ with $V_0 = V$
    and $V_k \in \bY$, where $V_0, \dots, V_k \not\in \bX$, as $\pi$ is
    proper, and $V_0, \dots, V_k \not\in \bZ$, as they are non-colliders of
    the open path $\pi$ or in $\bY$. The path $\langle V_0, \dots,
    V_k\rangle$ is possibly directed in $\gP$. Let $j$ be the largest index
    such that $V_{i-1} \circcirc V_i$ for $1 \le i \le j$. Then $X \circcirc V_0
    \circcircstar V_j$ is a proper path $\bX \circcircplus V_j$, so $V_j \in \bP
    \subseteq \bK$. By Lemma~\ref{lem:pag:jump}, $\gM_0$ contains a directed path
    $V_j \tostar V_k$ whose vertices are among $V_j, \dots, V_k$; it is a path
    in $\gM_0 \setminus \bX$ without vertices in $\bZ$. Together with the edge
    $\hat X \to V_j$, $\gH^+$ contains a directed path $\hat X \to V_j \tostar
    V_k$ without vertices in $\bZ$, which is open given $\bZ$.
  \end{itemize}
  In both cases, $(\hat X \indep \bY \mid \bZ)_{\gH^+}$ fails.

  Conversely, suppose that $(\hat X \indep \bY \mid \bZ)_{\gH^+}$ fails, so
  $\gH^+$ contains a path $\rho$ from $\hat X$ to some $Y \in \bY$ that is open
  given $\bZ$. As all edges at $\hat X$ are out of $\hat X$, $\rho$ is a path
  $\hat X \to V \edgestar Y$ with $V \in \bK = \bD \cup \bP$.
  \begin{itemize}[leftmargin=*]
  \item If $V \in \bD$, then $\gP$ contains $X \to V$ or $X \circto V$ for
    some $X \in \bX$, so $\gM_0$ contains $X \to V$. Replacing $\hat X$ by $X$
    turns $\rho$ into a proper path $X \to V \edgestar Y$ in
    $(\gM_0)_{\overline{\bX}}$, as its other edges are edges of $\gM_0 \setminus
    \bX$. Its inner vertices are colliders, respectively non-colliders, as on
    $\rho$. The non-colliders are not in $\bZ$, and the colliders are in
    $\An_{\gM_0 \setminus \bX}(\bZ)$, i.e., in
    $\An_{(\gM_0)_{\overline{\bX}}}(\bZ)$. Hence, this path is open given $\bZ$,
    and \ref{m:2} fails in $\gM_0$.
  \item Otherwise, $V \in \bP$. As in the previous part of the proof, $\rho$
    is directed, as the collider on $\rho$ closest to $\hat X$ would make $V$
    an ancestor of $\bZ$ in $\gM_0 \setminus \bX$, which contradicts
    Lemma~\ref{lem:pag:gfd1}. So $\rho$ is a directed path $\hat X \to V_0 \to
    \cdots \to V_k$ with $V_0 = V$ and $V_k = Y$, and $V_0, \dots, V_k \not\in
    \bZ$. The directed path $\langle V_0, \dots, V_k\rangle$ of $\gM_0
    \setminus \bX$ is possibly directed in $\gP$. Let $j$ be the largest index
    such that $V_{i-1} \circcirc V_i$ for $1 \le i \le j$. As $V_0 \in \bP$,
    there is a proper path $\bX \circcircplus V_0$, and together with $V_0
    \circcircstar V_j$, it forms a walk from $\bX$ to $V_j$ along circle edges
    whose vertices other than the first are not in $\bX$. This walk contains a
    proper path $\bX \circcircplus V_j$, so $V_j \in \bP$. By
    Lemma~\ref{lem:pag:jump}, every arrowhead-minimal member contains a
    directed path $V_j \tostar V_k$ whose vertices are among $V_j, \dots, V_k$,
    and thus outside of $\bX \cup \bZ$.

    Let $X = U_0 \circcirc U_1 \circcirc \cdots \circcirc U_m = V_j$ be a
    shortest proper path $\bX \circcircplus V_j$, and let $\gM_1$ be an
    arrowhead-minimal member in which $X$ has no parent in the circle
    component~\ref{p:minimal}. As shown in Step~3 of the proof of
    Lemma~\ref{lem:pag:gfd1}, for $0 < i < m$, the triple $\langle U_{i-1}, U_i,
    U_{i+1}\rangle$ is unshielded and not an unshielded collider in any
    member. In $\gM_1$, we have $X \to U_1$, and if $U_{i-1} \to U_i$, then
    $U_i \to U_{i+1}$, as $\gM_1$ orients $U_i \circcirc U_{i+1}$ as a directed
    edge and $U_i$ is not a collider on the triple. By induction, $\gM_1$
    contains the directed path $X \to U_1 \to \cdots \to U_m$. Its vertices
    $U_1, \dots, U_m$ are in $\bP$, as the subpaths $X \circcircplus U_i$ are
    proper, so they are not in $\bZ$ by Lemma~\ref{lem:pag:gfd1}. Together
    with the directed path $V_j \tostar V_k$ of $\gM_1$, we obtain a directed
    walk from $X$ to $V_k$ in $\gM_1$, which is a path, as $\gM_1$ has no directed
    cycles. Its vertices other than $X$ are outside of $\bX$, so none of its
    edges is into $\bX$, and it is a path in $(\gM_1)_{\overline{\bX}}$. It has
    no colliders and no vertices in $\bZ$, so it is open given $\bZ$, and
    \ref{m:2} fails in $\gM_1$. \qedhere
  \end{itemize}
\end{proof}

\begin{proof}[Proof of Corollary~\ref{cor:pag:amenable}]
  Suppose that $\bZ$ is a GFD set. By Theorem~\ref{thm:pag}, $(\bZ \indep \hat
  X)_{\gH^-}$ and $(\hat X \indep \bY \mid \bZ)_{\gH^+}$, and by
  Lemma~\ref{lem:pag:gfd1}, no vertex of $\bS \cup \bP$ is an ancestor of a
  vertex of $\bZ$ in $\gM_0 \setminus \bX$. If $\gP$ contains an edge $X \to Y$
  with $X \in \bX$ and $Y \in \bY$, then $Y \in \bD \subseteq \bK$, and the
  edge $\hat X \to Y$ of $\gH^+$ is open given $\bZ$, a contradiction.

  Otherwise, let $\langle X, V_1, \dots, V_k\rangle$, with $X \in \bX$ and $V_k
  \in \bY$, be a proper possibly directed path whose first edge is not a
  visible edge $X \to V_1$, and let $i$ be the largest index such that
  $V_{l-1} \circcirc V_l$ for $1 < l \le i$. By Lemma~\ref{lem:pag:jump},
  applied to $\langle V_1, \dots, V_k\rangle$, $\gM_0$ contains a directed path
  $V_i \tostar V_k$ whose vertices are among $V_1, \dots, V_k$, i.e., outside
  of $\bX$. We show that $V_i \in \bK \cap (\bS \cup \bP)$. If $X \circcirc
  V_1$, then $X \circcirc V_1 \circcircstar V_i$ is a proper path $\bX
  \circcircplus V_i$, so $V_i \in \bP$. Otherwise, the first edge is $X
  \circto V_1$ or an edge $X \to V_1$ that is not visible, so $V_1 \in \bS
  \cap \bD$, and $V_i \in \bS$ by Lemma~\ref{lem:pag:spouses}. Moreover, $V_i
  \in \bD$: if $\gP$ contains $X \to V_l$ or $X \circto V_l$, and $V_l
  \circcirc V_{l+1}$, then~\ref{p:p1} yields an edge $X \anyto V_{l+1}$, and
  in an arrowhead-minimal member in which $V_l$ has no parent in the circle
  component, $X \to V_l \to V_{l+1}$, so this edge is $X \to V_{l+1}$
  by~\ref{s:tail}; hence, $\gP$ contains $X \to V_{l+1}$ or $X \circto
  V_{l+1}$.

  As $V_i \in \bK$, $\gH^+$ contains the directed path $\hat X \to V_i \tostar
  V_k$. If one of its vertices were in $\bZ$, it would be one of the vertices
  other than $\hat X$ and $V_k \in \bY$, and $V_i \in \bS \cup \bP$ would be an
  ancestor of a vertex of $\bZ$ in $\gM_0 \setminus \bX$. Hence, this path is
  open given $\bZ$, which contradicts $(\hat X \indep \bY \mid \bZ)_{\gH^+}$.
\end{proof}

\subsection{Algorithms}

By Lemma~\ref{lem:mag:canonical}, m-separation in the mixed graphs $\gH^-$ and
$\gH^+$, which have no directed cycles, is d-separation in their canonical DAGs
$\canonicaldag(\gH^-)$ and $\canonicaldag(\gH^+)$, for sets of vertices of $\gH^-$,
respectively $\gH^+$. In $\canonicaldag(\gH^+)$, the vertex $\hat X$ has no
parents. Hence, as for CPDAGs, Theorem~\ref{thm:pag} has the same form as
Definition~\ref{def:gfd} for the single treatment $\hat X$: a condition on each
single vertex of $\bZ$, and a d-separation statement in a DAG in which $\hat X$
has no parents. The proofs in Sections~\ref{sec:idea}
and~\ref{sec:algorithms} only use these two properties of GFD(1) and of $\gD =
\gG_{\overline{\bX}}$.

To construct $\gH^-$ and $\gH^+$, we have to decide which edges $X \to V$ of
$\gP$ with $X \in \bX$ and $V \not\in \bX$ are visible. Let $\Ch_\gP(\bX)$
denote the set of vertices $V \not\in \bX$ with an edge $X \to V$ of $\gP$ for
some $X \in \bX$. Lemma~\ref{lem:mag:visible} and its proof carry over to
$\gP$ verbatim, if the parents of $B$, the edges $C \toOrBidirected P$, and
the bidirected edges are replaced by the parents of $B$ in $\gP$, the edges $C
\anyto P$ of $\gP$, and the edges $A \bidirected A'$ of $\gP$, respectively.
Algorithm~\ref{alg:pag:H} summarizes the construction.

\begin{algorithm}[t]
  \DontPrintSemicolon
  \SetKwInOut{Input}{input}\SetKwInOut{Output}{output}
  \Input{A PAG $\gP$ over $\bO$ and a set $\bX \subseteq \bO$.}
  \Output{The mixed graphs $\gH^-$ and $\gH^+$ of Definition~\ref{def:pag:H}.}
  $\gM_0 := \gP$ with every edge $A \circto B$ replaced by $A \to B$, and the
  circle component oriented along a maximum cardinality search\;
  Compute $\bW$ and $\bD$ from the edges at $\bX$, and $\bP$ by a graph search
  that starts at $\bX$, follows edges $\circcirc$, and does not enter $\bX$.\;
  $\bS :=$ the set of vertices $V \not\in \bX$ with $X \bidirected V$ or $X
  \circto V$ for some $X \in \bX$\;
  \ForEach{$B \in \Ch_\gP(\bX)$}{
    Mark the vertices adjacent to $B$.\;
    Determine the good parents of $B$: the parents $Q$ of $B$ in $\gP$ with
    an edge $C \anyto Q$ of $\gP$ from an unmarked vertex $C \neq B$.\;
    Compute the connected components of the graph $\gK_B$ formed by the edges $Q
    \bidirected Q'$ of $\gP$ between parents of $B$ in $\gP$.\;
    \If{for some $X \in \bX$ with $X \to B$, the component of $X$ in $\gK_B$
      contains no good parent}{
      $\bS := \bS \cup \{B\}$
      \tcp*{$X \to B$ is not visible}
    }
  }
  Construct $\gH^-$ and $\gH^+$ from $\gM_0 \setminus \bX$, $\bW$, $\bS$ and $\bK :=
  \bD \cup \bP$ as in Definition~\ref{def:pag:H}.\;
  \Return $\gH^-$, $\gH^+$
  \caption{\textsc{ConstructHPAG}: computing $\gH^-$ and $\gH^+$ in time
    $O(|\Ch_\gP(\bX)| \cdot (n+m))$.}
  \label{alg:pag:H}
\end{algorithm}

\begin{corollary}\label{cor:pag:alg}
  Let $\gP$ be a PAG with $n$ vertices and $m$ edges. After computing $\gH^-$
  and $\gH^+$ with Algorithm~\ref{alg:pag:H} in time $O(|\Ch_\gP(\bX)| \cdot
  (n+m))$, the algorithms for GFD sets of Table~\ref{tab:overview}, run with
  the set $\Zi$ of vertices $V \in \bR \setminus \bY$ with $(V \indep \hat
  X)_{\gH^-}$, and with the DAG $\canonicaldag(\gH^+)$ and the treatment set
  $\{\hat X\}$ in place of $\gG_{\overline{\bX}}$ and $\bX$, solve the
  corresponding problems for GFD sets in $\gP$ with $\bI \subseteq \bR
  \subseteq \bO \setminus \bX$ within the same time bounds.
\end{corollary}
\begin{proof}
  Correctness follows from Theorem~\ref{thm:pag} and
  Lemma~\ref{lem:mag:canonical}, as explained above. The arrowhead-minimal
  member $\gM_0$ is computed in time $O(n+m)$ by a maximum cardinality search
  \citep{tarjan1984simple}, and $\bW$, $\bD$ and $\bP$ in time $O(n+m)$. By
  the analogue of Lemma~\ref{lem:mag:visible} for $\gP$, the loop adds
  exactly the vertices $B$ with an edge $X \to B$ that is not visible to
  $\bS$, and each iteration takes time $O(n+m)$, as in the proof of
  Corollary~\ref{cor:mag:alg}. The graphs $\gH^-$ and $\gH^+$ have $O(n+m)$
  edges, and the sets $\Zi$ are computed by the Bayes-Ball algorithm in
  $\canonicaldag(\gH^-)$ in time $O(n+m)$. The DAG $\canonicaldag(\gH^+)$ has
  $O(n+m)$ vertices and edges. Hence, the bounds $O(n+m)$ remain valid, and
  so do the bounds $O(n(n+m))$, as in the proof of
  Corollary~\ref{cor:mag:alg}.
\end{proof}

\begin{validation}
\paragraph{Validation.} We tested Theorem~\ref{thm:pag} on the PAGs of the
MAGs of random DAGs with $4$ to $7$ observed and $1$ to $5$ latent vertices,
with up to three treatment vertices. For each PAG $\gP$, we enumerated all
members of $[\gP]$ by brute force, and we tested \ref{m:1} and~\ref{m:2} in
each member. For $102{,}702$ candidate sets in $3{,}738$ PAGs, with up to $800$
members each, $27{,}918$ of these sets for $|\bX| > 1$, the theorem agreed
with brute force, both with Zhang's arrowhead-minimal member and with a
randomly chosen arrowhead-minimal member $\gM_0$. In further runs, visibility in
$\gP$ agreed with visibility in every member for all $1{,}351$ tested edges
$X \to V$ (Lemma~\ref{lem:pag:invisible}). With $\Zi$ and $\canonicaldag(\gH^+)$ as in
Corollary~\ref{cor:pag:alg}, the algorithms of Table~\ref{tab:overview} agreed
with brute force on $3{,}553$ instances, $1{,}500$ of which have a GFD set. We
also tested the lemmas of the proof on further random PAGs:
Lemmas~\ref{lem:pag:delete} and~\ref{lem:pag:children} for all $75{,}193$
members of $2{,}181$ PAGs, Lemma~\ref{lem:pag:invisible} for $1{,}224$ edges,
Lemma~\ref{lem:pag:spouses} for $534$ edges $V \circcirc V'$,
Lemma~\ref{lem:pag:jump} for about $1.3$ million directed paths of members,
and the last statement of Lemma~\ref{lem:pag:gfd1} for $26{,}971$ sets. All of
them held. In a separate run with $26{,}592$ sets in $1{,}315$
PAGs, choosing a random member of $[\gP]$ as $\gM_0$, instead of an
arrowhead-minimal one, gave $34$ wrong answers for the second condition, omitting the edges $\bS \bidirected \hat X$
from $\gH^-$ gave $2{,}201$ wrong answers for the first condition, and making
only the vertices of $\bD$ and the vertices $V$ with $X \circcirc V$ children
of $\hat X$, instead of all of $\bK$, gave $106$ wrong answers for the second
condition.
\end{validation}

  \section{Minimal GFD sets are the minimal identifying sets}\label{sec:complete}

The GFD criterion is sufficient, but not necessary, for the front-door
formula~\eqref{eq:fd} to be valid. Recently, \citet{freni2026necessary} gave
a criterion that is both. It first removes, one vertex at a time, mediators
whose removal leaves the formula unchanged, and then checks the two conditions
of Definition~\ref{def:gfd} on the remaining set. In this section, we combine
their result with ours. The GFD criterion turns out to be complete for minimal
sets: the minimal sets for which the front-door formula is valid are exactly
the minimal GFD sets. The same holds for sets of minimum size and for the
existence of a set, and it extends to CPDAGs, MAGs and PAGs with the GFD sets
of Definitions~\ref{def:gfd:cpdag}, \ref{def:gfd:mag}
and~\ref{def:gfd:pag}. Hence, if run with
$\bI = \emptyset$, the algorithms of Table~\ref{tab:overview} and their
extensions in Sections~\ref{sec:cpdag}--\ref{sec:pag} also find minimal and
minimum sets for which the front-door formula is valid, and list all minimal
ones. Table~\ref{tab:identifying} summarizes these results, together with a
test whether the front-door formula is valid for a given set.

Throughout this section, $\bO$ denotes the set of observed variables, and
$\bX, \bY \subseteq \bO$ are disjoint. For a DAG $\gG$, the vertices outside of
$\bO$ are unobserved. Unless stated otherwise, $\bI = \emptyset$. Hence, a GFD
set is minimal if no proper subset of it is a GFD set, and, likewise, an
identifying set is minimal if no proper subset of it is identifying.

\begin{definition}\label{def:identifying}
  Let $\gG$ be a DAG and let $\bZ \subseteq \bO \setminus (\bX \cup \bY)$. The
  set $\bZ$ is \emph{identifying} relative to $(\bX, \bY)$ in $\gG$ if, in
  every causal model with graph $\gG$ whose distribution over $\bO$ is
  strictly positive, the causal effect of $\bX$ on $\bY$ is given by the
  front-door formula~\eqref{eq:fd}. The set $\bZ$ is identifying in a CPDAG
  $\gC$, in a MAG $\gM$, or in a PAG $\gP$, if it is identifying in every member
  of $[\gC]$, in every DAG represented by $\gM$, or in every DAG represented by
  a member of $[\gP]$, respectively.
\end{definition}

\citet{freni2026necessary} state their results for acyclic directed mixed
graphs, which represent a DAG with unobserved vertices by its latent
projection onto $\bO$ \citep{verma1990equivalence}, and use m-separation in
these graphs. As m-separation in the latent projection of $\gG$ is
equivalent to d-separation in $\gG$, we state their results in terms of
$\gG$. Their definition of identifying sets \citep[Definition~2.1]{freni2026necessary}
considers all causal models whose graph has the same latent projection onto
$\bO$ as $\gG$, not only those with graph $\gG$. Both definitions yield the
same identifying sets: if the front-door formula fails in one of these
models, it already fails in a linear Gaussian model with graph $\gG$
\citep[Corollary~4.12]{freni2026necessary}.

\citet{freni2026necessary} remove mediators by two rules. Let $\gG$ be a DAG,
$\bM \subseteq \bO \setminus (\bX \cup \bY)$, and $Z_0 \in \bM$. \emph{Rule~A}
removes $Z_0$ from $\bM$ if $(Z_0 \indep \bY \mid \bX \cup (\bM \setminus
\{Z_0\}))_\gG$, and \emph{rule~B} removes $Z_0$ from $\bM$ if $(\bX \indep
Z_0 \mid \bM \setminus \{Z_0\})_\gG$. A \emph{reduction} of $\bZ$ in $\gG$ is
a sequence $\bZ = \bZ^{(0)} \supsetneq \bZ^{(1)} \supsetneq \dots \supsetneq
\bZ^{(k)}$ with $k \ge 0$ such that each $\bZ^{(i)}$ arises from
$\bZ^{(i-1)}$ by removing one vertex by rule~A or rule~B, and such that
neither rule removes a vertex from $\bZ^{(k)}$. Reductions exist, since
removals must stop, but the last set may depend on the order of the
removals. In the DAG $X \to Z_1 \to Z_2 \to Y$, for instance, rule~A removes
$Z_1$ and rule~B removes $Z_2$ from $\{Z_1, Z_2\}$, but then neither rule
removes the remaining vertex.

\begin{theorem}[\citet{freni2026necessary}]\label{thm:fhw}
  Let $\gG$ be a DAG, let $\bZ \subseteq \bO \setminus (\bX \cup \bY)$, and
  let $\bZ^{(0)} \supsetneq \dots \supsetneq \bZ^{(k)}$ be a reduction of $\bZ$
  in $\gG$. Then $\bZ$ is identifying relative to $(\bX, \bY)$ in $\gG$ if,
  and only if, $\bZ^{(k)}$ is a GFD set relative to $(\bX, \bY)$ in $\gG$.
  Every GFD set $\bZ \subseteq \bO$ is identifying.
\end{theorem}
\begin{proof}
  Let $\Pi(\gG, \bO)$ be the latent projection of $\gG$ onto $\bO$, i.e., the
  mixed graph over $\bO$ that contains an edge $A \to B$ if $\gG$ contains a
  directed path from $A$ to $B$ whose inner vertices are not in $\bO$, and an
  edge $A \bidirected B$ if $\gG$ contains a path between $A$ and $B$ without
  colliders whose inner vertices are not in $\bO$ and whose first and last
  edges point to $A$ and to $B$, respectively \citep{verma1990equivalence}. By
  Lemma~A.2 of \citet{freni2026necessary}, a d-separation statement among
  subsets of $\bO$ holds in $\gG$, $\gG_{\overline{\bX}}$, or
  $\gG_{\underline{\bX}}$ if, and only if, the corresponding m-separation
  statement holds in $\Pi(\gG, \bO)$, $\Pi(\gG, \bO)_{\overline{\bX}}$, or
  $\Pi(\gG, \bO)_{\underline{\bX}}$, respectively. Hence, rules~A and~B and
  the reductions are the same for $\gG$ and for $\Pi(\gG, \bO)$, and the GFD
  sets in $\gG$ are the sets that satisfy their Definition~3.2 for $\Pi(\gG,
  \bO)$. Moreover, $\bZ$ is identifying in $\gG$ if, and only if, the
  front-door formula with $\bZ$ is identifying for $\Pi(\gG, \bO)$ in the
  sense of their Definition~2.1: every causal model with graph $\gG$ is one of
  the causal models considered there, and, conversely, if the formula is not
  identifying for $\Pi(\gG, \bO)$, it fails in a linear Gaussian model with
  graph $\gG$ by their Corollary~4.12. Thus, the first statement of the
  theorem is their Corollary~4.11, and the second one is their Theorem~3.5.
\end{proof}

\begin{example}\label{ex:fhw}
  Let $\gG$ consist of the edges $X \to Z_1 \to Y$ and $X \gets U \to Z_2$,
  where $U$ is unobserved \citep[Example~3.6]{freni2026necessary}. The set
  $\{Z_1, Z_2\}$ violates GFD(1), because of the path $X \gets U \to Z_2$.
  Rule~A removes $Z_2$ from $\{Z_1, Z_2\}$, as $(Z_2 \indep Y \mid \{X,
  Z_1\})_\gG$, and neither rule removes $Z_1$ from $\{Z_1\}$, as $Z_1$ is
  adjacent to $X$ and to $Y$. As $\{Z_1\}$ is a GFD set, $\{Z_1, Z_2\}$ is
  identifying by Theorem~\ref{thm:fhw}.
\end{example}

The rules are d-separation statements in $\gG$ itself, without removing any
edges. Hence, unlike GFD(1) and GFD(2), they do not depend on the orientation
of edges at $\bX$, and reductions are the same in all members of a class.
Let $\gfam$ be a nonempty set of DAGs that contain the vertices of $\bO$ and
have the same d-separations among $\bO$, i.e., for pairwise disjoint $\bA,
\bB, \bC \subseteq \bO$, $(\bA \indep \bB \mid \bC)$ holds either in every
DAG of $\gfam$ or in none of them. This is the case if
\begin{enumerate}[label=(\roman*)]
\item\label{fam:dag} $\gfam = \{\gG\}$ for a DAG $\gG$;
\item\label{fam:cpdag} $\gfam = [\gC]$ for a CPDAG $\gC$, as the members of
  $[\gC]$ are Markov equivalent;
\item\label{fam:mag} $\gfam$ is the set of DAGs represented by a MAG $\gM$, as
  d-separation among $\bO$ in such a DAG is m-separation in $\gM$
  \citep{richardson2002ancestral}; or
\item\label{fam:pag} $\gfam$ is the set of DAGs represented by the members of
  $[\gP]$ for a PAG $\gP$, as these members are Markov equivalent.
\end{enumerate}
We call a set \emph{identifying in $\gfam$}, or a \emph{GFD set in $\gfam$},
if it is identifying, or a GFD set, in every DAG of $\gfam$. In
cases~\ref{fam:dag}--\ref{fam:pag}, these are the identifying sets of
Definition~\ref{def:identifying} and the GFD sets of
Definitions~\ref{def:gfd}, \ref{def:gfd:cpdag}, \ref{def:gfd:mag}
and~\ref{def:gfd:pag}, respectively, in the DAG, CPDAG, MAG or PAG.
The criterion of \citet{freni2026necessary} refers to a single latent
projection. Hence, it does not apply directly to a CPDAG, whose members
differ in the orientation of the edges at $\bX$, or to a MAG or a PAG, which
does not determine the latent projection: an invisible edge $X \to W$ of a
MAG, for instance, may or may not hide a latent common cause of $X$ and $W$.
Reductions, however, only use separations among $\bO$.

\begin{lemma}\label{lem:reduction:class}
  Let $\bZ \subseteq \bO \setminus (\bX \cup \bY)$, and let $\bZ^{(0)}
  \supsetneq \dots \supsetneq \bZ^{(k)}$ be a reduction of $\bZ$ in some DAG
  of $\gfam$. Then it is a reduction of $\bZ$ in every DAG of $\gfam$, and
  $\bZ$ is identifying in $\gfam$ if, and only if, $\bZ^{(k)}$ is a GFD set in
  $\gfam$. Every GFD set in $\gfam$ is identifying in $\gfam$.
\end{lemma}
\begin{proof}
  Whether rule~A or rule~B removes a vertex from a set is decided by a
  d-separation statement among subsets of $\bO$, which holds in every DAG of
  $\gfam$ or in none of them. Hence, the sequence is a reduction of $\bZ$ in
  every DAG of $\gfam$. Theorem~\ref{thm:fhw}, applied to each DAG of
  $\gfam$, gives the remaining claims.
\end{proof}

\begin{theorem}\label{thm:complete}
  Let $\gfam$ be as above, e.g., given by a DAG, a CPDAG, a MAG or a PAG as
  in~\ref{fam:dag}--\ref{fam:pag}, and let $\bR \subseteq \bO \setminus (\bX
  \cup \bY)$. Then:
  \begin{enumerate}[label=(\alph*)]
  \item\label{complete:minimal} A set $\bZ \subseteq \bR$ is a minimal
    identifying set in $\gfam$ if, and only if, it is a minimal GFD set in
    $\gfam$.
  \item\label{complete:minimum} The identifying sets $\bZ \subseteq \bR$ in
    $\gfam$ of minimum size are exactly the GFD sets $\bZ \subseteq \bR$ in
    $\gfam$ of minimum size.
  \item\label{complete:exists} Some $\bZ \subseteq \bR$ is identifying in
    $\gfam$ if, and only if, some $\bZ \subseteq \bR$ is a GFD set in $\gfam$.
  \end{enumerate}
\end{theorem}
\begin{proof}
  Let $\mathcal{A}$ and $\mathcal{B}$ be the families of the subsets of $\bR$
  that are GFD sets in $\gfam$ and that are identifying in $\gfam$,
  respectively. By Lemma~\ref{lem:reduction:class}, $\mathcal{A} \subseteq
  \mathcal{B}$. Moreover, for every $\bZ \in \mathcal{B}$, there is a set
  $\bZ' \in \mathcal{A}$ with $\bZ' \subseteq \bZ$, namely the last set of
  any reduction of $\bZ$ in a DAG of $\gfam$. Claim~\ref{complete:exists}
  follows directly.

  \ref{complete:minimal}: Let $\bZ$ be minimal in $\mathcal{B}$,
  and let $\bZ' \in \mathcal{A}$ with $\bZ' \subseteq \bZ$. As $\bZ' \in
  \mathcal{B}$, the minimality of $\bZ$ gives $\bZ' = \bZ$. Hence, $\bZ \in
  \mathcal{A}$, and $\bZ$ is minimal in $\mathcal{A}$, since
  $\mathcal{A} \subseteq \mathcal{B}$. Conversely, let $\bZ$ be
  minimal in $\mathcal{A}$. Then $\bZ \in \mathcal{B}$. Suppose
  that some $\bZ'' \subsetneq \bZ$ is in $\mathcal{B}$. Then there is a set
  $\bZ' \in \mathcal{A}$ with $\bZ' \subseteq \bZ'' \subsetneq \bZ$, which
  contradicts the minimality of $\bZ$ in $\mathcal{A}$.

  \ref{complete:minimum}: If $\mathcal{B} = \emptyset$, then $\mathcal{A} =
  \emptyset$, and there is nothing to show. Otherwise, let $s$ be the
  minimum size of a set in $\mathcal{B}$. For every $\bZ \in \mathcal{B}$ of
  size $s$, there is a set $\bZ' \in \mathcal{A}$ with $\bZ' \subseteq \bZ$.
  As $\bZ' \in \mathcal{B}$, its size is at least $s$, so $\bZ' = \bZ$.
  Hence, every set in $\mathcal{B}$ of size $s$ is in $\mathcal{A}$. As
  $\mathcal{A} \subseteq \mathcal{B}$, $s$ is also the minimum size of a set
  in $\mathcal{A}$, and every set in $\mathcal{A}$ of size $s$ is in
  $\mathcal{B}$.
\end{proof}

Thus, a minimal identifying set always satisfies GFD(1), although GFD(1) is
not necessary for a set to be identifying (Example~\ref{ex:fhw}). This relies
on the formalization of Definition~\ref{def:gfd}: in the DAG $X_1 \gets X_2
\to Z \to Y$ with $\bX = \{X_1, X_2\}$, the set $\{Z\}$ is a minimal GFD set,
hence a minimal identifying set, but the back-door path $X_1 \gets X_2 \to Z$
violates condition~(i) of \citet{wu2026generalization} if read literally
\citep[Example~B.3]{freni2026necessary}.

\begin{corollary}\label{cor:complete}
  Let $\gK$ be a DAG, a CPDAG, a MAG or a PAG, and let $\bR \subseteq \bO
  \setminus (\bX \cup \bY)$. Run with $\bI = \emptyset$, and for CPDAGs, MAGs
  and PAGs as in Corollaries~\ref{cor:cpdag}, \ref{cor:mag:alg}
  and~\ref{cor:pag:alg}, \textsc{FindGFD}, \textsc{MinimalGFD} and
  \textsc{MinimumGFD} return a set $\bZ \subseteq \bR$ that is identifying in
  $\gK$, that is a minimal identifying set, or that is an
  identifying set of minimum size, respectively, if some $\bZ \subseteq \bR$
  is identifying in $\gK$, and $\bot$ otherwise. \textsc{ListMinimalGFD} lists
  all minimal identifying sets $\bZ \subseteq \bR$, and
  \textsc{TestMinimalGFD} decides whether a given set is a minimal
  identifying set. All of them stay within the time bounds of
  Table~\ref{tab:overview} and of these corollaries
  (Table~\ref{tab:identifying}).
\end{corollary}
\begin{proof}
  The statements follow from Theorem~\ref{thm:complete} and from
  Theorems~\ref{thm:find}, \ref{thm:minimal}, \ref{thm:minimum}
  and~\ref{thm:listminimal}, Corollary~\ref{cor:testminimal}, and
  Corollaries~\ref{cor:cpdag}, \ref{cor:mag:alg} and~\ref{cor:pag:alg}. Note
  that whether $\bZ$ is minimal does not depend on $\bR$.
\end{proof}

\begin{table}[t]
  \centering
  \caption{Algorithms for identifying sets in DAGs, CPDAGs, MAGs and PAGs. For
    the runtime, $n$ and $m$ are the numbers of vertices and edges of the input
    graph. For MAGs and PAGs, the construction of $\gH$, or of $\gH^-$ and
    $\gH^+$, takes additional time $O(|\Ch(\bX)| \cdot (n+m))$.}
  \label{tab:identifying}
  \small
  \begin{tabular}{@{}l >{\raggedright\arraybackslash}p{5.4cm} l l@{}}
    \toprule
    Name & Task & Result & Runtime \\
    \midrule
    \multicolumn{4}{@{}l}{\emph{Verification}: for given $\bX$, $\bY$, and $\bZ$, decide whether} \\
    \textsc{TestIS} & $\bZ$ is identifying relative to $(\bX, \bY)$
      & Alg.~\ref{alg:testis}, Lem.~\ref{lem:testis} & $O((|\bZ|+1)(n+m))$ \\
    \textsc{TestMinimalGFD} & $\bZ$ is a minimal identifying set
      & Cor.~\ref{cor:complete} & $O(n+m)$ \\
    \midrule
    \multicolumn{4}{@{}l}{\emph{Construction}: for given $\bX$, $\bY$, and $\bR$, output} \\
    \textsc{FindGFD} & an identifying set $\bZ \subseteq \bR$, or $\bot$
      & Cor.~\ref{cor:complete} & $O(n+m)$ \\
    \textsc{MinimalGFD} & a minimal identifying set $\bZ \subseteq \bR$, or $\bot$
      & Cor.~\ref{cor:complete} & $O(n+m)$ \\
    \textsc{MinimumGFD} & an identifying set $\bZ \subseteq \bR$ of minimum size, or $\bot$
      & Cor.~\ref{cor:complete} & $O(n(n+m))$ \\
    \midrule
    \multicolumn{4}{@{}l}{\emph{Enumeration}: for given $\bX$, $\bY$, and $\bR$, list all} \\
    \textsc{ListMinimalGFD} & minimal identifying sets $\bZ \subseteq \bR$
      & Cor.~\ref{cor:complete} & $O(n(n+m))$ delay \\
    \bottomrule
  \end{tabular}
\end{table}

A set that is not a GFD set may still be identifying
(Example~\ref{ex:fhw}). Algorithm~\ref{alg:testis} therefore first computes
a reduction in a single DAG $\gG'$ with the same d-separations among $\bO$ as
the DAGs of $\gfam$, and then tests whether its last set is a GFD set.

\begin{algorithm}[t]
  \DontPrintSemicolon
  \SetKwInOut{Input}{input}\SetKwInOut{Output}{output}
  \Input{A DAG, CPDAG, MAG or PAG $\gK$ and pairwise disjoint sets $\bX$, $\bY$, $\bZ \subseteq \bO$.}
  \Output{Whether $\bZ$ is identifying relative to $(\bX, \bY)$ in $\gK$.}
  Construct the DAG $\gG'$: $\gK$ itself for a DAG, a member $\gG_0 \in [\gK]$ for a
  CPDAG, $\canonicaldag(\gK)$ for a MAG, and $\canonicaldag(\gM_0)$ for an
  arrowhead-minimal member $\gM_0 \in [\gK]$ for a PAG.\;
  $\bM := \bZ$\;
  \While{rule~A or rule~B removes a vertex $Z_0$ from $\bM$ in $\gG'$}{
    $\bM := \bM \setminus \{Z_0\}$\;
  }
  \Return whether $\bM$ is a GFD set relative to $(\bX, \bY)$ in $\gK$ (\textsc{TestGFD})\;
  \caption{\textsc{TestIS}: testing whether a set is identifying.}
  \label{alg:testis}
\end{algorithm}

\begin{lemma}\label{lem:testis}
  Let $\gK$ be a DAG, a CPDAG, a MAG or a PAG with $n$ vertices and $m$
  edges, and let $\bZ \subseteq \bO \setminus (\bX \cup \bY)$.
  Algorithm~\ref{alg:testis} decides whether $\bZ$ is identifying relative to
  $(\bX, \bY)$ in $\gK$ in time $O((|\bZ|+1)(n+m))$. For a MAG or a PAG,
  \textsc{TestGFD} needs the graph $\gH$, or the graphs $\gH^-$ and $\gH^+$,
  whose construction takes additional time $O(|\Ch_\gK(\bX)| \cdot (n+m))$.
\end{lemma}
\begin{proof}
  Let $\gfam$ be given by $\gK$ as in~\ref{fam:dag}--\ref{fam:pag}. The DAG
  $\gG'$ has the same d-separations among $\bO$ as the DAGs of $\gfam$. For a
  DAG and a CPDAG, this is clear. For a MAG, d-separation among $\bO$ in
  $\canonicaldag(\gK)$ is m-separation in $\gK$
  (Lemma~\ref{lem:mag:canonical}), and so is d-separation among $\bO$ in the
  DAGs represented by $\gK$. For a PAG, the same holds for $\gM_0$, which is
  Markov equivalent to all members of $[\gK]$. Hence, the loop computes a
  reduction of $\bZ$ in $\gG'$, which is a reduction of $\bZ$ in every DAG
  of $\gfam$ by Lemma~\ref{lem:reduction:class}, and $\bZ$ is identifying in
  $\gK$ if, and only if, the last set $\bM$ is a GFD set in $\gK$.

  The DAG $\gG'$ has $O(n+m)$ vertices and edges and is constructed in time
  $O(n+m)$ (see the proofs of Corollaries~\ref{cor:cpdag}
  and~\ref{cor:pag:alg}). The loop condition is evaluated at most $|\bZ|+1$
  times. Each time, two graph searches in $\gG'$, from $\bY$ given $\bX \cup
  \bM$ and from $\bX$ given $\bM$, find all vertices that rule~A and rule~B,
  respectively, remove from $\bM$ \citep[Proposition~G.6]{freni2026necessary},
  in time $O(n+m)$. Finally, \textsc{TestGFD} takes time $O(n+m)$ by
  Corollary~\ref{cor:test} and Corollaries~\ref{cor:cpdag},
  \ref{cor:mag:alg} and~\ref{cor:pag:alg}, after the construction of $\gH$,
  or of $\gH^-$ and $\gH^+$, for a MAG or a PAG.
\end{proof}

Theorem~\ref{thm:complete} does not extend to sets $\bZ$ with a constraint
$\bI \subseteq \bZ$ for $\bI \neq \emptyset$. In Example~\ref{ex:fhw} with
$\bI = \{Z_2\}$ and $\bR = \{Z_1, Z_2\}$, no GFD set contains $\bI$, as
$Z_2$ violates GFD(1). Yet, $\{Z_1, Z_2\}$ is identifying, and it is the only
identifying set that contains $\bI$, since rule~A removes $Z_2$ from $\{Z_2\}$ and $\emptyset$ is
not a GFD set. Hence, for $\bI \neq \emptyset$, our algorithms find and list
the (minimal, minimum) GFD sets containing $\bI$, which may differ from the
(minimal, minimum) identifying sets containing $\bI$. Likewise,
\textsc{ListGFD} lists all GFD sets, but not all identifying sets, such as
$\{Z_1, Z_2\}$ in Example~\ref{ex:fhw}.

\begin{validation}
\paragraph{Validation.} We compared Theorem~\ref{thm:complete},
Corollary~\ref{cor:complete} and Lemma~\ref{lem:testis} with brute force over
all subsets of $\bR$, where
a set was identifying if the last set of a reduction was a GFD set in every
DAG of $\gfam$. For DAGs, we used $43{,}660$ random DAGs with $4$ to $8$
observed and up to $4$ unobserved vertices and one or two treatment and
outcome vertices; most of them contain an unobserved common cause of a
treatment and an outcome, and a directed path between them through an
observed mediator. For all $869{,}404$ sets, \textsc{TestIS}, with a fixed
and with a random order of removals, agreed with the non-iterative criterion
of \citet[Definition~4.7]{freni2026necessary}. In $16{,}818$ instances, the
empty set was not identifying, but some subset of $\bR$ was; $918$ of them
had at least two minimal identifying sets, and $757$ had an identifying set
that is not a GFD set ($4{,}506$ such sets in total). In all instances, the
minimal and the minimum identifying sets were exactly the minimal and the
minimum GFD sets, and existence and minimum size also agreed within a random
subset of $\bR$. \textsc{ListMinimalGFD} listed exactly the minimal
identifying sets, and \textsc{MinimalGFD}, \textsc{MinimumGFD} and
\textsc{FindGFD} returned a minimal identifying set, an identifying set of
minimum size, and an identifying set whenever one existed. With a random
singleton $\bI$, the minimal identifying sets and the minimal GFD sets
containing $\bI$ differed in $225$ instances. For CPDAGs, we used $7{,}656$
classes of random DAGs with $5$ to $8$ vertices, with $51{,}532$ members and
$201{,}612$ sets in total; $177$ classes had an identifying set but not
$\emptyset$, $42$ had at least two minimal identifying sets, and $40$ had an
identifying set that is not a GFD set. For MAGs, we used $14{,}367$ MAGs of
random DAGs with $4$ to $7$ observed vertices, with $241{,}420$ sets. For each
MAG $\gM$, we took the DAG it was generated from, $\canonicaldag(\gM)$, and
$\canonicaldag(\gM)$ with a latent common cause added to a single invisible
edge if the result is still represented by $\gM$, $84{,}625$ DAGs in total. A
set was a GFD set in all of them if, and only if, it satisfies~\ref{m:1}
and~\ref{m:2}. Of these MAGs, $3{,}607$ had an identifying set but not
$\emptyset$, $614$ had at least two minimal identifying sets, and $236$ had
an identifying set that is not a GFD set. For PAGs, we used the union of
these sets of DAGs over all members, for $5{,}943$ PAGs with $2$ to $60$
members, from random DAGs with $4$ to $7$ observed vertices, with $114{,}384$ members, $388{,}797$ DAGs and $84{,}418$ sets in total;
$1{,}093$ PAGs had an identifying set but not $\emptyset$, and $463$
had an identifying set that is not a GFD set. In all classes, the reductions
were identical in all DAGs of $\gfam$, and the minimal and the minimum
identifying sets were exactly the minimal and the minimum GFD sets. For
CPDAGs and MAGs, \textsc{ListMinimalGFD} and \textsc{MinimumGFD} agreed with
brute force as well. In further runs on $940$ CPDAGs, $3{,}000$ MAGs and
$1{,}287$ PAGs, \textsc{TestIS}, which uses a single DAG and the tests of
Corollaries~\ref{cor:cpdag}, \ref{cor:mag:alg} and~\ref{cor:pag:alg}, agreed
with brute force over all DAGs of $\gfam$ for all $103{,}576$ sets.
\end{validation}

\begin{validation}
\section{Validation}\label{sec:validation}

We implemented all algorithms in Python; the implementation is part of the
supplementary material. For $10{,}500$ random DAGs with up to $10$ vertices,
one to three treatment and one or two outcome variables, and random
constraints $\bI$, $\bR$, we compared all algorithms with brute force over all
(about $200{,}000$) subsets of $\bR$. The test of Corollary~\ref{cor:test}, the sets returned by
Algorithms~\ref{alg:find}--\ref{alg:minimum}, and the enumeration of
Corollary~\ref{cor:enum} agreed with brute force in all cases. Here, GFD(2) was checked independently by explicit enumeration of
proper front-door paths $\bX \to \edgestar \bY$ in $\gG_{\overline{\bX}}$. On further
random instances, Algorithm~\ref{alg:listminimal} listed exactly the
minimal GFD sets determined by brute force, without
duplicates. These are $13{,}600$ instances, including $3{,}000$ layered DAGs
with up to $12$ minimal GFD sets each. Algorithm~\ref{alg:listminsep} was
also tested on its own on $6{,}600$ random undirected graphs with up to $13$
vertices and up to $18$ minimal separators. In the same experiments, all of more than $32{,}000$ sets
satisfying Pearl's criterion were GFD sets (Proposition~\ref{prop:pearl}),
whereas about $10\%$ of the $35{,}000$ GFD sets did not satisfy Pearl's
criterion.

To support the formalization in Definition~\ref{def:gfd}, we evaluated both
sides of~\eqref{eq:fd} exactly. We used random binary models with
strictly positive conditional distributions on random DAGs with up to $8$
vertices, some of them unobserved. For more than $4{,}600$ GFD sets, more
than $850$ of which do not satisfy Pearl's criterion, both sides agreed up to
numerical precision ($< 10^{-15}$). This includes all $77$ sets we found in targeted
experiments that satisfy GFD(2) but not the literal reading of (ii). They
all satisfy Pearl's criterion, as in Example~\ref{ex:literal}. Conversely,
in all $400$ tested sets that satisfy GFD(1) but violate GFD(2), the two
sides differed.
\end{validation}

\section{Discussion}

With the formalization of Definition~\ref{def:gfd}, the generalized
front-door criterion consists of a per-variable condition, GFD(1), and a
d-separation statement in $\gG_{\overline{\bX}}$, GFD(2). Consequently,
finding, testing, minimal sets, minimum sets, and enumeration reduce to
well-understood d-separator problems. 
They are
solvable within the time bounds known for covariate adjustment, and within
the bounds known for Pearl's criterion, or even faster. At the same time, the
criterion is never less applicable than Pearl's.

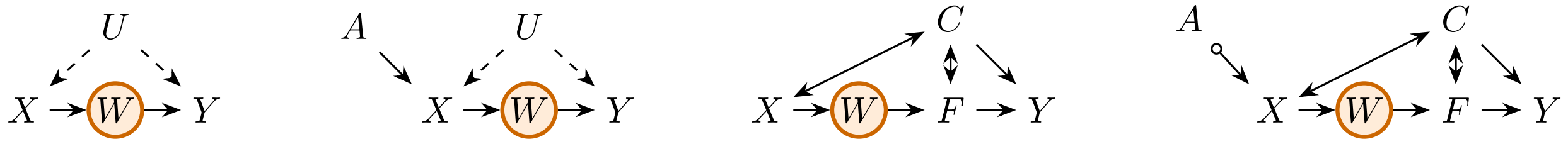
\begin{figure}[t]
  \centering
  \tikzset{bid/.style={<->, >={Stealth}, semithick}}
  \begin{tikzpicture}[scale=0.8]
    \node[gv] (x) at (0,0) {$X$};
    \node[sepv] (w) at (1.2,0) {$W$};
    \node[gv] (y) at (2.4,0) {$Y$};
    \node[gv] (u) at (1.2,1.1) {$U$};
    \draw[arc] (x) -- (w); \draw[arc] (w) -- (y);
    \draw[uarc] (u) -- (x); \draw[uarc] (u) -- (y);
    \node at (1.2,-0.75) {(a) DAG};
  \end{tikzpicture}
  \hfill
  \begin{tikzpicture}[scale=0.8]
    \node[gv] (a) at (-1.1,1.1) {$A$};
    \node[gv] (x) at (0,0) {$X$};
    \node[sepv] (w) at (1.2,0) {$W$};
    \node[gv] (y) at (2.4,0) {$Y$};
    \node[gv] (u) at (1.2,1.1) {$U$};
    \draw[arc] (a) -- (x);
    \draw[arc] (x) -- (w); \draw[arc] (w) -- (y);
    \draw[uarc] (u) -- (x); \draw[uarc] (u) -- (y);
    \node at (0.65,-0.75) {(b) CPDAG};
  \end{tikzpicture}
  \hfill
  \begin{tikzpicture}[scale=0.8]
    \node[gv] (x) at (0,0) {$X$};
    \node[sepv] (w) at (1.2,0) {$W$};
    \node[gv] (f) at (2.4,0) {$F$};
    \node[gv] (y) at (3.6,0) {$Y$};
    \node[gv] (c) at (2.4,1.2) {$C$};
    \draw[arc] (x) -- (w); \draw[arc] (w) -- (f); \draw[arc] (f) -- (y);
    \draw[bid] (x) -- (c); \draw[bid] (c) -- (f); \draw[arc] (c) -- (y);
    \node at (1.8,-0.75) {(c) MAG};
  \end{tikzpicture}
  \hfill
  \begin{tikzpicture}[scale=0.8]
    \tikzset{circarc/.style={{Circle[open,length=3.5pt,width=3.5pt]}-{Stealth}, semithick}}
    \node[gv] (a) at (-1.1,1.2) {$A$};
    \node[gv] (x) at (0,0) {$X$};
    \node[sepv] (w) at (1.2,0) {$W$};
    \node[gv] (f) at (2.4,0) {$F$};
    \node[gv] (y) at (3.6,0) {$Y$};
    \node[gv] (c) at (2.4,1.2) {$C$};
    \draw[circarc] (a) -- (x);
    \draw[arc] (x) -- (w); \draw[arc] (w) -- (f); \draw[arc] (f) -- (y);
    \draw[bid] (x) -- (c); \draw[bid] (c) -- (f); \draw[arc] (c) -- (y);
    \node at (1.25,-0.75) {(d) PAG};
  \end{tikzpicture}
  \caption{Graphs in which no covariate adjustment set exists relative to $(X,
    Y)$, but $\{W\}$ (circled) is a GFD set. (a)~Pearl's front-door DAG with
    the unobserved variable $U$. (b)~A CPDAG with the unobserved variable
    $U$. All its edges are directed, as $A \to X \gets U$ and $U \to Y \gets
    W$ are v-structures and $X \to W$ follows by Meek's rules. (c)~A MAG
    (Section~\ref{sec:mag}). (d)~A PAG (Section~\ref{sec:pag}), whose two
    members are the MAG of (c) with an additional edge $A \to X$ or $A
    \bidirected X$.}
  \label{fig:noadjust}
\end{figure}

Front-door adjustment is most useful if no covariate adjustment set exists.
Fig.~\ref{fig:noadjust} shows that this can happen for each class of graphs
considered in this paper. In the DAG and the CPDAG, the back-door path $X
\gets U \to Y$ cannot be blocked, as $U$ is unobserved, whereas $\{W\}$
satisfies even Pearl's criterion. In the MAG, the edge $X \to W$ is visible,
and $\{W\}$ is a GFD set by Theorem~\ref{thm:mag}. The back-door path $X
\bidirected C \to Y$ can only be blocked by $C$, but conditioning on $C$
opens the path $X \bidirected C \bidirected F \to Y$, which could only be
blocked by the mediator $F$. Hence, by the adjustment criterion for MAGs
\citep{van2019separators}, no covariate adjustment set exists.
\begin{validation}
In random
binary models on the canonical DAG of this MAG, the front-door
formula~\eqref{eq:fd} with $\{W\}$ was exact up to numerical precision,
whereas the adjustment formula was wrong for every set of observed
variables.
\end{validation}
In both members of the PAG, the edge $X \to W$ is visible because
of the edge between $A$ and $X$, and the arguments for the MAG apply. Hence,
$\{W\}$ is a GFD set in the PAG, as also shown by Theorem~\ref{thm:pag}, and
no covariate adjustment set exists in either member. The vertex $A$ is needed:
the PAG of the MAG in (c) contains $X \circcirc W$, and it has no GFD set. Conversely, a covariate adjustment set may exist when no GFD set
does, e.g., if $X \to Y$.

The linear-size moral graph $\Mlin$ and Algorithm~\ref{alg:listminsep} are
not specific to the GFD criterion. The construction of $\Mlin$ and
Lemma~\ref{lem:lin} carry over to the moral graph of the ancestral set in any
DAG, so both apply to d-separators in arbitrary DAGs and, via the characterization of adjustment sets as
d-separators in the proper back-door graph
\citep{van2014constructing,van2019separators}, to covariate adjustment sets.
The algorithms of \citet{van2014constructing,van2019separators} for minimum
and for minimal adjustment sets construct a moral graph with up to $\Theta(n^2)$ edges. 
This leads to time $O(n^3)$ for finding a minimum
adjustment set via a minimum cut and to delay $O(n^3)$ for listing all
minimal adjustment sets with Takata's algorithm
\citep{van2014constructing,van2019separators}. With the linear-size moral
graph, a minimum adjustment set can be found in time $O(n(n+m))$ as in
Theorem~\ref{thm:minimum}, and all minimal adjustment sets can be listed with
delay $O(n(n+m))$ as in Theorem~\ref{thm:listminimal}. 

The runtime of finding a minimum set is dominated by the maximum-flow
computation, as all other steps take time $O(n+m)$. Hence, faster
maximum-flow algorithms directly yield faster algorithms; for instance, with
the almost-linear-time maximum-flow algorithm of \citet{chen2022maximum}, a
minimum set can be found in time $(n+m)^{1+o(1)}$. Here again, the
linear-size moral graph is essential: an explicitly constructed moral graph
may have $\Theta(n^2)$ edges, so the runtime cannot drop below $\Theta(n^2)$,
regardless of the flow algorithm.

The algorithms were described for DAGs and CPDAGs, in which latent
variables are explicit vertices, and for MAGs and PAGs, which represent
infinitely many DAGs with latent variables. They can also be applied to
semi-Markovian models, which represent finitely many latent variables as
bidirected edges. 
To do so, each
bidirected edge $A \bidirected B$ is replaced by $A \leftarrow U
\rightarrow B$ with a new unobserved vertex $U$, which must not be included in
the constraint set~$\bR$. Unobserved variables like these vertices $U$ are one
reason why our algorithms support constraint sets. If $n$ and $m$ count the
vertices and the directed and bidirected edges of the semi-Markovian model,
the stated runtimes remain valid: the factor $n$ in the bounds $O(n(n+m))$
only bounds the number of augmenting paths or of recursion levels, which is
at most $|\bR|$.

\citet{freni2026necessary} have recently given a complete graphical
criterion for the validity of the front-door formula in a DAG with latent
variables. For minimal sets, their criterion is equivalent to the GFD
criterion: the minimal sets that satisfy it are exactly the minimal GFD sets,
and the same holds for sets of minimum size (Theorem~\ref{thm:complete}).
Thus, the GFD criterion is already necessary and sufficient for front-door
adjustment with minimal sets, and so are its generalizations to CPDAGs, MAGs
and PAGs (Theorems~\ref{thm:cpdag}, \ref{thm:mag} and~\ref{thm:pag}).
Hence, our algorithms for minimal and minimum sets, run without a constraint
$\bI$, are also complete in all these graph classes. Two questions remain
open. First, our algorithms find the identifying sets that are GFD
sets, which include all minimal ones, but not all identifying sets that are
not minimal sets, such as $\{Z_1, Z_2\}$ in Example~\ref{ex:fhw}. Listing all
identifying sets with polynomial delay, and
finding identifying sets that contain a given set $\bI \neq \emptyset$,
would be useful, e.g., for choosing the set whose front-door estimator is
most efficient \citep{freni2026necessary}. Second, for a given set, our test
in CPDAGs, MAGs and PAGs computes a reduction
(Algorithm~\ref{alg:testis}). A non-iterative complete criterion for these
classes, analogous to the one of \citet{freni2026necessary} for a single
latent projection, might lead to a linear-time test.

\section*{AI Disclosure Statement}

We used generative AI tools to assist with mathematical claims, proofs, literature reviews, and generating tables and figures. 
All AI assisted outputs were reviewed and verified by the authors. 
The authors take full responsibility for the content of the paper.

\section*{Acknowledgment}

This research has been supported by the Anomed II project.

\end{document}